\documentclass[11pt]{article}
\usepackage[utf8]{inputenc}
\usepackage{amsmath}
\usepackage{amssymb}
\usepackage{amsthm} 
\usepackage{geometry}
\usepackage{graphicx}
\usepackage{tikz}
\usetikzlibrary{arrows.meta,calc}
\usepackage{subcaption}
\usepackage{booktabs}
\usepackage{longtable}
\usepackage{array}
\usepackage{todonotes}
\usepackage{authblk}
\usepackage[numbers]{natbib} 
\usepackage{hyperref}
 \usepackage{microtype}
\usepackage[dvipsnames]{xcolor}

\title{Multivariate ScoringBench: \\ Benchmarking Multivariate Joint Distributional Regression}
\author[1,4]{Jonas Landsgesell\thanks{Equal contribution.}\thanks{Correspondence to: \texttt{jonas [dot] landsgesell [at] priorlabs [dot] ai}.}}
\author[1,5]{Pascal Knoll\protect\footnotemark[1]\thanks{Work done while at Boehringer Ingelheim.}}
\author[2,3]{Tizian Wenzel}
\author[1]{Mathias Niepert}
\affil[1]{University of Stuttgart, Stuttgart, Germany}
\affil[2]{Ludwig Maximilian University of Munich, Munich, Germany}
\affil[3]{Munich Center for Machine Learning, Munich, Germany}
\affil[4]{Prior Labs, Freiburg, Germany}
\affil[5]{Boehringer Ingelheim, Germany}
\date{\today}

\usepackage{cleveref}

\definecolor{cellgrid}{HTML}{999999}
\definecolor{cellbg}{HTML}{F2F2F2}
\definecolor{contextbg}{HTML}{FCE2AD} 
\definecolor{querybg}{HTML}{85A7E2}   
\definecolor{drawbg}{HTML}{A3E4D7}    

\begin{document}

\maketitle

\begin{abstract}
Tabular foundation models (TFMs) such as TabPFN and TabICL give strong univariate probabilistic predictions. Many applications, however, depend on the joint distribution of several targets: the risk that two rivers flood together, or that several assets lose value at once. Predicting each target separately ignores this dependence. Benchmarks that score each target with a univariate scoring rule, such as the continuous ranked probability score (CRPS), cannot detect it, because any forecast with correct marginals attains the optimal expected score.

We introduce Multivariate ScoringBench, a benchmark of real-world multi-target tabular datasets, each screened for conditional dependence between its targets. It scores joint forecasts with the Energy, Variogram, and Dawid--Sebastiani Scores and the conditional CRPS. No released TFM natively predicts a joint distribution, so we provide two wrappers that turn any univariate model into a joint sampler: copula sampling and permutation-ensembled autoregressive chaining. For each investigated TFM and every target dimension, chaining ranks ahead of independent prediction under the Variogram Score and the conditional CRPS, and the composed TFMs rank ahead of two natively multivariate baselines. Finally, the Energy and Variogram Scores only partly agree on how they rank models, so no single score is enough to evaluate joint forecasts.
\end{abstract}

\section{Introduction}

\begin{figure}[t]
\centering
\begin{subfigure}[b]{0.2\textwidth}
\centering
\caption{}
\label{fig:structured_paths}
\begin{tikzpicture}[scale=0.6, baseline={(0,1)}, >=Stealth,
    distribution/.style={thick, black!80},
    axis/.style={->, thick, black!70},
    trajectory/.style={thick, opacity=0.9},
    median/.style={dashed, gray}
]
    \draw[axis] (0,0.5) -- (4.3,0.5) node[right, black] {$t$};
    \draw[axis] (0,0.5) -- (0,5.4) node[above, black] {$y$};
    \draw[dashed, black!20] (1,0.5) -- (1,5.2);
    \draw[dashed, black!20] (3,0.5) -- (3,5.2);
    \node[below=1pt] at (1,0.5) {$t_1$};
    \node[below=1pt] at (3,0.5) {$t_2$};
    \draw[median] (0.7,3.0) -- (2.3,3.0);
    \draw[median] (2.7,3.1) -- (4.0,3.1);
    \draw[distribution] plot[domain=1:5, samples=100, variable=\y]
        ({1 + 1.2*exp(-(\y-3)^2/0.8)}, \y);
    \draw[distribution] plot[domain=1:5, samples=100, variable=\y]
        ({3 + 0.9*exp(-(\y-4.2)^2/0.3) + 0.9*exp(-(\y-2.0)^2/0.3)}, \y);
    \draw[trajectory, BurntOrange] (1, 4.2) -- (3, 4.5);
    \draw[trajectory, BurntOrange] (1, 3.8) -- (3, 4.3);
    \draw[trajectory, BurntOrange] (1, 3.4) -- (3, 4.0);
    \draw[trajectory, BurntOrange] (1, 3.1) -- (3, 3.8);
    \draw[trajectory, RoyalBlue] (1, 2.9) -- (3, 2.3);
    \draw[trajectory, RoyalBlue] (1, 2.6) -- (3, 2.0);
    \draw[trajectory, RoyalBlue] (1, 2.2) -- (3, 1.8);
    \draw[trajectory, RoyalBlue] (1, 1.8) -- (3, 1.5);
\end{tikzpicture}
\end{subfigure}\hfill
\begin{subfigure}[b]{0.28\textwidth}
\centering
\caption{}
\label{fig:structured_quadrants}
\begin{tikzpicture}[baseline={(0,0)},
  small/.style={font=\scriptsize},
  qlabel/.style={font=\scriptsize, fill=white, inner sep=1pt},
]
\fill[BurntOrange!15] (1.200,1.260) rectangle (2.4,2.4);
\draw[gray!60] (0,0) rectangle (2.4,2.4);
\fill[black!70] (1.689,2.257) circle (0.025);
\fill[black!70] (1.225,1.742) circle (0.025);
\fill[black!70] (0.786,0.607) circle (0.025);
\fill[black!70] (0.812,0.266) circle (0.025);
\fill[black!70] (1.276,1.951) circle (0.025);
\fill[black!70] (1.407,1.708) circle (0.025);
\fill[black!70] (1.202,1.905) circle (0.025);
\fill[black!70] (0.629,0.725) circle (0.025);
\fill[black!70] (1.277,1.886) circle (0.025);
\fill[black!70] (1.668,1.966) circle (0.025);
\fill[black!70] (1.545,1.835) circle (0.025);
\fill[black!70] (1.283,2.158) circle (0.025);
\fill[black!70] (1.464,1.950) circle (0.025);
\fill[black!70] (0.789,0.703) circle (0.025);
\fill[black!70] (1.229,2.087) circle (0.025);
\fill[black!70] (1.282,2.173) circle (0.025);
\fill[black!70] (1.180,0.647) circle (0.025);
\fill[black!70] (1.453,1.667) circle (0.025);
\fill[black!70] (1.048,0.484) circle (0.025);
\fill[black!70] (1.952,1.898) circle (0.025);
\fill[black!70] (1.448,2.064) circle (0.025);
\fill[black!70] (1.093,0.240) circle (0.025);
\fill[black!70] (1.566,1.825) circle (0.025);
\fill[black!70] (1.472,1.617) circle (0.025);
\fill[black!70] (1.034,0.892) circle (0.025);
\fill[black!70] (1.743,1.617) circle (0.025);
\fill[black!70] (0.694,0.590) circle (0.025);
\fill[black!70] (1.476,1.957) circle (0.025);
\fill[black!70] (1.315,1.690) circle (0.025);
\fill[black!70] (1.423,2.180) circle (0.025);
\fill[black!70] (1.035,0.267) circle (0.025);
\fill[black!70] (0.912,0.777) circle (0.025);
\fill[black!70] (0.542,0.579) circle (0.025);
\fill[black!70] (0.824,0.570) circle (0.025);
\fill[black!70] (1.107,0.604) circle (0.025);
\fill[black!70] (1.770,2.018) circle (0.025);
\fill[black!70] (1.706,1.887) circle (0.025);
\fill[black!70] (1.018,0.688) circle (0.025);
\fill[black!70] (0.124,0.591) circle (0.025);
\fill[black!70] (1.261,1.633) circle (0.025);
\fill[black!70] (1.376,1.790) circle (0.025);
\fill[black!70] (0.267,0.550) circle (0.025);
\fill[black!70] (0.829,0.479) circle (0.025);
\fill[black!70] (1.142,0.891) circle (0.025);
\fill[black!70] (1.239,1.913) circle (0.025);
\fill[black!70] (1.348,1.499) circle (0.025);
\fill[black!70] (1.671,1.670) circle (0.025);
\fill[black!70] (1.367,1.658) circle (0.025);
\fill[black!70] (0.829,0.508) circle (0.025);
\fill[black!70] (1.919,2.082) circle (0.025);
\fill[black!70] (0.971,0.534) circle (0.025);
\fill[black!70] (0.763,0.592) circle (0.025);
\fill[black!70] (0.983,0.768) circle (0.025);
\fill[black!70] (0.685,0.522) circle (0.025);
\fill[black!70] (0.880,0.433) circle (0.025);
\fill[black!70] (1.470,1.949) circle (0.025);
\fill[black!70] (1.422,2.196) circle (0.025);
\fill[black!70] (1.636,1.601) circle (0.025);
\fill[black!70] (1.404,1.511) circle (0.025);
\fill[black!70] (1.176,1.046) circle (0.025);
\fill[black!70] (1.127,0.514) circle (0.025);
\fill[black!70] (1.265,1.924) circle (0.025);
\fill[black!70] (1.210,1.744) circle (0.025);
\fill[black!70] (1.610,2.127) circle (0.025);
\fill[black!70] (1.119,0.673) circle (0.025);
\fill[black!70] (1.450,2.160) circle (0.025);
\fill[black!70] (1.349,2.082) circle (0.025);
\fill[black!70] (1.100,0.351) circle (0.025);
\fill[black!70] (1.012,0.837) circle (0.025);
\fill[black!70] (1.571,1.954) circle (0.025);
\fill[black!70] (0.985,0.671) circle (0.025);
\fill[black!70] (1.831,2.235) circle (0.025);
\fill[black!70] (0.941,0.590) circle (0.025);
\fill[black!70] (0.649,0.336) circle (0.025);
\fill[black!70] (1.271,1.926) circle (0.025);
\fill[black!70] (1.566,2.215) circle (0.025);
\fill[black!70] (1.517,2.227) circle (0.025);
\fill[black!70] (0.992,0.338) circle (0.025);
\fill[black!70] (1.335,1.652) circle (0.025);
\fill[black!70] (1.292,2.251) circle (0.025);
\draw[dashed, gray] (1.200,0) -- (1.200,2.95);
\draw[dashed, gray] (0,1.260) -- (2.95,1.260);
\draw[thick, black!80] (0.000,2.483) -- (0.030,2.484) -- (0.060,2.485) -- (0.090,2.486) -- (0.120,2.488) -- (0.150,2.490) -- (0.180,2.492) -- (0.210,2.495) -- (0.240,2.498) -- (0.270,2.502) -- (0.300,2.507) -- (0.330,2.512) -- (0.360,2.519) -- (0.390,2.526) -- (0.420,2.534) -- (0.450,2.544) -- (0.480,2.554) -- (0.510,2.566) -- (0.540,2.579) -- (0.570,2.593) -- (0.600,2.609) -- (0.630,2.626) -- (0.660,2.643) -- (0.690,2.662) -- (0.720,2.682) -- (0.750,2.703) -- (0.780,2.724) -- (0.810,2.745) -- (0.840,2.767) -- (0.870,2.788) -- (0.900,2.809) -- (0.930,2.829) -- (0.960,2.848) -- (0.990,2.866) -- (1.020,2.882) -- (1.050,2.896) -- (1.080,2.908) -- (1.110,2.918) -- (1.140,2.924) -- (1.170,2.929) -- (1.200,2.930) -- (1.230,2.929) -- (1.260,2.924) -- (1.290,2.918) -- (1.320,2.908) -- (1.350,2.896) -- (1.380,2.882) -- (1.410,2.866) -- (1.440,2.848) -- (1.470,2.829) -- (1.500,2.809) -- (1.530,2.788) -- (1.560,2.767) -- (1.590,2.745) -- (1.620,2.724) -- (1.650,2.703) -- (1.680,2.682) -- (1.710,2.662) -- (1.740,2.643) -- (1.770,2.626) -- (1.800,2.609) -- (1.830,2.593) -- (1.860,2.579) -- (1.890,2.566) -- (1.920,2.554) -- (1.950,2.544) -- (1.980,2.534) -- (2.010,2.526) -- (2.040,2.519) -- (2.070,2.512) -- (2.100,2.507) -- (2.130,2.502) -- (2.160,2.498) -- (2.190,2.495) -- (2.220,2.492) -- (2.250,2.490) -- (2.280,2.488) -- (2.310,2.486) -- (2.340,2.485) -- (2.370,2.484) -- (2.400,2.483);
\draw[thick, black!80] (2.492,0.000) -- (2.497,0.030) -- (2.503,0.060) -- (2.510,0.090) -- (2.520,0.120) -- (2.532,0.150) -- (2.546,0.180) -- (2.563,0.210) -- (2.582,0.240) -- (2.603,0.270) -- (2.627,0.300) -- (2.652,0.330) -- (2.678,0.360) -- (2.704,0.390) -- (2.730,0.420) -- (2.754,0.450) -- (2.775,0.480) -- (2.793,0.510) -- (2.806,0.540) -- (2.815,0.570) -- (2.818,0.600) -- (2.815,0.630) -- (2.806,0.660) -- (2.793,0.690) -- (2.775,0.720) -- (2.754,0.750) -- (2.730,0.780) -- (2.704,0.810) -- (2.678,0.840) -- (2.652,0.870) -- (2.627,0.900) -- (2.603,0.930) -- (2.582,0.960) -- (2.563,0.990) -- (2.546,1.020) -- (2.532,1.050) -- (2.520,1.080) -- (2.511,1.110) -- (2.504,1.140) -- (2.499,1.170) -- (2.495,1.200) -- (2.493,1.230) -- (2.492,1.260) -- (2.493,1.290) -- (2.495,1.320) -- (2.499,1.350) -- (2.504,1.380) -- (2.511,1.410) -- (2.520,1.440) -- (2.532,1.470) -- (2.546,1.500) -- (2.563,1.530) -- (2.582,1.560) -- (2.603,1.590) -- (2.627,1.620) -- (2.652,1.650) -- (2.678,1.680) -- (2.704,1.710) -- (2.730,1.740) -- (2.754,1.770) -- (2.775,1.800) -- (2.793,1.830) -- (2.806,1.860) -- (2.815,1.890) -- (2.818,1.920) -- (2.815,1.950) -- (2.806,1.980) -- (2.793,2.010) -- (2.775,2.040) -- (2.754,2.070) -- (2.730,2.100) -- (2.704,2.130) -- (2.678,2.160) -- (2.652,2.190) -- (2.627,2.220) -- (2.603,2.250) -- (2.582,2.280) -- (2.563,2.310) -- (2.546,2.340) -- (2.532,2.370) -- (2.520,2.400);
\node[qlabel, text=BurntOrange, anchor=north east] at (2.37,2.37) {\textbf{Q1}: $\tfrac12$};
\node[qlabel, text=Plum, anchor=north west] at (0.03,2.37) {Q2: $0$};
\node[qlabel, text=RoyalBlue, anchor=south west] at (0.03,0.03) {Q3: $\tfrac12$};
\node[qlabel, text=ForestGreen, anchor=south east] at (2.37,0.03) {Q4: $0$};
\node[small] at (0.600,3.0999999999999996) {low $\tfrac12$};
\node[small] at (1.800,3.0999999999999996) {high $\tfrac12$};
\node[small, align=center] at (3.15,0.630) {low\\$\tfrac12$};
\node[small, align=center] at (3.15,1.830) {high\\$\tfrac12$};
\node[small, below] at (1.2,0) {$Y_1$ (at $t_1$)};
\node[small, rotate=90, anchor=south] at (0,1.2) {$Y_2$ (at $t_2$)};
\node[small, align=left, anchor=north west] at (-0.35,-0.4) {$P(\mathrm{Q1}) = P(Y_1\text{ high})$\\$\quad\times P(Y_2\text{ high} \mid Y_1\text{ high})$\\$\quad= \tfrac12 \cdot 1 = \tfrac12$};
\end{tikzpicture}
\end{subfigure}\hfill
\begin{subfigure}[b]{0.2\textwidth}
\centering
\caption{}
\label{fig:disordered_paths}
\begin{tikzpicture}[scale=0.6, baseline={(0,1)}, >=Stealth,
    distribution/.style={thick, black!80},
    axis/.style={->, thick, black!70},
    trajectory/.style={thick, opacity=0.9},
    median/.style={dashed, gray}
]
    \draw[axis] (0,0.5) -- (4.3,0.5) node[right, black] {$t$};
    \draw[axis] (0,0.5) -- (0,5.4) node[above, black] {$y$};
    \draw[dashed, black!20] (1,0.5) -- (1,5.2);
    \draw[dashed, black!20] (3,0.5) -- (3,5.2);
    \node[below=1pt] at (1,0.5) {$t_1$};
    \node[below=1pt] at (3,0.5) {$t_2$};
    \draw[median] (0.7,3.0) -- (2.3,3.0);
    \draw[median] (2.7,3.1) -- (4.0,3.1);
    \draw[distribution] plot[domain=1:5, samples=100, variable=\y]
        ({1 + 1.2*exp(-(\y-3)^2/0.8)}, \y);
    \draw[distribution] plot[domain=1:5, samples=100, variable=\y]
        ({3 + 0.9*exp(-(\y-4.2)^2/0.3) + 0.9*exp(-(\y-2.0)^2/0.3)}, \y);
    \draw[trajectory, ForestGreen] (1, 4.2) -- (3, 2.0);
    \draw[trajectory, BurntOrange] (1, 3.8) -- (3, 4.3);
    \draw[trajectory, ForestGreen] (1, 3.4) -- (3, 1.5);
    \draw[trajectory, BurntOrange] (1, 3.1) -- (3, 3.8);
    \draw[trajectory, Plum] (1, 2.9) -- (3, 4.5);
    \draw[trajectory, RoyalBlue] (1, 2.6) -- (3, 1.8);
    \draw[trajectory, Plum] (1, 2.2) -- (3, 4.0);
    \draw[trajectory, RoyalBlue] (1, 1.8) -- (3, 2.3);
\end{tikzpicture}
\end{subfigure}\hfill
\begin{subfigure}[b]{0.28\textwidth}
\centering
\caption{}
\label{fig:disordered_quadrants}
\begin{tikzpicture}[baseline={(0,0)},
  small/.style={font=\scriptsize},
  qlabel/.style={font=\scriptsize, fill=white, inner sep=1pt},
]
\fill[BurntOrange!15] (1.200,1.260) rectangle (2.4,2.4);
\draw[gray!60] (0,0) rectangle (2.4,2.4);
\fill[black!70] (0.807,2.107) circle (0.025);
\fill[black!70] (1.110,1.861) circle (0.025);
\fill[black!70] (1.959,1.825) circle (0.025);
\fill[black!70] (1.406,0.444) circle (0.025);
\fill[black!70] (1.185,1.679) circle (0.025);
\fill[black!70] (1.978,1.945) circle (0.025);
\fill[black!70] (1.610,0.061) circle (0.025);
\fill[black!70] (1.561,1.012) circle (0.025);
\fill[black!70] (1.071,1.654) circle (0.025);
\fill[black!70] (1.053,0.729) circle (0.025);
\fill[black!70] (0.972,1.982) circle (0.025);
\fill[black!70] (1.040,1.752) circle (0.025);
\fill[black!70] (0.849,1.019) circle (0.025);
\fill[black!70] (1.452,1.938) circle (0.025);
\fill[black!70] (1.861,1.887) circle (0.025);
\fill[black!70] (1.331,0.939) circle (0.025);
\fill[black!70] (1.517,0.512) circle (0.025);
\fill[black!70] (1.032,0.353) circle (0.025);
\fill[black!70] (1.259,2.292) circle (0.025);
\fill[black!70] (1.229,0.286) circle (0.025);
\fill[black!70] (0.966,2.076) circle (0.025);
\fill[black!70] (1.547,0.366) circle (0.025);
\fill[black!70] (1.355,0.518) circle (0.025);
\fill[black!70] (1.285,1.960) circle (0.025);
\fill[black!70] (1.646,0.295) circle (0.025);
\fill[black!70] (0.916,0.870) circle (0.025);
\fill[black!70] (0.844,2.130) circle (0.025);
\fill[black!70] (1.460,0.690) circle (0.025);
\fill[black!70] (0.406,1.712) circle (0.025);
\fill[black!70] (1.087,1.003) circle (0.025);
\fill[black!70] (1.764,1.947) circle (0.025);
\fill[black!70] (1.792,2.240) circle (0.025);
\fill[black!70] (1.372,2.013) circle (0.025);
\fill[black!70] (1.193,0.492) circle (0.025);
\fill[black!70] (0.474,1.027) circle (0.025);
\fill[black!70] (1.121,2.091) circle (0.025);
\fill[black!70] (1.646,2.119) circle (0.025);
\fill[black!70] (2.278,1.964) circle (0.025);
\fill[black!70] (0.859,1.775) circle (0.025);
\fill[black!70] (1.975,0.798) circle (0.025);
\fill[black!70] (1.381,1.899) circle (0.025);
\fill[black!70] (0.417,0.162) circle (0.025);
\fill[black!70] (0.988,1.603) circle (0.025);
\fill[black!70] (0.886,1.869) circle (0.025);
\fill[black!70] (1.469,0.692) circle (0.025);
\fill[black!70] (0.678,0.709) circle (0.025);
\fill[black!70] (1.552,1.836) circle (0.025);
\fill[black!70] (1.045,0.779) circle (0.025);
\fill[black!70] (1.453,1.798) circle (0.025);
\fill[black!70] (0.720,0.516) circle (0.025);
\fill[black!70] (1.202,1.967) circle (0.025);
\fill[black!70] (1.632,2.049) circle (0.025);
\fill[black!70] (1.680,2.070) circle (0.025);
\fill[black!70] (1.316,0.339) circle (0.025);
\fill[black!70] (1.454,0.826) circle (0.025);
\fill[black!70] (2.020,2.184) circle (0.025);
\fill[black!70] (1.123,0.700) circle (0.025);
\fill[black!70] (1.477,0.506) circle (0.025);
\fill[black!70] (1.725,2.317) circle (0.025);
\fill[black!70] (0.869,1.059) circle (0.025);
\fill[black!70] (1.807,0.355) circle (0.025);
\fill[black!70] (1.112,1.785) circle (0.025);
\fill[black!70] (1.529,0.908) circle (0.025);
\fill[black!70] (1.198,0.685) circle (0.025);
\fill[black!70] (1.371,0.326) circle (0.025);
\fill[black!70] (1.448,1.715) circle (0.025);
\fill[black!70] (1.045,2.072) circle (0.025);
\fill[black!70] (0.961,0.408) circle (0.025);
\fill[black!70] (1.528,2.003) circle (0.025);
\fill[black!70] (1.408,0.727) circle (0.025);
\fill[black!70] (0.892,0.741) circle (0.025);
\fill[black!70] (1.205,0.628) circle (0.025);
\fill[black!70] (0.651,1.918) circle (0.025);
\fill[black!70] (0.961,1.573) circle (0.025);
\fill[black!70] (0.767,1.928) circle (0.025);
\fill[black!70] (0.786,0.756) circle (0.025);
\fill[black!70] (1.465,0.508) circle (0.025);
\fill[black!70] (1.340,0.627) circle (0.025);
\fill[black!70] (1.361,0.505) circle (0.025);
\fill[black!70] (1.443,0.465) circle (0.025);
\draw[dashed, gray] (1.200,0) -- (1.200,2.95);
\draw[dashed, gray] (0,1.260) -- (2.95,1.260);
\draw[thick, black!80] (0.000,2.483) -- (0.030,2.484) -- (0.060,2.485) -- (0.090,2.486) -- (0.120,2.488) -- (0.150,2.490) -- (0.180,2.492) -- (0.210,2.495) -- (0.240,2.498) -- (0.270,2.502) -- (0.300,2.507) -- (0.330,2.512) -- (0.360,2.519) -- (0.390,2.526) -- (0.420,2.534) -- (0.450,2.544) -- (0.480,2.554) -- (0.510,2.566) -- (0.540,2.579) -- (0.570,2.593) -- (0.600,2.609) -- (0.630,2.626) -- (0.660,2.643) -- (0.690,2.662) -- (0.720,2.682) -- (0.750,2.703) -- (0.780,2.724) -- (0.810,2.745) -- (0.840,2.767) -- (0.870,2.788) -- (0.900,2.809) -- (0.930,2.829) -- (0.960,2.848) -- (0.990,2.866) -- (1.020,2.882) -- (1.050,2.896) -- (1.080,2.908) -- (1.110,2.918) -- (1.140,2.924) -- (1.170,2.929) -- (1.200,2.930) -- (1.230,2.929) -- (1.260,2.924) -- (1.290,2.918) -- (1.320,2.908) -- (1.350,2.896) -- (1.380,2.882) -- (1.410,2.866) -- (1.440,2.848) -- (1.470,2.829) -- (1.500,2.809) -- (1.530,2.788) -- (1.560,2.767) -- (1.590,2.745) -- (1.620,2.724) -- (1.650,2.703) -- (1.680,2.682) -- (1.710,2.662) -- (1.740,2.643) -- (1.770,2.626) -- (1.800,2.609) -- (1.830,2.593) -- (1.860,2.579) -- (1.890,2.566) -- (1.920,2.554) -- (1.950,2.544) -- (1.980,2.534) -- (2.010,2.526) -- (2.040,2.519) -- (2.070,2.512) -- (2.100,2.507) -- (2.130,2.502) -- (2.160,2.498) -- (2.190,2.495) -- (2.220,2.492) -- (2.250,2.490) -- (2.280,2.488) -- (2.310,2.486) -- (2.340,2.485) -- (2.370,2.484) -- (2.400,2.483);
\draw[thick, black!80] (2.492,0.000) -- (2.497,0.030) -- (2.503,0.060) -- (2.510,0.090) -- (2.520,0.120) -- (2.532,0.150) -- (2.546,0.180) -- (2.563,0.210) -- (2.582,0.240) -- (2.603,0.270) -- (2.627,0.300) -- (2.652,0.330) -- (2.678,0.360) -- (2.704,0.390) -- (2.730,0.420) -- (2.754,0.450) -- (2.775,0.480) -- (2.793,0.510) -- (2.806,0.540) -- (2.815,0.570) -- (2.818,0.600) -- (2.815,0.630) -- (2.806,0.660) -- (2.793,0.690) -- (2.775,0.720) -- (2.754,0.750) -- (2.730,0.780) -- (2.704,0.810) -- (2.678,0.840) -- (2.652,0.870) -- (2.627,0.900) -- (2.603,0.930) -- (2.582,0.960) -- (2.563,0.990) -- (2.546,1.020) -- (2.532,1.050) -- (2.520,1.080) -- (2.511,1.110) -- (2.504,1.140) -- (2.499,1.170) -- (2.495,1.200) -- (2.493,1.230) -- (2.492,1.260) -- (2.493,1.290) -- (2.495,1.320) -- (2.499,1.350) -- (2.504,1.380) -- (2.511,1.410) -- (2.520,1.440) -- (2.532,1.470) -- (2.546,1.500) -- (2.563,1.530) -- (2.582,1.560) -- (2.603,1.590) -- (2.627,1.620) -- (2.652,1.650) -- (2.678,1.680) -- (2.704,1.710) -- (2.730,1.740) -- (2.754,1.770) -- (2.775,1.800) -- (2.793,1.830) -- (2.806,1.860) -- (2.815,1.890) -- (2.818,1.920) -- (2.815,1.950) -- (2.806,1.980) -- (2.793,2.010) -- (2.775,2.040) -- (2.754,2.070) -- (2.730,2.100) -- (2.704,2.130) -- (2.678,2.160) -- (2.652,2.190) -- (2.627,2.220) -- (2.603,2.250) -- (2.582,2.280) -- (2.563,2.310) -- (2.546,2.340) -- (2.532,2.370) -- (2.520,2.400);
\node[qlabel, text=BurntOrange, anchor=north east] at (2.37,2.37) {\textbf{Q1}: $\tfrac14$};
\node[qlabel, text=Plum, anchor=north west] at (0.03,2.37) {Q2: $\tfrac14$};
\node[qlabel, text=RoyalBlue, anchor=south west] at (0.03,0.03) {Q3: $\tfrac14$};
\node[qlabel, text=ForestGreen, anchor=south east] at (2.37,0.03) {Q4: $\tfrac14$};
\node[small] at (0.600,3.0999999999999996) {low $\tfrac12$};
\node[small] at (1.800,3.0999999999999996) {high $\tfrac12$};
\node[small, align=center] at (3.15,0.630) {low\\$\tfrac12$};
\node[small, align=center] at (3.15,1.830) {high\\$\tfrac12$};
\node[small, below] at (1.2,0) {$Y_1$ (at $t_1$)};
\node[small, rotate=90, anchor=south] at (0,1.2) {$Y_2$ (at $t_2$)};
\node[small, align=left, anchor=north west] at (-0.35,-0.4) {$P(\mathrm{Q1}) = P(Y_1\text{ high})$\\$\quad\times P(Y_2\text{ high} \mid Y_1\text{ high})$\\$\quad= \tfrac12 \cdot \tfrac12 = \tfrac14$};
\end{tikzpicture}
\end{subfigure}
\caption{\textbf{Same marginals, different joint behavior.} (a, b) A joint model. (c, d) Independent models, one per target. All panels have the same marginals of $Y_1$ at $t_1$ and $Y_2$ at $t_2$ (black curves). The dashed medians split each marginal into a \emph{low} and a \emph{high} half of probability $\tfrac12$. In (a, c), each line is one joint sample $(y_1, y_2)$, colored by its quadrant in (b, d). Q1 (shaded) is the event that both targets are high. As a constructed example, $y$ is the daily maximum temperature at one location, observed today ($t_1$) and five days later ($t_2$). $Y_2$ is bimodal because of an unobserved regime: whether atmospheric blocking, a persistent high-pressure system, sets in. Blocking warms $t_1$ only slightly but builds up a heatwave by $t_2$. A warm $t_1$ thus signals the hot mode at $t_2$, and Q1 is a persistent heatwave. Adding the regime as a feature would be a different problem, and it is often not even possible, because the regime is not yet known when the forecast is made: for any feature set $\mathbf{X}$ without it, the dependence between $Y_1$ and $Y_2$ given $\mathbf{X}$ remains, and only a joint model can capture it. By the product rule, $P(\mathrm{Q1}) = P(Y_1\text{ high})\,P(Y_2\text{ high} \mid Y_1\text{ high})$. Under joint modeling, a high $Y_1$ always leads to a high $Y_2$, so $P(\mathrm{Q1}) = \tfrac12 \cdot 1$. Under independent modeling, $Y_1$ carries no information about $Y_2$, so $P(\mathrm{Q1}) = \tfrac12 \cdot \tfrac12$. The summed marginal CRPS cannot tell the two models apart. The Energy and Variogram Scores can (\Cref{app:toy_experiment}).}
\label{fig:transitions_comparison}
\end{figure}
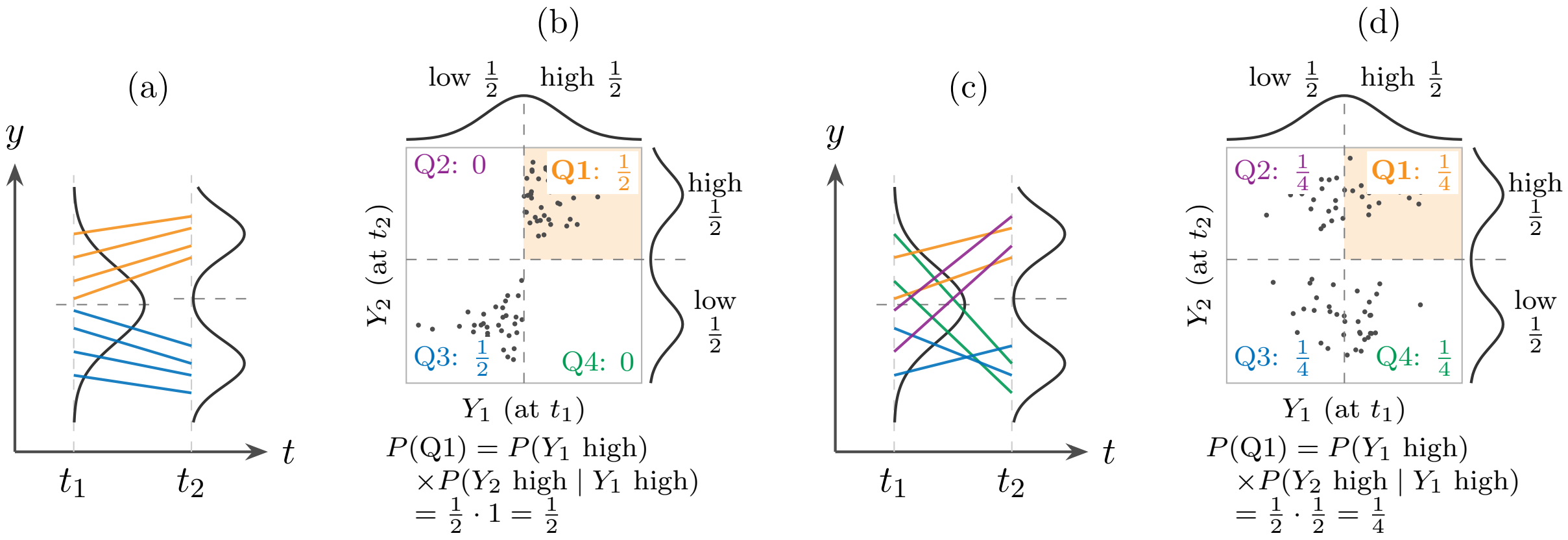

Many tabular prediction tasks involve several target variables $\mathbf{Y} = (Y_1, \dots, Y_d) \in \mathbb{R}^d$, predicted jointly from covariates $\mathbf{X}$ \cite{borchani2015survey}.
Examples include weather forecasts \cite{scheuerer2015variogram, berrocal2010probabilistic}, multi-horizon energy forecasts \cite{bessa2016quality, pinson2009probabilistic}, and correlated financial assets \cite{fissler2026compare, groen2013real}.
In such settings, the targets often remain conditionally dependent even after conditioning on the covariates.
Decisions involving multiple targets should account for their dependence structure. Examples include estimating the probability that two targets simultaneously exceed a threshold or the conditional distribution of one target given another (\Cref{fig:transitions_comparison}).
Reliable decision-making under uncertainty therefore requires modeling not only the marginals $P(Y_j \mid \mathbf{X})$ but the full joint distribution $P(\mathbf{Y} \mid \mathbf{X})$ \cite{gneiting2014probabilistic, dheur2025unified}.

Ignoring this dependence causes errors in several applications. In finance, models that couple the marginals of asset returns only through linear correlation, or not at all, underestimate the probability of joint crashes and thus portfolio Value-at-Risk~\cite{embrechts2002correlation, mcneil2005quantitative, patton2012review}. In hydrology, flood defenses are designed from return periods. Univariate return periods of peak flow ignore that peak, volume and duration occur together, which can lead to under-designed structures~\cite{salvadori2011return, graler2013multivariate}. In climate impact modeling, many of the most damaging events are compound events, such as concurrent heat and drought. Univariate bias correction of each climate variable distorts the couplings that produce them~\cite{zscheischler2020typology, francois2020multivariate}. In energy systems, stochastic unit commitment and dispatch need wind power scenarios that are consistent across sites and lead times, which independent marginal forecasts cannot provide~\cite{pinson2009probabilistic, scheuerer2015variogram}. In high-dimensional time-series forecasting, models that learn the dependence between series give better joint forecasts than models that treat each series separately~\cite{salinas2019high, drouin2022tactis, ashok2024tactis}.\footnote{In copula terms, separate single-target models estimate only the conditional marginals $P(Y_j \mid \mathbf{X})$ and implicitly couple them with the independence copula. By Sklar's theorem, every joint distribution splits into its marginals and a copula that carries the dependence between targets~\cite{sklar1959fonctions, joe1997multivariate, nelsen2006introduction}. Multi-target regression aims to model this joint structure~\cite{spyromitros2016multi, waegeman2019multi, borchani2015survey}. The independence copula, or a coupling through linear correlation only, misses nonlinear, asymmetric and tail dependence~\cite{embrechts2002correlation, klein2016simultaneous, kraus2017dvine}, and shared latent structure that lets a model borrow strength across outputs~\cite{alvarez2012kernels}.}

When the components of the random vector $\mathbf{Y}$ are mutually conditionally independent given the covariates $\mathbf{X}$ (i.e.\ $Y_1 \perp\!\!\!\perp \cdots \perp\!\!\!\perp Y_d \mid \mathbf{X}$), the joint conditional distribution factorizes as $P(Y_1, \dots, Y_d \mid \mathbf{X}) = \prod_{k=1}^d P(Y_k \mid \mathbf{X})$. Note that for $d>2$, pairwise conditional independence does not necessarily imply mutual conditional independence. Conversely, when $Y_i \not\perp\!\!\!\perp Y_j \mid \mathbf{X}$, dependence between the targets persists after conditioning on the covariates and must be modeled to correctly characterize their joint predictive distribution.

Tabular Foundation Models (TFMs), such as TabPFN~\cite{hollmann2022tabpfn, hollmann2025accurate} and TabICL~\cite{qu2025tabicl, qu2026tabiclv2}, deliver strong univariate probabilistic predictions~\cite{landsgesell2026scoringbench}.
For multi-target problems, a natural default is to predict each target independently.
The quality of such a modeling decision can be assessed using multivariate proper scoring rules. A scoring rule assigns a number to a predicted distribution and an observed outcome. Proper scoring rules incentivize honest probabilistic forecasts and assess calibration and sharpness simultaneously~\cite{gneiting2007probabilistic}.~A common shortcut is to aggregate univariate proper scoring rules, for example the Continuous Ranked Probability Score (CRPS) \cite{gneiting2007strictly}, across targets\footnote{For example, TiRex~2~\cite[Sec.~3.2]{podest2026tirex} is trained with a pinball loss averaged over quantile levels, time steps and variates, and reports strong zero-shot results on GIFT-Eval~\cite{aksu2024gifteval}. GIFT-Eval scores probabilistic forecasts with a marginal quantile loss, an approximation of the CRPS computed separately for every time step and variate, and its evaluation notebook for TiRex~2 splits each multivariate dataset into univariate series. Neither the training objective nor the benchmark assesses the joint behavior of the forecast. Likewise, ProbTS~\cite{zhang2024probts} scores forecasts with the same quantile approximation of the CRPS per time step and variate, and adds the CRPS of the sum over variates (CRPS-Sum), which sees dependence only through that sum.}: $\mathrm{CRPS}_{\Sigma}  = \sum_{k=1}^{d} \mathrm{CRPS}(\hat{P}, y_k)$. This score evaluates the multivariate forecast only through its marginals. It is therefore not strictly proper for the joint distribution:
any forecast with correct marginals attains the optimal expected score, regardless of its dependence structure.
\Cref{fig:transitions_comparison} illustrates this issue with two targets $Y_1, Y_2$, drawn as ordered steps $t_1, t_2$; for example, the daily maximum temperature at one location today and five days later. Suppose the data follows panels (a, b). Panels (c, d) have identical marginals at every target but no coupling between them.
This is what a set of independent univariate predictors produces.
The difference matters for any quantity involving several targets at once. In panels (a, b), a high $Y_1$ always leads to a high $Y_2$, so the probability that both are high is $\tfrac12$.
In panels (c, d), the two targets are independent, so the probability of both being high is only $\tfrac12 \cdot \tfrac12 = \tfrac14$.
Yet $\mathrm{CRPS}_{\Sigma}$ is identical for both forecasts for every possible outcome. By contrast, multivariate scoring rules that evaluate the forecast jointly, such as the Energy Score~\cite{gneiting2007strictly, pic2025proper} and the Variogram Score~\cite{scheuerer2015variogram}, assign the joint model in panels (a, b) a better expected score (see \Cref{app:toy_experiment} for a numerical demonstration).

While multivariate proper scoring rules are well established in statistics~\cite{gneiting2007strictly, scheuerer2015variogram, pic2025proper} and ScoringBench~\cite{landsgesell2026scoringbench} recently provided a standardized benchmark to evaluate univariate tabular distributional predictions,
a dedicated benchmark for joint conditional distributions is missing. Existing multi-target datasets~\cite{borchani2015survey, spyromitros2016multi}, moreover, do not necessarily exhibit conditional dependence (i.e.\ the data generating process is not guaranteed to have $P(\mathbf{Y} \mid \mathbf{X}) \neq \prod_{j=1}^{d} P(Y_j \mid \mathbf{X})$).
If the targets are conditionally independent, a dependence-blind model already matches the true joint law, so the datasets cannot reveal the cost of ignoring dependence. Joint scores still penalize forecasts with spurious dependence on such data, but they cannot separate a dependence-aware model from a dependence-blind one.
 Computing the scoring rules is a further obstacle, especially in high dimensions: Many TFMs output discretized densities, and thus evaluating e.g.\ the Energy Score on a grid with $q$ points per target costs $\mathcal{O}(q^{2d})$ support points, which is infeasible beyond a few target dimensions $d$. To avoid the combinatorial explosion of support points, evaluation can be executed sample-based where the law of large numbers ensures that the sample-based estimates converge to the true value of the scoring rule as the number of samples increases. 

To our knowledge, no TFM released at the time of writing natively predicts a joint distribution over several targets (\Cref{app:excluded}). Practitioners who need joint forecasts from TFMs must therefore compose them from univariate predictions. We build on classical constructions: copulas via Sklar's theorem~\cite{sklar1959fonctions, aas2009pair} and autoregressive chain-rule factorizations via Bayes' theorem~\cite{cheng2010bayes, spyromitros2016multi}, and turn them into sample-based multivariate modeling strategies around any univariate conditional model (\Cref{sec:wrappers}). Concurrent work has likewise applied the chaining approach to TFMs~\cite{klotergens2026tabular}. To our knowledge, these compositions have not been compared systematically, and this comparison is a central aim of this work.

The decisions in finance, hydrology, climate impact modeling and energy systems described above depend on joint events. A forecast with good marginals but wrong dependence misstates the risk of these events. Without joint evaluation, however, practitioners cannot check whether a model captures the dependence that their decisions depend on, and model developers have no measure to improve. 

\paragraph{Contributions.}
To give practitioners and model developers this measure, we extend ScoringBench \cite{landsgesell2026scoringbench} to multivariate distributional regression.

\begin{enumerate}
    \item \textbf{Data.} We curate 47 native multi-target regression tasks from nine application domains, screened for conditional target dependence via non-parametric kernel conditional independence testing (KCI) and residual distance correlation.
    \item \textbf{Evaluation.} We implement multivariate proper scoring rules in ScoringBench, namely the Energy, Variogram, and Dawid--Sebastiani Scores, following the framework of~\citet{pic2025proper}. All scoring rules are estimated from samples, and an adaptive Monte Carlo diagnostic determines how many samples a stable estimate requires. These scoring rules are established in statistics; we make them available for developing and comparing machine learning models.
    \item \textbf{Modeling.} Since no released TFM natively predicts a joint distribution, we implement and benchmark two classical ways to compose any univariate conditional model into a joint sampler: copulas, which assume dependence is constant across covariates, and permutation-ensembled autoregressive chaining. Independent per-target prediction serves as a dependence-blind baseline.
\end{enumerate}

Benchmark code is available at \url{https://github.com/jonaslandsgesell/ScoringBench}, and the curated dataset suite is hosted at \url{https://github.com/jonaslandsgesell/multitarget_datasets}.

\section{Related Work}
\label{sec:related_work}
Existing benchmarks and evaluation frameworks for tabular data, such as TALENT~\cite{liu2025talent}, TabArena~\cite{erickson2025tabarena},
and ScoringBench~\cite{landsgesell2026scoringbench} evaluate univariate predictive performance, leaving multi-target dependencies unaddressed. In concurrent work, \citet{yao2026pathfm} score forecasts with Energy and Variogram Scores, limited to time series, where each variate's path over the horizon is scored separately.
Many multivariate regression methods estimate only the conditional mean, which does not describe the dependence between targets. We summarize the directions most relevant to multivariate distributional regression.

\paragraph{Multivariate Conformal Prediction.}
One line of research focuses on non-parametric distribution-free uncertainty quantification via multivariate conformal prediction,
providing coverage region guarantees for multi-target predictions in $\mathbb{R}^d$~\cite{dheur2025unified}.

\paragraph{Copula-Based Modeling.} Another direction relies on copula theory
which couples joint target dependencies and marginal distributions~\cite{ziegel2014copula, ziel2019multivariate, fissler2026compare, salinas2019high, drouin2022tactis}.
Modeling the marginals and the coupling separately allows joint distributions beyond independence.
Copulas are used, for example, in wind-power forecasting, where forecasts are evaluated with Energy and Variogram Scores~\cite{bessa2016quality}.

\paragraph{Generative and Diffusion Models.} Generative models such as diffusion models can represent nonlinear dependence between targets.
Some are trained with strictly proper multivariate scoring rules such as the Energy Score~\cite{de2025distributional, kneissl2025improved, leban2025energy, shao2026varflow, rasul2021autoregressive}.

\paragraph{Multivariate Quantile Regression.} Finally, generalizing univariate quantile regression to multivariate responses is non-trivial due to the absence of a natural total order in $\mathbb{R}^d$,
giving rise to various proposals~\cite{nguyen2023invitation, hallin2026quantiles, galvao2025multivariate, hao2024multiple, del2025nonparametric, chavas2018multivariate}.

\medskip 
\noindent
These directions lack a common evaluation standard for tabular data. Multivariate ScoringBench evaluates any model that returns joint samples, whether from a copula, a chain or a generative model (\Cref{fig:sample-interface}),
and builds on prior work examining the discrimination ability of multivariate proper scoring rules~\cite{alexander2024evaluating,roordink2023scoring}.

\section{Methods}

We describe a multivariate extension of ScoringBench for multivariate joint distributional regression.
As in its original version \cite{landsgesell2026scoringbench}, the extension relies on proper scoring rules.
Via multivariate proper scoring rules, it additionally allows the quality of the joint distribution of several response variables to be assessed.
A comprehensive treatment of multivariate scoring rules is given by \citet{pic2025proper}, and the most important details are recalled in \Cref{sec:multivariate_scores}.
\Cref{sec:wrappers} describes how we turn univariate models into joint samplers.

\subsection{Multivariate proper scoring rules}
\label{sec:multivariate_scores}
Let $Q$ be the true conditional distribution of $\mathbf{Y}\mid \mathbf{X} \in\mathbb{R}^d$ and $P$ a forecast from a class $\mathcal{P}$ of distributions on $\mathbb{R}^d$. A scoring rule $S(P,\mathbf{y})$ is a function of the forecast $P$ and a realized outcome $\mathbf{y}$.

We define a shorthand notation for the conditional expectation $S(P,Q) := \mathbb{E}_{\mathbf{Y}\mid\mathbf{X}\sim Q}\, S(P,\mathbf{Y})$. Then $S$ is called \cite{gneiting2007strictly}
\begin{itemize}
\item proper, if $S(Q,Q) \le S(P,Q)$ for all $P,Q\in\mathcal{P}$.
\item strictly proper, if equality holds only for $P=Q$.
\end{itemize}

Propriety always holds relative to a class $\mathcal{P}$: writing $\mathcal{M}_\beta$ for the Borel probability measures on $\mathbb{R}^d$ with $\mathbb{E}\|\mathbf{Y}\|^\beta<\infty$, the Energy Score (ES) with $\beta\in(0,2)$ is strictly proper on $\mathcal{M}_\beta$ (the CRPS and $\mathrm{ES}_1$ on $\mathcal{M}_1$)~\cite{gneiting2007strictly}. The Variogram Score of order $p$ is proper on $\mathcal{M}_{2p}$ but not strictly proper, since it sees the forecast only through the pairwise moments $\mathbb{E}|Y_j-Y_k|^p$~\cite{scheuerer2015variogram}, and the Dawid--Sebastiani Score is proper on $\mathcal{M}_2$ but identifies only the mean vector and covariance matrix~\cite{dawid1999coherent}.

The definitions above are at the population level and apply to any forecast $P\in\mathcal{P}$ compared against the true $Q$.
In practice our forecast is an estimated distribution $\hat{P}$, which we access only through predictive samples $\hat{\mathbf{y}}^{(1)},\dots,\hat{\mathbf{y}}^{(M)} \sim \hat{P}$; accordingly, the scoring rules we use in the following are estimated from these samples.
In the absence of true population quantities due to the data generating process being unknown, we report the empirical mean score over $\mathbf{Y}, \mathbf{X}$ as  $\hat{E}_{\mathbf{Y},\mathbf{X}}[S] = \frac{1}{N}\sum_{i=1}^{N} S\big(\hat{P}(\cdot\mid\mathbf{x}_i),\mathbf{y}_i\big)$ as an approximation of $E_{\mathbf{X}}[S(\hat{P},Q)]$, which is minimized in expectation by the true conditional distribution.

Below we discuss the scoring rules used in our multivariate benchmark.
We acknowledge that other scoring rules exist (e.g.\ other kernel energy scores \cite{gneiting2007strictly} or composite scores \cite{dawid2016minimum, roordink2023scoring}) and they differ in the aspects of the forecast $\hat{P}$ which they evaluate.
For example, kernel scoring rules are associated with the maximum mean discrepancy (MMD), a kernel distance between distributions that can be estimated from samples~\cite{gneiting2007strictly, zawadzki2015nonparametric, masnadi2017strictly}.

As an alternative to the sample-based scoring rules discussed below, one could use scoring rules based on predictive densities such as the log score.
However, these require an explicit density which is unavailable for many generative models and suffer from the curse of dimensionality when gridding high-dimensional support spaces.
Although techniques like density-ratio estimation~\cite{zellinger2025binary} or classifier two-sample tests (C2ST, akin to generative adversarial network discriminators~\cite{uehara2016generative}) can circumvent explicit gridding and computation of densities, they introduce other complexities, such as high-dimensional classifier collapse.

\paragraph{Energy Score.}
The Energy Score~\cite{gneiting2007strictly} is given as
\begin{equation}
\label{eq:energy_score}
\mathrm{ES}_\beta(\hat{P},\mathbf{y}) = \mathbb{E}_{\hat{\mathbf{Y}}\sim \hat{P}}\,\lVert \hat{\mathbf{Y}}-\mathbf{y}\rVert_2^{\beta} - \tfrac{1}{2}\,\mathbb{E}_{\hat{\mathbf{Y}},\hat{\mathbf{Y}}'\sim \hat{P}}\,\lVert \hat{\mathbf{Y}}-\hat{\mathbf{Y}}'\rVert_2^{\beta}.
\end{equation}
The first term rewards if the draws from the predictive distribution are close to the observation.
The second term rewards predictive distributions which are not collapsed.
The Energy Score is strictly proper for $\beta\in(0,2)$ on distributions with finite $\beta$-th moment.
For $\beta=1$ and $d=1$, the Energy Score equals the CRPS.

However, its sensitivity to correlation structures is relatively weak: the Energy Score is reported to respond primarily to errors in location and marginals. Its ability to detect misspecified dependencies diminishes as the dimension $d$ grows \cite{pinson2013discrimination,marcotte2023regions}. The Variogram Score targets the pairwise relationships between coordinates directly~\cite{scheuerer2015variogram}.

We estimate the Energy Score from $M$ samples $\hat{\mathbf{y}}^{(m)} \sim \hat{P}$ (where the superscript indexes independent draws) with the unbiased estimator \cite{ferro2014fair}
\begin{align}
\label{eq:energy_score_samples}
\widehat{\mathrm{ES}}_\beta(\hat{P},\mathbf{y}) = \frac{1}{M}\sum_{m=1}^{M}\lVert\hat{\mathbf{y}}^{(m)}-\mathbf{y}\rVert_2^{\beta} - \frac{1}{2M(M-1)}\sum_{m\neq m'}\lVert\hat{\mathbf{y}}^{(m)}-\hat{\mathbf{y}}^{(m')}\rVert_2^{\beta}.
\end{align}

\paragraph{Variogram Score.}
The Variogram Score (VS) of order $p>0$ with fixed weights $w_{ij}\ge 0$, estimated from $M$ independent forecast draws $\hat{\mathbf{y}}^{(m)}\sim\hat{P}$, is~\cite[Eq.~4]{scheuerer2015variogram}
\begin{equation}
\label{eq:variogram_score}
\mathrm{VS}_p(\hat{P},\mathbf{y}) = \sum_{i=1}^{d}\sum_{j=1}^{d} w_{ij}\Big(\lvert y_i-y_j\rvert^{p} - \frac{1}{M}\sum_{m=1}^{M}\lvert \hat{y}^{(m)}_i-\hat{y}^{(m)}_j\rvert^{p}\Big)^2,
\end{equation}
where, following~\citet{scheuerer2015variogram}, we use $w_{ij}=1$ and $p=0.5$, and also report $p=1$.
The score depends only on pairwise absolute differences, so adding a common constant to all forecast coordinates or flipping all their signs leaves it unchanged; it is therefore not strictly proper.
In the simulations of~\citet[Sec.~3a]{scheuerer2015variogram}, it also detects errors in the marginal means and variances: with $p=0.5$, it detects errors in the means less clearly than the Energy Score, but over- and underdispersion more clearly.

\paragraph{Dawid--Sebastiani Score.}
With estimated mean $\hat{\boldsymbol{\mu}} \in \mathbb{R}^d$ and estimated covariance matrix $\hat{\boldsymbol{\Sigma}} \in \mathbb{R}^{d \times d}$ of the forecast distribution $\hat{P}$, the Dawid--Sebastiani Score (DSS)~\cite{dawid1999coherent} is given as
\begin{equation}
\label{eq:dss}
\mathrm{DSS}(\hat{P},\mathbf{y}) = (\mathbf{y}-\hat{\boldsymbol{\mu}})^\top \hat{\boldsymbol{\Sigma}}^{-1} (\mathbf{y}-\hat{\boldsymbol{\mu}}) + \log\det\hat{\boldsymbol{\Sigma}}.
\end{equation}
The log-determinant term penalizes covariance inflation and rewards concentration; the squared Mahalanobis term penalizes overconfidence and errors that contradict the predicted correlations. The score requires a positive-definite $\hat{\boldsymbol{\Sigma}}$. We estimate $\hat{\boldsymbol{\mu}}$ and $\hat{\boldsymbol{\Sigma}}$ by the sample mean and covariance of the $M$ draws. The resulting estimate of the score is biased for finite $M$ but consistent, i.e.\ it converges to the score of $\hat P$ as $M\to\infty$. The Dawid--Sebastiani Score equals twice the negative log-likelihood of a multivariate Gaussian distribution with the same mean and covariance, up to an additive constant. It is proper with a joint functional $T(\hat{P}) = (\hat{\boldsymbol{\mu}},\hat{\boldsymbol{\Sigma}})$. It is strictly proper on Gaussian forecasts but blind to skewness, multimodality and nonlinear dependence.

\paragraph{Conditional CRPS.}
The scores above evaluate the joint forecast as a whole. The conditional CRPS (cCRPS)~\cite{roordink2023scoring} instead splits the $d$-dimensional problem into $d$ one-dimensional ones, using the same chain-rule factorization on which our chained sampler (\Cref{sec:chaining}) is built. For any fixed ordering $\pi$ of the coordinate indices $\{1, \ldots, d\}$, every joint distribution factorizes exactly into univariate conditionals,
\begin{equation}
P(\mathbf{y} \mid \mathbf{x}_i) = \prod_{t=1}^{d} P\big(y_{\pi(t)} \mid y_{\pi(<t)}, \mathbf{x}_i\big), \qquad y_{\pi(<t)} = \{\, y_{\pi(s)} : s < t \,\},
\label{eq:chain}
\end{equation}
where $y_{\pi(<t)}$ denotes the target components that precede position $t$ in the ordering.
Read from left to right, \Cref{eq:chain} turns the joint forecast into a sequence of univariate questions: what is the distribution of $Y_{\pi(1)}$ given $\mathbf{x}_i$; once $y_{\pi(1)}$ is known, what is the distribution of $Y_{\pi(2)}$; and so on.
The cCRPS scores each answer with the ordinary univariate CRPS, after revealing the \emph{observed} values of the preceding targets.
Writing $\hat F_{t} = \hat F_{Y_{\pi(t)} \mid \mathbf{x}_i,\, y_{i,\pi(<t)}}$ for the predictive cumulative distribution function (CDF) of the $t$-th target in the ordering, given the covariates and the observed preceding targets,
\begin{equation}
\mathrm{cCRPS}(\hat{F}, \mathbf{y}_i \mid \mathbf{x}_i) = \sum_{t=1}^{d} \mathrm{CRPS}\big(\hat F_{t},\, y_{i,\pi(t)}\big),
\qquad
\mathrm{CRPS}(\hat F, y) = \int_{-\infty}^{\infty} \big(\hat F(z) - \mathbf{1}\{y \le z\}\big)^2 \,\mathrm{d}z.
\label{eq:ccrps}
\end{equation}
Two cases make the link to the joint concrete. If a forecast ignores the preceding targets, as the independent strategy does, every factor reduces to its marginal $\hat F_{Y_{\pi(t)} \mid \mathbf{x}_i}$ and the cCRPS coincides with the summed marginal CRPS. If it uses them, a correct coupling concentrates each conditional where the next target actually lands and lowers the score, while a wrong coupling is penalized. The gap between the cCRPS of the chained and the independent forecast therefore measures directly what conditioning on the preceding targets is worth.
For continuous random variables, cCRPS is a strictly proper (composite) scoring rule for the joint distribution of $\mathbf{Y}$ given $\mathbf{X}$~\cite{roordink2023scoring, dawid2016minimum}. Unlike the sample-based scores above, it requires the conditional CDFs themselves, evaluated at the observed $y_{i,\pi(<t)}$, rather than joint samples. We therefore report it only for the chained and independent strategies, whose conditionals follow in closed form from the base model's predictive CDF. For the chained strategy we score each of the $R$ chains (\Cref{sec:chaining}) as its own joint forecast along its own ordering $\pi_r$ and report the mean over $r$. This is the mean cCRPS of the single-chain forecasts, not the cCRPS of their mixture in \Cref{eq:chain-avg}, whose conditionals along one ordering would also require those of the other chains. For the independent strategy the score is the same for every ordering.

\subsection{Composing Multivariate Forecasts from Univariate Models}
\label{sec:wrappers}
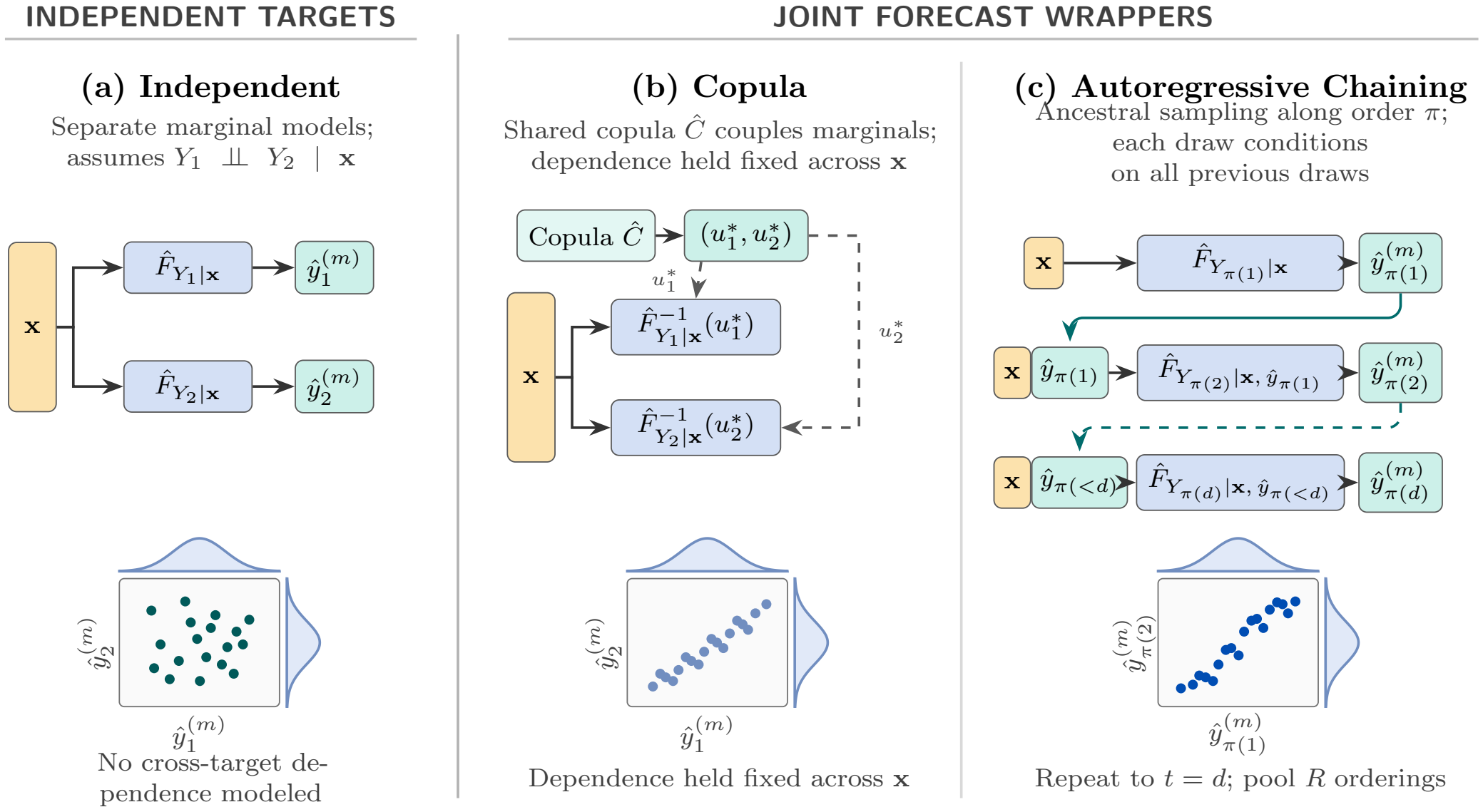
\begin{figure}[!t]
\centering
\resizebox{0.84\textwidth}{!}{%
\begin{tikzpicture}[
    >=Stealth,
    box/.style={
        draw=black!65, rounded corners=2.5pt, minimum height=0.56cm,
        inner xsep=3.5pt, inner ysep=2.5pt, font=\scriptsize, align=center
    },
    covbox/.style={box, fill=contextbg},
    modbox/.style={box, fill=querybg!35},
    drawbox/.style={box, fill=drawbg!55},
    copbox/.style={box, fill=drawbg!30},
    arr/.style={->, thick, black!80},
    dasharr/.style={->, thick, dashed, black!65},
    proparr/.style={->, thick, teal!85!black},
    dashproparr/.style={->, thick, dashed, teal!85!black},
    grouptitle/.style={font=\footnotesize\bfseries\sffamily, align=center, black!75},
    paneltitle/.style={font=\small\bfseries, align=center},
    sublabel/.style={font=\scriptsize, align=center, black!75, text width=4.7cm},
]

\node[grouptitle] at (2.45, 6.30) {INDEPENDENT TARGETS};
\draw[black!25, line width=0.8pt] (0.20, 6.05) -- (4.70, 6.05);

\node[grouptitle] at (11.00, 6.30) {JOINT FORECAST WRAPPERS};
\draw[black!25, line width=0.8pt] (5.70, 6.05) -- (16.30, 6.05);

\begin{scope}[shift={(0,0)}]
    \node[paneltitle] at (2.45, 5.50) {(a) Independent};
    \node[sublabel] at (2.45, 4.90) {Separate marginal models;\\assumes $Y_1 \perp\!\!\!\perp Y_2 \mid \mathbf{x}$};

    \node[covbox, minimum height=1.85cm, minimum width=0.52cm] (covA) at (0.50, 2.90) {$\mathbf{x}$};

    \node[modbox, minimum width=1.40cm] (f1A) at (2.20, 3.55) {$\hat{F}_{Y_1\mid\mathbf{x}}$};
    \node[modbox, minimum width=1.40cm] (f2A) at (2.20, 2.25) {$\hat{F}_{Y_2\mid\mathbf{x}}$};
    \draw[arr] (covA.east) -- ++(0.18,0) |- (f1A.west);
    \draw[arr] (covA.east) -- ++(0.18,0) |- (f2A.west);

    \node[drawbox, minimum width=0.85cm] (s1A) at (3.80, 3.55) {$\hat{y}_1^{(m)}$};
    \node[drawbox, minimum width=0.85cm] (s2A) at (3.80, 2.25) {$\hat{y}_2^{(m)}$};
    \draw[arr] (f1A) -- (s1A);
    \draw[arr] (f2A) -- (s2A);

    \begin{scope}[shift={(1.45, -1.25)}]
        \draw[fill=querybg!25, draw=querybg!85!black, thick, smooth]
            (0, 1.48) -- plot[domain=0:1.75, samples=50] (\x, {1.48 + 0.36*exp(-(\x-0.875)^2/0.16)}) -- (1.75, 1.48) -- cycle;
        \draw[fill=querybg!25, draw=querybg!85!black, thick, smooth]
            (1.83, 0) -- plot[domain=0:1.40, samples=50] ({1.83 + 0.36*exp(-(\x-0.70)^2/0.11)}, \x) -- (1.83, 1.40) -- cycle;

        \draw[draw=black!55, fill=cellbg!35, rounded corners=1.5pt] (0,0) rectangle (1.75, 1.40);
        \clip (0,0) rectangle (1.75, 1.40);
        \foreach \px/\py in {
            0.35/1.05, 0.55/0.30, 0.72/1.15, 0.88/0.28, 1.05/1.00,
            1.25/0.36, 1.42/0.95, 0.45/0.68, 0.85/0.74, 1.18/0.65,
            0.65/0.50, 1.00/0.86, 1.35/0.68, 0.38/0.42, 1.12/0.46,
            0.78/0.92, 0.95/0.54, 1.28/0.82
        } {
            \fill[teal!70!black] (\px, \py) circle (1.55pt);
        }
    \end{scope}
    \node[font=\scriptsize, black!75] at (2.33, -1.55) {$\hat{y}_1^{(m)}$};
    \node[font=\scriptsize, black!75, rotate=90] at (1.19, -0.55) {$\hat{y}_2^{(m)}$};
    \node[sublabel, text width=4.5cm] at (2.45, -2.05) {No cross-target dependence modeled};
\end{scope}

\draw[black!30, thick] (5.15, -2.25) -- (5.15, 6.10);

\begin{scope}[shift={(5.45,0)}]
    \node[paneltitle] at (2.55, 5.50) {(b) Copula};
    \node[sublabel] at (2.55, 4.90) {Shared copula $\hat{C}$ couples marginals;\\dependence held fixed across $\mathbf{x}$};

    \node[copbox, minimum width=1.45cm] (copB) at (1.10, 3.90) {Copula $\hat{C}$};
    \node[drawbox, minimum width=1.35cm] (uB) at (2.85, 3.90) {$(u_1^\ast, u_2^\ast)$};
    \draw[arr] (copB) -- (uB);

    \node[covbox, minimum height=1.85cm, minimum width=0.52cm] (covB) at (0.50, 2.35) {$\mathbf{x}$};

    \node[modbox, minimum width=1.85cm] (inv1B) at (2.30, 2.90) {$\hat{F}_{Y_1\mid\mathbf{x}}^{-1}(u_1^\ast)$};
    \node[modbox, minimum width=1.85cm] (inv2B) at (2.30, 1.80) {$\hat{F}_{Y_2\mid\mathbf{x}}^{-1}(u_2^\ast)$};

    \draw[arr] (covB.east) -- ++(0.18,0) |- (inv1B.west);
    \draw[arr] (covB.east) -- ++(0.18,0) |- (inv2B.west);

    \draw[dasharr] ([xshift=-14pt]uB.south) -- (inv1B.north)
        node[midway, left=2pt, font=\tiny\bfseries, text=black!75] {$u_1^\ast$};
    \draw[dasharr] (uB.east) -- ++(0.55,0)
        -- ++(0,-2.10)
        node[midway, right=2pt, font=\tiny\bfseries, text=black!75] {$u_2^\ast$}
        |- (inv2B.east);

    \begin{scope}[shift={(1.55, -1.25)}]
        \draw[fill=querybg!25, draw=querybg!85!black, thick, smooth]
            (0, 1.48) -- plot[domain=0:1.75, samples=50] (\x, {1.48 + 0.36*exp(-(\x-0.875)^2/0.16)}) -- (1.75, 1.48) -- cycle;
        \draw[fill=querybg!25, draw=querybg!85!black, thick, smooth]
            (1.83, 0) -- plot[domain=0:1.40, samples=50] ({1.83 + 0.36*exp(-(\x-0.70)^2/0.11)}, \x) -- (1.83, 1.40) -- cycle;

        \draw[draw=black!55, fill=cellbg!35, rounded corners=1.5pt] (0,0) rectangle (1.75, 1.40);
        \clip (0,0) rectangle (1.75, 1.40);
        \foreach \px/\py in {
            0.28/0.22, 0.42/0.32, 0.56/0.40, 0.70/0.50, 0.84/0.60,
            0.98/0.70, 1.12/0.80, 1.26/0.90, 1.40/1.02, 1.52/1.12,
            0.50/0.28, 0.78/0.46, 1.05/0.64, 1.32/0.84, 0.64/0.54,
            0.92/0.74, 1.20/0.94, 0.36/0.36
        } {
            \fill[querybg!85!black] (\px, \py) circle (1.55pt);
        }
    \end{scope}
    \node[font=\scriptsize, black!75] at (2.43, -1.55) {$\hat{y}_1^{(m)}$};
    \node[font=\scriptsize, black!75, rotate=90] at (1.29, -0.55) {$\hat{y}_2^{(m)}$};
    \node[sublabel, text width=4.5cm] at (2.55, -2.05) {Dependence held fixed across $\mathbf{x}$};
\end{scope}

\draw[black!15, thick] (10.65, -2.25) -- (10.65, 5.80);

\begin{scope}[shift={(10.95,0)}]
    \node[paneltitle] at (2.75, 5.50) {(c) Autoregressive Chaining};
    \node[sublabel] at (2.75, 4.90) {Ancestral sampling along order $\pi$;\\each draw conditions on all previous draws};

    \node[covbox, minimum width=0.42cm] (c1_x) at (0.60, 3.60) {$\mathbf{x}$};
    \node[modbox, minimum width=2.25cm] (m1C) at (2.75, 3.60) {$\hat{F}_{Y_{\pi(1)}\mid\mathbf{x}}$};
    \node[drawbox, minimum width=0.85cm] (s1C) at (4.50, 3.60) {$\hat{y}_{\pi(1)}^{(m)}$};
    \draw[arr] (c1_x) -- (m1C);
    \draw[arr] (m1C) -- (s1C);

    \node[covbox, minimum width=0.40cm, minimum height=0.56cm, inner xsep=2.5pt, anchor=west] (c2_x) at (0.05, 2.40) {$\mathbf{x}$};
    \node[drawbox, minimum width=0.68cm, minimum height=0.56cm, inner xsep=2.5pt, anchor=west] (c2_y1) at (c2_x.east) {$\hat{y}_{\pi(1)}$};

    \node[modbox, minimum width=2.25cm] (m2C) at (2.75, 2.40) {$\hat{F}_{Y_{\pi(2)}\mid\mathbf{x},\,\hat{y}_{\pi(1)}}$};
    \node[drawbox, minimum width=0.85cm] (s2C) at (4.50, 2.40) {$\hat{y}_{\pi(2)}^{(m)}$};
    \draw[arr] (c2_y1.east) -- (m2C.west);
    \draw[arr] (m2C) -- (s2C);

    \draw[proparr, rounded corners=4pt, shorten >= 1.5pt]
        (s1C.south) -- (s1C.south |- 0, 3.00) -- (c2_y1.north |- 0, 3.00) -- (c2_y1.north);

    \node[covbox, minimum width=0.40cm, minimum height=0.56cm, inner xsep=2.5pt, anchor=west] (cd_x) at (0.05, 1.20) {$\mathbf{x}$};
    \node[drawbox, minimum width=0.68cm, minimum height=0.56cm, inner xsep=2.5pt, anchor=west] (cd_yd) at (cd_x.east) {$\hat{y}_{\pi(<d)}$};

    \node[modbox, minimum width=2.25cm] (mdC) at (2.75, 1.20) {$\hat{F}_{Y_{\pi(d)}\mid\mathbf{x},\,\hat{y}_{\pi(<d)}}$};
    \node[drawbox, minimum width=0.85cm] (sdC) at (4.50, 1.20) {$\hat{y}_{\pi(d)}^{(m)}$};
    \draw[arr] (cd_yd.east) -- (mdC.west);
    \draw[arr] (mdC) -- (sdC);

    \draw[dashproparr, rounded corners=4pt, shorten >= 1.5pt]
        (s2C.south) -- (s2C.south |- 0, 1.80) -- (cd_yd.north |- 0, 1.80) -- (cd_yd.north);

    \begin{scope}[shift={(1.85, -1.25)}]
        \draw[fill=querybg!25, draw=querybg!85!black, thick, smooth]
            (0, 1.48) -- plot[domain=0:1.75, samples=50] (\x, {1.48 + 0.36*exp(-(\x-0.875)^2/0.16)}) -- (1.75, 1.48) -- cycle;
        \draw[fill=querybg!25, draw=querybg!85!black, thick, smooth]
            (1.83, 0) -- plot[domain=0:1.40, samples=50] ({1.83 + 0.36*exp(-(\x-0.70)^2/0.11)}, \x) -- (1.83, 1.40) -- cycle;

        \draw[draw=black!55, fill=cellbg!35, rounded corners=1.5pt] (0,0) rectangle (1.75, 1.40);
        \clip (0,0) rectangle (1.75, 1.40);
        \foreach \px/\py in {
            0.25/0.20, 0.38/0.24, 0.52/0.32, 0.66/0.46, 0.80/0.64,
            0.94/0.82, 1.08/0.96, 1.22/1.06, 1.36/1.12, 1.50/1.15,
            0.60/0.28, 0.88/0.56, 1.15/0.86, 1.42/1.02, 0.74/0.62,
            1.02/0.94, 1.30/1.14, 0.45/0.34
        } {
            \fill[teal!60!blue] (\px, \py) circle (1.55pt);
        }
    \end{scope}
    \node[font=\scriptsize, black!75] at (2.73, -1.55) {$\hat{y}_{\pi(1)}^{(m)}$};
    \node[font=\scriptsize, black!75, rotate=90] at (1.59, -0.55) {$\hat{y}_{\pi(2)}^{(m)}$};
    \node[sublabel, text width=4.6cm] at (2.75, -2.05) {Repeat to $t=d$; pool $R$ orderings};
\end{scope}

\end{tikzpicture}%
}
\caption{\textbf{How the three wrappers generate joint draws.}
(a) The independent sampler draws each coordinate from its marginal separately, so its forecast assumes conditional independence given $\mathbf{x}$; this is a modeling assumption, not a claim about the data.
(b) The copula sampler draws uniforms jointly from one fitted copula and transforms each component through its $\mathbf{x}$-conditional marginal; the copula dependence is held fixed across $\mathbf{x}$.
(c) Chaining draws $Y_{\pi(1)}$ from its marginal, then each next target conditional on $\mathbf{x}$ and all earlier draws. It repeats this process to $t=d$ and pools draws from $R$ orderings.}
\label{fig:sampling_strategies}
\end{figure}

As no released TFM natively predicts a joint distribution, we compose a univariate base model into a joint forecast $\hat P(\cdot\mid\mathbf{x})$ on $\mathbb{R}^d$. Fitted on a training set of input--target pairs with scalar targets, the base model returns a CDF $\hat{F}_{Y_j \mid \cdot}$, with density $\hat P$ and quantile function $\hat F^{-1}_{Y_j \mid \cdot}$. The three modeling strategies below differ in how they couple its outputs; \Cref{fig:sampling_strategies} summarizes how each generates joint draws. We state each strategy's joint density for clarity, but only ever draw samples $\hat{\mathbf{y}}^{(1)},\dots,\hat{\mathbf{y}}^{(M)}\sim\hat P(\cdot\mid\mathbf{x})$, which is all the scoring rules of \Cref{sec:multivariate_scores} require. Throughout, $(\mathbf{x}_i,\mathbf{y}_i)_{i=1}^{N}$ are the training rows, $y_{ij}$ is the $j$-th target of row $i$, and $\mathbf{x}$ is a test input. We write each decomposition below in its population form, without hats: the copula factorization in \Cref{eq:copula} by Sklar's theorem and the chained factorization in \Cref{eq:chain} by the chain rule of probability (Bayes' theorem), both exact for any joint distribution, and the independent factorization in \Cref{eq:independent} whenever the targets are conditionally independent given $\mathbf{x}$. In practice we employ TFMs to estimate the marginal and conditional factors of these decompositions, which requires the hatted notation: we place a hat on every quantity estimated from data---the predictive CDF $\hat F$, its density $\hat P$, and predictive samples $\hat{\mathbf{y}}$---to distinguish them from the true population quantities and the observed outcomes $\mathbf{y}$.

\subsubsection{Independent.}
\label{sec:independent}
Fitting separate models for each target on the corresponding context datasets
$\mathcal{D}_j=\{(\mathbf{x}_i,y_{ij})\}_{i=1}^{N}$, $j=1,\dots,d$, gives
estimated marginal distributions $\hat F_j(\cdot\mid\mathbf{x})$. 
For the independent strategy, a joint density would be represented as the product of the marginal densities:
\begin{equation}
  P(\mathbf{y}\mid\mathbf{x}) = \prod_{j=1}^{d}P_j(y_j\mid\mathbf{x}).
\label{eq:independent}
\end{equation}
For sampling this means that each coordinate is sampled independently,
$\hat y^{(m)}_j\sim\hat F_j(\cdot\mid\mathbf{x})$, assuming mutual conditional independence $Y_1\perp\!\!\!\perp\cdots\perp\!\!\!\perp Y_d\mid\mathbf{X}$ (pairwise conditional independence, $Y_i\perp\!\!\!\perp Y_j\mid\mathbf{X}$ for all $i\neq j$, is not sufficient for $d>2$).

\subsubsection{Copula.}
\label{sec:copula}
The copula sampler uses the estimated marginal distributions $\hat{F}_{Y_j \mid \mathbf{x}}$ and reintroduces the target dependence not explained by $\mathbf{x}$ through a copula. 
By Sklar's theorem for continuous distributions, any joint cumulative distribution function $F$ with continuous marginals $F_1, \ldots, F_d$ factorizes \emph{uniquely} into those marginals and a copula $C : [0,1]^d \to [0,1]$ encoding the dependence,
\begin{equation}
F\big(y_1, \ldots, y_d\mid\mathbf{x}\big) = C\big(F_1(y_1\mid\mathbf{x}), \ldots, F_d(y_d\mid\mathbf{x})\big),
\label{eq:sklar}
\end{equation}
where $C$ is the conditional copula which couples the marginal distributions.
The joint density is the mixed partial derivative of the joint CDF $F$ with respect to all its arguments.
We assume that our estimated marginals have continuous densities and that $F_j \in \mathcal{L}_{\alpha}$.
Following~\citet{gneiting2007strictly}, $\mathcal{L}_{\alpha}$ with $\alpha>1$ denotes the class of probability measures on $\mathbb{R}$ that are absolutely continuous with respect to the Lebesgue measure
$\mu$ and have a $\mu$-density $p$ with $\lVert p\rVert_\alpha = \big(\int p(y)^\alpha \,\mu(\mathrm{d}y)\big)^{1/\alpha}<\infty$.
Differentiating \Cref{eq:sklar} with respect to all $y_j$ using the chain rule and $\partial F_j(y_j)/\partial y_j = P_j(y_j)$ gives
\begin{equation}
  P(\mathbf{y}\mid\mathbf{x})
  =\frac{\partial^d F(y_1,\dots,y_d)}{\partial y_1\cdots\partial y_d}= c(u_1,\dots,u_d\mid\mathbf{x})\prod_{j=1}^{d} P_j(y_j\mid\mathbf{x}),
  \qquad u_j = F_j(y_j\mid\mathbf{x}),
  \label{eq:copula}
\end{equation}
where $c$ is the copula density $c(u_1,\dots,u_d\mid\mathbf{x}) = \frac{\partial^d C(u_1,\dots,u_d\mid\mathbf{x})}{\partial u_1\cdots\partial u_d}$, evaluated at the probability integral transform (PIT) pseudo-observations $u_j$.

In practice, we fit a \emph{non-conditional} copula~\cite{nagler2025simplified} $C(\cdot)\neq C(\cdot\mid\mathbf{x})$ without dependence on the covariates $\mathbf{x}$: a single $\hat{C}$ is estimated once on the training PITs $u_{ij} = \hat{F}_{Y_j \mid \mathbf{x}_i}(y_{ij})$ (pooled across all training rows $i$) rather than being made to depend on $\mathbf{x}_i$. Therefore, the copula dependence structure is assumed constant across the covariate space while the marginals remain fully conditional. Here, we apply a vine copula whose pair-copulas are estimated nonparametrically with transformation local-likelihood (TLL) estimators~\cite{Vatter_pyvinecopulib}, which does not restrict the pair-copulas to a parametric family.
To satisfy the requirement of a continuous density, we interpolate the marginals monotonically similar to \cite{izbicki2026benchmarking}.
Because the marginals are given by tabular foundation models, fitting a marginal places its training rows in the model's in-context set. Evaluating the PIT of such a row with a marginal that already holds it in context then yields an over-concentrated, biased pseudo-observation, which in turn biases the estimated dependence. We therefore estimate the copula by internal cross-validation on out-of-fold PITs: the training rows are split into $K$ folds (we use $K=5$), for each fold the PITs $u_{ij}$ are computed from a marginal fit on the remaining $K-1$ folds only, and $\hat{C}$ is fit on the pooled out-of-fold PITs.
The marginals used at test time are still fit on the full training data; this introduces no in-context bias, since a test row is never part of the training set.
To sample, we draw correlated $(u_1^\ast, \ldots, u_d^\ast) \sim \hat{C}$ and invert each conditional marginal, $y_j^\ast = \hat{F}^{-1}_{Y_j \mid \mathbf{x}_i}(u_j^\ast)$.

\subsubsection{Chained (autoregressive).}
\label{sec:chaining}
The chained strategy uses ancestral sampling~\cite[page 82]{little2019machine} which relies on the chain rule of probability (Bayes' theorem) to factorize the joint distribution~\cite[pages 93, 94]{melsa2013introduction}.

For any fixed permutation $\pi$ of the coordinate indices $\{1, \ldots, d\}$, this gives the factorization of \Cref{eq:chain}, the same one on which the cCRPS is built, and which is exact at the population level \textit{for any permutation} $\pi$.
Where the cCRPS \emph{scores} the factors one at a time, the chained sampler \emph{draws} from them one at a time.
We can view the different permutations $\pi$ as different directed acyclic graphs (DAGs). However, since these graphs are fully connected (sharing the same skeleton and containing no immoralities), they are Markov equivalent, i.e.\ represent the same collection of conditional independence relations~\cite{dawid2010beware}.

In practice we employ a TFM to estimate each conditional factor of \Cref{eq:chain}. For position $t$ we fit it on a \emph{step-dependent} context dataset that retains, for each training row, the covariates together with only those target components up to position $t$ under $\pi$,
\begin{equation}
\mathcal{D}_{\text{context}}^{\pi(\le t)} = \big\{\, \big(\,[\mathbf{x}_i,\, y_{i,\pi(<t)}]\,,\; y_{i,\pi(t)}\,\big) \,\big\}_i, \qquad y_{i,\pi(<t)} = \{\, y_{i,\pi(s)} : s < t \,\},
\label{eq:chain-context}
\end{equation}
i.e.\ the targets $y_{i,\pi(t+1)}, \ldots, y_{i,\pi(d)}$ at positions \emph{after} $t$ are dropped, and the preceding true targets $y_{i,\pi(<t)}$ are moved into the covariates (teacher forcing). We write $\hat{P}_{\mathcal{D}_{\text{context}}^{\pi(\le t)}}$ for the conditional estimated from this dataset; the hat marks that each factor is now a TFM estimate rather than the population conditional of \Cref{eq:chain}.
\citet{klotergens2026tabular} describe two ways to sample autoregressively with a TFM. In the \emph{wide expansion} (\Cref{fig:sample-interface-wide}), each sampled value is appended as a feature column, as in regressor chains, also called input space expansion~\cite{spyromitros2016multi}. In the \emph{long expansion} (\Cref{fig:sample-interface-long}), each training row becomes $d$ rows $(k, \mathbf{x}_i) \mapsto y_{i,k}$, and a test row conditions on its preceding targets through sampled rows $(\pi(s), \mathbf{x}_i) \mapsto \hat{y}_{\pi(s)}$, $s<t$, appended to the context. Expanding the context with samples is how autoregressive neural processes obtain joint predictions~\cite{bruinsma2023autoregressive, hassan2026efficient}, and it is the update step of predictive resampling~\cite{fong2023martingale}, which \citet{nagler2025uncertainty} apply to prior-data fitted networks. The two expansions differ in where a sampled value goes, and this sets their cost. In the wide expansion, a sampled value goes into the test row, as a new feature. The training rows never see it, so the context of each step is encoded once and shared by all draws and all test rows. In the long expansion, a sampled value goes into the context, as a new row. In current TFMs, context rows attend to each other, so a new row changes the encoding of all context rows. The context must then be encoded again after each sampled value and separately for each draw. This is too expensive at benchmark scale, so we use the wide expansion throughout. \citet{hassan2026efficient} propose an autoregressive buffer to avoid this repeated encoding. Since the Energy, Variogram, and Dawid--Sebastiani Scores need only joint samples, Multivariate ScoringBench can evaluate TFMs that use such a buffer without changes.

At prediction time the joint draw is built by \emph{ancestral sampling}: the coordinates are drawn one after another along the ordering $\pi$, and each freshly sampled value is appended to the covariates before the next coordinate is drawn. Concretely, we start from the covariate vector $\mathbf{x}_i$ and, for $t = 1, \ldots, d$,
\begin{enumerate}
\item draw the coordinate at position $t$ from its fitted conditional, $\hat{y}_{\pi(t)} \sim \hat{P}_{\mathcal{D}_{\text{context}}^{\pi(\le t)}}(\,\cdot \mid \hat{y}_{\pi(<t)}, \mathbf{x}_i)$, where $\hat{y}_{\pi(<t)}$ are the coordinates already sampled at positions $1, \ldots, t-1$;
\item append the sampled value $\hat{y}_{\pi(t)}$ to the conditioning set, so that the model for position $t+1$ sees the augmented covariates $[\mathbf{x}_i, \hat{y}_{\pi(\le t)}]$.
\end{enumerate}
The first coordinate ($t=1$) is drawn from $\hat{P}(\,\cdot \mid \mathbf{x}_i)$ alone, since no targets have been sampled yet.
The last coordinate ($t=d$) is conditioned on all $d-1$ previously drawn values (this approach can also be used to generate completely synthetic rows).
After $d$ steps the ordered tuple $(\hat{y}_{\pi(1)}, \ldots, \hat{y}_{\pi(d)})$ is one draw from the estimated chained joint, which instantiates the factorization of \Cref{eq:chain}, and the resulting ensemble thus reflects the learned dependence.
However, in practice for different orders $\pi$, different conditional densities have to be estimated and they differ in estimation difficulty. Furthermore, errors in the density estimation tend to compound along the chain. 
Therefore, it is expected that not every ordering $\pi$ will yield the same joint distribution in practice.
This observation, that not every order $\pi$ results in the same joint distribution was empirically confirmed by~\citet{klotergens2026tabular}.
To desensitize the estimate we average over several random permutations\footnote{Similar to not doing structure learning in the copula approach but using random permutations~\cite{vatter2025throwing}.} $\pi_1, \ldots, \pi_R$, and sample from their mixture by stratified sampling, splitting the ensemble draws evenly across the $R$ chains, 
\begin{equation}
\hat{P}(\mathbf{y} \mid \mathbf{x}_i) = \frac{1}{R} \sum_{r=1}^{R} \prod_{t=1}^{d} \hat{P}_{\mathcal{D}_{\text{context}}^{\pi_r(\le t)}}\big(y_{\pi_r(t)} \mid y_{\pi_r(<t)}, \mathbf{x}_i\big),
\label{eq:chain-avg}
\end{equation}
with $R = 1$ recovering the single-chain factorization. Averaging over permutations may improve the joint estimate, as ensembling probabilistic forecasts can improve probabilistic predictive performance~\cite{hulskamp2026well}. In our benchmark,
we set $R=3$, fitting one chain along the dependence-sorted target order and two along independent random permutations shared across datasets (for $d=2$ where only two orderings exist, both are used, i.e.\ $R=2$).

\section{Multivariate ScoringBench}\label{sec:multivariate-scoringbench}

\subsection{Sample-Based Interface}

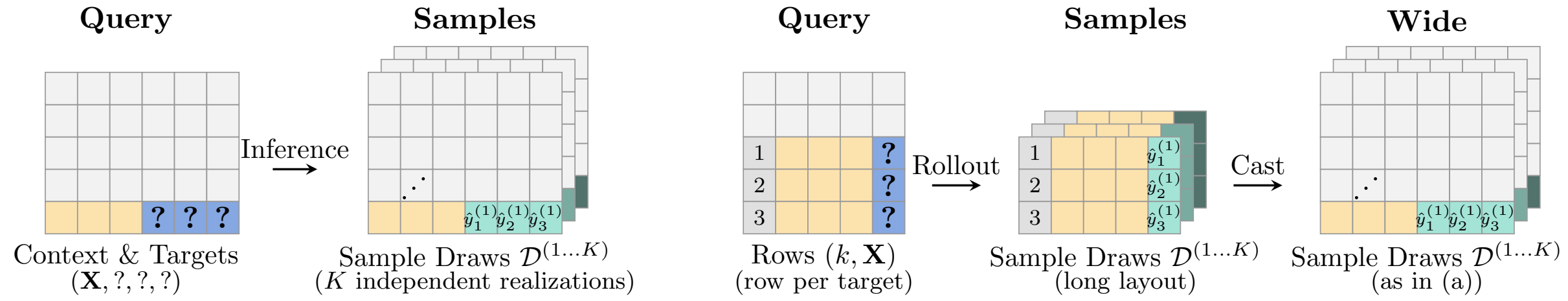
\begin{figure}[htbp]
  \centering
  \begin{subfigure}[b]{0.4\linewidth}
    \centering
  \scalebox{0.8}{%
  \begin{tikzpicture}[scale=0.55, >=stealth]

    \def\w{0.75} 
    \def\h{0.75} 
    \def\cols{5} 
  
    \begin{scope}[shift={(0,0)}]
      \node[font=\bfseries, align=center] at (2.5*\w, 6.6*\h) {Query};

      \foreach \x in {0,...,5} {
        \foreach \y in {1,...,4} {
          \draw[fill=cellbg, draw=cellgrid] (\x*\w, \y*\h) rectangle +(\w,\h);
        }
      }
    
      \draw[fill=contextbg, draw=cellgrid] (0*\w, 0*\h) rectangle +(\w,\h);
      \draw[fill=contextbg, draw=cellgrid] (1*\w, 0*\h) rectangle +(\w,\h);
      \draw[fill=contextbg, draw=cellgrid] (2*\w, 0*\h) rectangle +(\w,\h);
    
      \draw[fill=querybg, draw=cellgrid] (3*\w, 0*\h) rectangle +(\w,\h) node[midway]{\bfseries ?};
      \draw[fill=querybg, draw=cellgrid] (4*\w, 0*\h) rectangle +(\w,\h) node[midway]{\bfseries ?};
      \draw[fill=querybg, draw=cellgrid] (5*\w, 0*\h) rectangle +(\w,\h) node[midway]{\bfseries ?};

      \node[font=\small, align=center] at (2.5*\w, -0.7*\h) {Context \& Targets};
      \node[font=\footnotesize, align=center] at (2.5*\w, -1.5*\h) {($\mathbf{X}, \mathbf{?}, \mathbf{?}, \mathbf{?}$)};
    \end{scope}

    \draw[->, thick, shorten >=6pt, shorten <=6pt] (4.9, 2*\h) -- node[above, font=\small, align=center] {Inference} (6.7, 2*\h);

    \begin{scope}[shift={(7.5, 0)}]
    
      \node[font=\bfseries, align=center] at (2.5*\w + 0.6, 6.6*\h) {Samples};

      \begin{scope}[shift={(0.6, 0.6)}]
        \foreach \x in {0,...,5} {
          \foreach \y in {1,...,4} {
            \draw[fill=cellbg, draw=cellgrid] (\x*\w, \y*\h) rectangle +(\w,\h);
          }
        }
        \draw[fill=contextbg, draw=cellgrid] (0*\w, 0*\h) rectangle +(\w,\h);
        \draw[fill=contextbg, draw=cellgrid] (1*\w, 0*\h) rectangle +(\w,\h);
        \draw[fill=contextbg, draw=cellgrid] (2*\w, 0*\h) rectangle +(\w,\h);
        \draw[fill=drawbg!50!black, draw=cellgrid] (3*\w, 0*\h) rectangle +(\w,\h);
        \draw[fill=drawbg!50!black, draw=cellgrid] (4*\w, 0*\h) rectangle +(\w,\h);
        \draw[fill=drawbg!50!black, draw=cellgrid] (5*\w, 0*\h) rectangle +(\w,\h);
      \end{scope}

      \begin{scope}[shift={(0.3, 0.3)}]
        \foreach \x in {0,...,5} {
          \foreach \y in {1,...,4} {
            \draw[fill=cellbg, draw=cellgrid] (\x*\w, \y*\h) rectangle +(\w,\h);
          }
        }
        \draw[fill=contextbg, draw=cellgrid] (0*\w, 0*\h) rectangle +(\w,\h);
        \draw[fill=contextbg, draw=cellgrid] (1*\w, 0*\h) rectangle +(\w,\h);
        \draw[fill=contextbg, draw=cellgrid] (2*\w, 0*\h) rectangle +(\w,\h);
        \draw[fill=drawbg!75!black, draw=cellgrid] (3*\w, 0*\h) rectangle +(\w,\h);
        \draw[fill=drawbg!75!black, draw=cellgrid] (4*\w, 0*\h) rectangle +(\w,\h);
        \draw[fill=drawbg!75!black, draw=cellgrid] (5*\w, 0*\h) rectangle +(\w,\h);
      \end{scope}

      \begin{scope}[shift={(0, 0)}]
        \foreach \x in {0,...,5} {
          \foreach \y in {1,...,4} {
            \draw[fill=cellbg, draw=cellgrid] (\x*\w, \y*\h) rectangle +(\w,\h);
          }
        }
        \draw[fill=contextbg, draw=cellgrid] (0*\w, 0*\h) rectangle +(\w,\h);
        \draw[fill=contextbg, draw=cellgrid] (1*\w, 0*\h) rectangle +(\w,\h);
        \draw[fill=contextbg, draw=cellgrid] (2*\w, 0*\h) rectangle +(\w,\h);
      
        \draw[fill=drawbg, draw=cellgrid] (3*\w, 0*\h) rectangle +(\w,\h) node[midway]{\tiny $\hat{y}_1^{(1)}$};
        \draw[fill=drawbg, draw=cellgrid] (4*\w, 0*\h) rectangle +(\w,\h) node[midway]{\tiny $\hat{y}_2^{(1)}$};
        \draw[fill=drawbg, draw=cellgrid] (5*\w, 0*\h) rectangle +(\w,\h) node[midway]{\tiny $\hat{y}_3^{(1)}$};
      \end{scope}

      \node[font=\bfseries, rotate=45] at (1.1, 1.1) {$\dots$};

      \node[font=\small, align=center] at (2.5*\w + 0.6, -0.7*\h) {Sample Draws $\mathcal{D}^{(1 \dots K)}$};
      \node[font=\footnotesize, align=center] at (2.5*\w + 0.6, -1.5*\h) {($K$ independent realizations)};

    \end{scope}

  \end{tikzpicture}}
    \caption{Wide layout.}
    \label{fig:sample-interface-wide}
  \end{subfigure}\hfill
  \begin{subfigure}[b]{0.58\linewidth}
    \centering
  \scalebox{0.8}{%
  \begin{tikzpicture}[scale=0.55, >=stealth]
    \def\w{0.75}
    \def\h{0.75}
    \begin{scope}[shift={(0,0)}]
      \node[font=\bfseries, align=center] at (2.5*\w, 6.6*\h) {Query};
      \foreach \x in {0,...,4} {
        \foreach \y in {3,4} {
          \draw[fill=cellbg, draw=cellgrid] (\x*\w, \y*\h) rectangle +(\w,\h);
        }
      }
      \foreach \k/\y in {1/2, 2/1, 3/0} {
        \draw[fill=black!12, draw=cellgrid] (0, \y*\h) rectangle +(\w,\h) node[midway]{\scriptsize $\k$};
        \foreach \x in {1,2,3} {
          \draw[fill=contextbg, draw=cellgrid] (\x*\w, \y*\h) rectangle +(\w,\h);
        }
        \draw[fill=querybg, draw=cellgrid] (4*\w, \y*\h) rectangle +(\w,\h) node[midway]{\bfseries ?};
      }
      \node[font=\small, align=center] at (2.5*\w, -0.7*\h) {Rows $(k, \mathbf{X})$};
      \node[font=\footnotesize, align=center] at (2.5*\w, -1.5*\h) {(row per target)};
    \end{scope}

    \draw[->, thick, shorten >=6pt, shorten <=6pt] (4.0, 1.5*\h) -- node[above, font=\small, align=center] {Rollout} (5.9, 1.5*\h);

    \begin{scope}[shift={(6.4, 0)}]
      \node[font=\bfseries, align=center] at (2.5*\w + 0.6, 6.6*\h) {Samples};
      \foreach \sh/\shade in {0.6/50, 0.3/75} {
        \begin{scope}[shift={(\sh, \sh)}]
          \foreach \y in {0,1,2} {
            \draw[fill=black!12, draw=cellgrid] (0, \y*\h) rectangle +(\w,\h);
            \foreach \x in {1,2,3} {
              \draw[fill=contextbg, draw=cellgrid] (\x*\w, \y*\h) rectangle +(\w,\h);
            }
            \draw[fill=drawbg!\shade!black, draw=cellgrid] (4*\w, \y*\h) rectangle +(\w,\h);
          }
        \end{scope}
      }
      \foreach \k/\y in {1/2, 2/1, 3/0} {
        \draw[fill=black!12, draw=cellgrid] (0, \y*\h) rectangle +(\w,\h) node[midway]{\scriptsize $\k$};
        \foreach \x in {1,2,3} {
          \draw[fill=contextbg, draw=cellgrid] (\x*\w, \y*\h) rectangle +(\w,\h);
        }
        \draw[fill=drawbg, draw=cellgrid] (4*\w, \y*\h) rectangle +(\w,\h) node[midway]{\tiny $\hat{y}_{\k}^{(1)}$};
      }
      \node[font=\small, align=center] at (2.5*\w + 0.6, -0.7*\h) {Sample Draws $\mathcal{D}^{(1 \dots K)}$};
      \node[font=\footnotesize, align=center] at (2.5*\w + 0.6, -1.5*\h) {(long layout)};
    \end{scope}

    \draw[->, thick, shorten >=6pt, shorten <=6pt] (11.0, 1.5*\h) -- node[above, font=\small, align=center] {Cast} (12.9, 1.5*\h);

    \begin{scope}[shift={(13.4, 0)}]
    
      \node[font=\bfseries, align=center] at (2.5*\w + 0.6, 6.6*\h) {Wide};

      \begin{scope}[shift={(0.6, 0.6)}]
        \foreach \x in {0,...,5} {
          \foreach \y in {1,...,4} {
            \draw[fill=cellbg, draw=cellgrid] (\x*\w, \y*\h) rectangle +(\w,\h);
          }
        }
        \draw[fill=contextbg, draw=cellgrid] (0*\w, 0*\h) rectangle +(\w,\h);
        \draw[fill=contextbg, draw=cellgrid] (1*\w, 0*\h) rectangle +(\w,\h);
        \draw[fill=contextbg, draw=cellgrid] (2*\w, 0*\h) rectangle +(\w,\h);
        \draw[fill=drawbg!50!black, draw=cellgrid] (3*\w, 0*\h) rectangle +(\w,\h);
        \draw[fill=drawbg!50!black, draw=cellgrid] (4*\w, 0*\h) rectangle +(\w,\h);
        \draw[fill=drawbg!50!black, draw=cellgrid] (5*\w, 0*\h) rectangle +(\w,\h);
      \end{scope}

      \begin{scope}[shift={(0.3, 0.3)}]
        \foreach \x in {0,...,5} {
          \foreach \y in {1,...,4} {
            \draw[fill=cellbg, draw=cellgrid] (\x*\w, \y*\h) rectangle +(\w,\h);
          }
        }
        \draw[fill=contextbg, draw=cellgrid] (0*\w, 0*\h) rectangle +(\w,\h);
        \draw[fill=contextbg, draw=cellgrid] (1*\w, 0*\h) rectangle +(\w,\h);
        \draw[fill=contextbg, draw=cellgrid] (2*\w, 0*\h) rectangle +(\w,\h);
        \draw[fill=drawbg!75!black, draw=cellgrid] (3*\w, 0*\h) rectangle +(\w,\h);
        \draw[fill=drawbg!75!black, draw=cellgrid] (4*\w, 0*\h) rectangle +(\w,\h);
        \draw[fill=drawbg!75!black, draw=cellgrid] (5*\w, 0*\h) rectangle +(\w,\h);
      \end{scope}

      \begin{scope}[shift={(0, 0)}]
        \foreach \x in {0,...,5} {
          \foreach \y in {1,...,4} {
            \draw[fill=cellbg, draw=cellgrid] (\x*\w, \y*\h) rectangle +(\w,\h);
          }
        }
        \draw[fill=contextbg, draw=cellgrid] (0*\w, 0*\h) rectangle +(\w,\h);
        \draw[fill=contextbg, draw=cellgrid] (1*\w, 0*\h) rectangle +(\w,\h);
        \draw[fill=contextbg, draw=cellgrid] (2*\w, 0*\h) rectangle +(\w,\h);
      
        \draw[fill=drawbg, draw=cellgrid] (3*\w, 0*\h) rectangle +(\w,\h) node[midway]{\tiny $\hat{y}_1^{(1)}$};
        \draw[fill=drawbg, draw=cellgrid] (4*\w, 0*\h) rectangle +(\w,\h) node[midway]{\tiny $\hat{y}_2^{(1)}$};
        \draw[fill=drawbg, draw=cellgrid] (5*\w, 0*\h) rectangle +(\w,\h) node[midway]{\tiny $\hat{y}_3^{(1)}$};
      \end{scope}

      \node[font=\bfseries, rotate=45] at (1.1, 1.1) {$\dots$};

      \node[font=\small, align=center] at (2.5*\w + 0.6, -0.7*\h) {Sample Draws $\mathcal{D}^{(1 \dots K)}$};
      \node[font=\footnotesize, align=center] at (2.5*\w + 0.6, -1.5*\h) {(as in (a))};

    \end{scope}
  \end{tikzpicture}}
    \caption{Long layout.}
    \label{fig:sample-interface-long}
  \end{subfigure}

  \caption{Sample-based evaluation interface of Multivariate ScoringBench. Given an inference query---a covariate context $\mathbf{X}$ with the $d$ multivariate targets left unspecified---each model is queried to produce $K$ independent joint realizations $\mathcal{D}^{(1\dots K)}$ of the targets. Models need only support drawing joint samples conditional on the covariates, not a tractable joint density; these predictive samples are what the multivariate scoring rules consume. (a) Wide layout: the $d$ targets are columns of one row. (b) Long layout: each target is a row with its index $k$; a wrapper casts the draws back into the wide layout before scoring. Given a suitable wrapper, the benchmark is therefore agnostic to whether a model predicts in the wide or the long layout.
  }
  \label{fig:sample-interface}
\end{figure}

We evaluate from samples because the Energy Score,
the Variogram Score, and the Dawid--Sebastiani Score all require the estimation of conditional expectations with respect to the predictive distribution $E_{\hat{\mathbf{Y}}\mid\mathbf{X}}[\cdot]$ (see \Cref{eq:energy_score,eq:variogram_score,eq:dss}).
For Multivariate ScoringBench, this expectation has to be computed in $d>1$ dimensions.
While direct quadrature would require $q^d$ support points (with $q$ support points per dimension),
Monte Carlo estimates have variance that decreases as $M^{-1}$ with the number of independent predictive draws $M$ (independent of the dimension $d$)~\cite{caflisch1998monte}.
We therefore approximate these expectations by Monte Carlo. This handles predictive distributions that are only accessible through samples and avoids both density estimation and grid-based quadrature.
We only require that each model supports drawing joint response samples conditional on the covariates,
without needing a tractable joint density or multivariate CDF (models that do provide densities are supported simply by drawing from them).
Whether a model predicts in a wide layout, with the targets as columns of one row, or in a long layout, with one row per target, does not matter: a wrapper casts long-layout draws into the wide layout (\Cref{fig:sample-interface}). The same interface covers multivariate time series, whose forecasts are commonly stored as three-dimensional tensors with axes (instance, horizon, channel): flattening the $H \times C$ forecast matrix of each instance into a single target vector $\mathbf{y} \in \mathbb{R}^d$ ($d = H \cdot C$) makes this layout applicable as well. Unlike time steps, however, cross-sectional tabular targets have no natural time order, which is why our chained strategy averages over multiple target orderings rather than rolling out along time (\Cref{sec:chaining}), unless specified explicitly.

Furthermore, evaluating via samples enables ancestral sampling strategies for complex multivariate distributions (see \Cref{sec:chaining}).
While the multivariate conditional probability decompositions in \Cref{eq:independent,eq:copula,eq:chain-avg} are formulated using densities to make the composition explicit,
in practice we never reconstruct the true conditional density; we rather draw samples $\hat{\mathbf{y}} \sim \hat{P}(\,\cdot \mid \mathbf{x}_i)$, as illustrated in \Cref{fig:sample-interface}.


To assess whether enough joint draws have been taken, we compute the multivariate potential scale reduction factor (MPSRF) $\hat{R}^{d}$ of Brooks and Gelman~\cite[Sec.~4]{brooks1998general} separately for each test sample, on a random partition of its draws into four chains. We start with $M=600$ draws per test sample and add 500 draws to every test sample until the largest $\sqrt{\hat{R}^{d}}$ over a random subset of up to 512 test samples is below 1.01, or until another 500 draws would exceed the limit of 40{,}000 draws per test sample. In our experiments, the limit was never reached. \Cref{app:mpsrf} gives the definition of $\hat{R}^{d}$ and the reasons for the threshold.

\subsection{Dependency-Screened Dataset Curation and Profile}\label{sec:dataset-curation}

Following the curation principles of recent tabular benchmarks~\cite{erickson2025tabarena, oreshkin2025probabilistic, landsgesell2026scoringbench}, we assemble our core benchmark from real-world multi-target regression datasets across open scientific repositories (GitHub, Zenodo, OpenML, Mendeley, UCI, figshare).
Few OpenML datasets are explicitly described as multi-target, and public multi-target regression datasets are scarce in general~\cite{spyromitros2016multi}.
We therefore searched further repositories and inspected each candidate dataset manually\footnote{The curated suite and its preprocessing pipelines are available at \url{https://github.com/jonaslandsgesell/multitarget_datasets}, where each dataset includes a \texttt{description.json} documenting target selection and provenance.}. This gave 102 non-duplicate multi-target datasets that pass quality control (details in \Cref{app:data-curation}).

Unlike existing benchmarks, we filter for conditional dependence among targets. If the conditional joint distribution factorizes as $P(y_1,\ldots,y_d \mid \mathbf{x}) = \prod_{j=1}^{d} P(y_j \mid \mathbf{x})$ (i.e., $Y_1 \perp\!\!\!\perp \cdots \perp\!\!\!\perp Y_d \mid \mathbf{X}$), independent marginal modeling already recovers the true joint law, leaving no dependence-related gain to measure. On conditionally independent targets, joint scores can penalize spurious dependence but cannot show whether a model captures dependence. To screen candidate datasets, we test the factorization hypothesis via the chain rule using kernel-based conditional independence tests (KCI)~\cite{zhang2011kernel} coupled with a residual distance-correlation effect-size threshold ($\text{dcorr} \ge 0.18$, detailed in \Cref{app:kci,app:sensitivity_analysis}).
\citet{abdelmalak2026mixbench} advocate similar targeted curation for multivariate time series, and~\cite{cais2026hle} likewise select benchmark tasks by difficulty.

\begin{figure}[htbp]
\centering
\begin{tikzpicture}[
    font=\small,
    axis/.style={draw=black!55, line width=0.7pt},
    gridline/.style={draw=black!10, line width=0.5pt},
    tick/.style={font=\scriptsize, text=black!80},
    barlabel/.style={font=\scriptsize\bfseries, text=black!85},
    title/.style={font=\small\bfseries, anchor=west, text=black!90},
    axlabel/.style={font=\scriptsize\bfseries, text=black!75},
    domlabel/.style={font=\scriptsize, anchor=east, align=right, text=black!85},
]

\definecolor{dimTwoFill}{RGB}{217,231,245}
\definecolor{dimTwoEdge}{RGB}{114,163,212}

\definecolor{dimThreeFill}{RGB}{114,163,212}
\definecolor{dimThreeEdge}{RGB}{43,92,143}

\definecolor{dimFourFill}{RGB}{85,142,196}
\definecolor{dimFourEdge}{RGB}{35,77,120}

\definecolor{dimFiveFill}{RGB}{43,92,143}
\definecolor{dimFiveEdge}{RGB}{26,54,93}

\definecolor{domFill}{RGB}{217,231,245}
\definecolor{domEdge}{RGB}{114,163,212}

\begin{scope}[shift={(0,0)}]
    \node[title] at (0.8, 4.55) {(a) Target dimensions};


    \foreach \y/\val in {0.85/5, 1.70/10, 2.55/15, 3.40/20} {
        \draw[gridline] (0.8, {0.6 + \y}) -- (6.4, {0.6 + \y});
        \node[tick, anchor=east] at (0.75, {0.6 + \y}) {\val};
    }
    \node[tick, anchor=east] at (0.75, 0.6) {0};

    \draw[axis] (0.8, 4.1) |- (6.4, 0.6);

    \node[axlabel, anchor=south] at (3.6, -0.25) {Number of target columns};
    \node[axlabel, rotate=90] at (-0.05, 2.3) {Number of datasets};

    \foreach \xidx/\dim/\cnt/\fcol/\ecol in {
        0/2/17/dimTwoFill/dimTwoEdge,
        1/3/8/dimThreeFill/dimThreeEdge,
        2/4/5/dimFourFill/dimFourEdge,
        3/5/1/dimFiveFill/dimFiveEdge,
        4/6/4/dimFiveFill/dimFiveEdge,
        5/7/1/dimFiveFill/dimFiveEdge,
        6/8/1/dimFiveFill/dimFiveEdge,
        7/9/1/dimFiveFill/dimFiveEdge,
        8/11/2/dimFiveFill/dimFiveEdge,
        9/12/1/dimFiveFill/dimFiveEdge,
        10/13/1/dimFiveFill/dimFiveEdge,
        11/16/2/dimFiveFill/dimFiveEdge,
        12/20/1/dimFiveFill/dimFiveEdge,
        13/26/1/dimFiveFill/dimFiveEdge,
        14/34/1/dimFiveFill/dimFiveEdge%
    } {
        \pgfmathsetmacro{\bx}{0.95 + \xidx * 0.355}
        \pgfmathsetmacro{\bh}{\cnt * 0.17}
        \draw[fill=\fcol, draw=\ecol, line width=0.8pt] 
            (\bx, 0.6) rectangle ++(0.26, \bh);
        \node[barlabel, anchor=south] at ({\bx + 0.13}, {0.6 + \bh}) {\cnt};
        \node[tick, rotate=45, anchor=north east, inner sep=1pt] at ({\bx + 0.18}, 0.55) {\dim};
    }
\end{scope}

\begin{scope}[shift={(7.2, 0)}]
    \node[title] at (3.5, 4.55) {(b) Application domains};


    \foreach \x/\val in {1.39/5, 2.78/10, 4.17/15} {
        \draw[gridline] ({3.5 + \x}, 0.6) -- ({3.5 + \x}, 4.1);
        \node[tick, anchor=north] at ({3.5 + \x}, 0.52) {\val};
    }
    \node[tick, anchor=north] at (3.5, 0.52) {0};

    \draw[axis] (3.5, 4.1) |- (8.6, 0.6);

    \node[axlabel] at (6.05, -0.25) {Number of datasets};

    \foreach \yidx/\name/\cnt in {
        0/Engineering \& energy/14,
        1/Biology \& medicine/8,
        2/Environment \& earth science/6,
        3/Economics \& finance/6,
        4/Computing \& informatics/5,
        5/Chemistry \& materials/4,
        6/Transport \& human activity/2,
        7/Astronomy/1,
        8/Social sciences/1%
    } {
        \pgfmathsetmacro{\by}{3.72 - \yidx * 0.365}
        \pgfmathsetmacro{\bw}{\cnt * 0.278}
        \node[domlabel] at (3.42, {\by + 0.12}) {\name};
        \draw[fill=domFill, draw=domEdge, line width=0.8pt] 
            (3.5, \by) rectangle ++(\bw, 0.24);
        \node[barlabel, anchor=west] at ({3.52 + \bw}, {\by + 0.12}) {\cnt};
    }
\end{scope}

\end{tikzpicture}
\caption{Profile of the 47 curated datasets in Multivariate ScoringBench. \textbf{Left:} Catalogued target counts ($2$ to $34$) prior to subsampling target dimension $d\in\{2,3,5,10\}$, yielding $47$, $30$, $16$, and $8$ eligible datasets, respectively.
\textbf{Right:} Application domains across nine categories.}\label{fig:dataset-profile}
\end{figure}
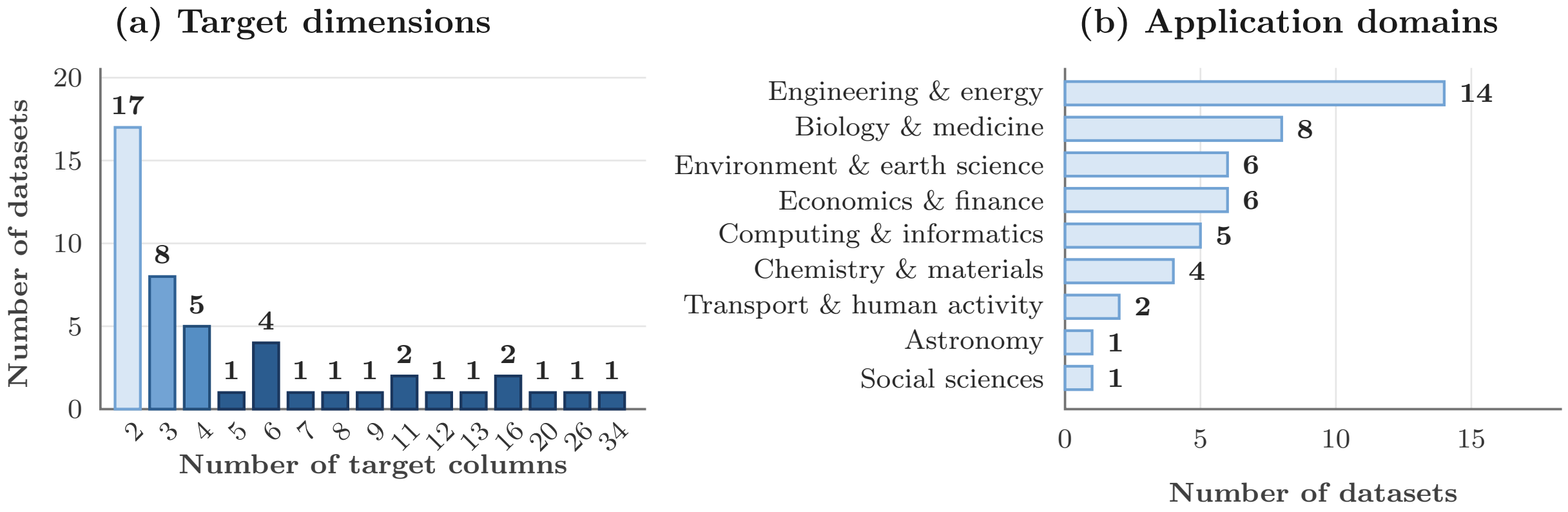

After applying quality control and KCI dependency screening, Multivariate ScoringBench comprises \textbf{47 native multi-target regression datasets} ($d \ge 2$) spanning \textbf{2 to 34 targets across 9 application domains}, including meteorology, energy systems, economics, biology, and engineering (\Cref{fig:dataset-profile} and \Cref{app:dataset-profile}).
Of the 102 multi-target datasets we could identify, only about half (49) pass KCI dependence screening (\Cref{app:kci}). Two of these do not meet our quality bar, which leaves 47. This matches OpenML: a crawl in December 2026 of the 7218 active OpenML datasets\footnote{Counted via the OpenML REST API (\url{https://www.openml.org/api/v1/json/data/list/status/active}), accessed 15 December 2026.} found 24 real-world multi-target regression datasets after deduplication, of which 14 pass the screening.
New datasets can be added if they pass the same screening and quality control.

\section{Experiments and Results}

\subsection{Setup}\label{sec:setup}
We compose three tabular foundation models, TabPFN \cite{grinsztajn2026tabpfn}, RealTabPFN v2.5~\cite{grinsztajn2025tabpfn}, and \mbox{TabICLv2}~\cite{qu2026tabiclv2},
in each of the independent, copula, and chained modeling strategies of \Cref{sec:wrappers},
and add Forest Diffusion~\cite{jolicoeur2024generating} and Distributional Random Forest (DRF)~\cite{cevid2022distributional} as natively multivariate baselines. We are not aware of other natively multivariate baselines for joint distributional regression on tabular data. \Cref{app:excluded} explains why we exclude further multi-target models.
We evaluate on 47 datasets with $d=2$,
on 30 datasets with $d=3$,
on 16 datasets with $d=5$,
and on 8 datasets with $d=10$ targets.
For each dataset, target subsets are selected prefix-consistently based on pairwise residual dependence computed on the curation rows (\Cref{app:dataset-curation}), so evaluating $d \in \{3, 5, 10\}$ monotonically adds targets to the $d=2$ pair without redefining the data split.
Within each, we subsample up to 2400 training and 600 test rows ($n=3000$) as in ScoringBench \cite{landsgesell2026scoringbench}.
We score all models on the original target scale. The Energy and Variogram Scores are not invariant to rescaling individual targets: the scale of each target sets its weight in the score, and standardizing the targets is one way to give them equal weight~\cite{scheuerer2015variogram}. A fixed invertible transformation of the targets keeps the scores proper~\cite{pic2025proper}, so the choice of weighting does not affect propriety. Which weighting is right depends on the use case, for example on the cost of an error in each target. On standardized targets, the strategy order is the same, but within single datasets the Variogram Score ranks change, and joint modeling gains more over the independent strategy (\Cref{app:scale_ablation}).
Models are ranked reusing the established protocols from univariate ScoringBench \cite{landsgesell2026scoringbench} by fold-averaged score and compared with a Friedman test and Nemenyi post-hoc test at $\alpha=0.05$~\cite{demsar2006statistical}.
\Cref{app:cd} shows the critical-difference diagrams.

\begin{figure}[h!]
\centering
\includegraphics[width=0.85\textwidth]{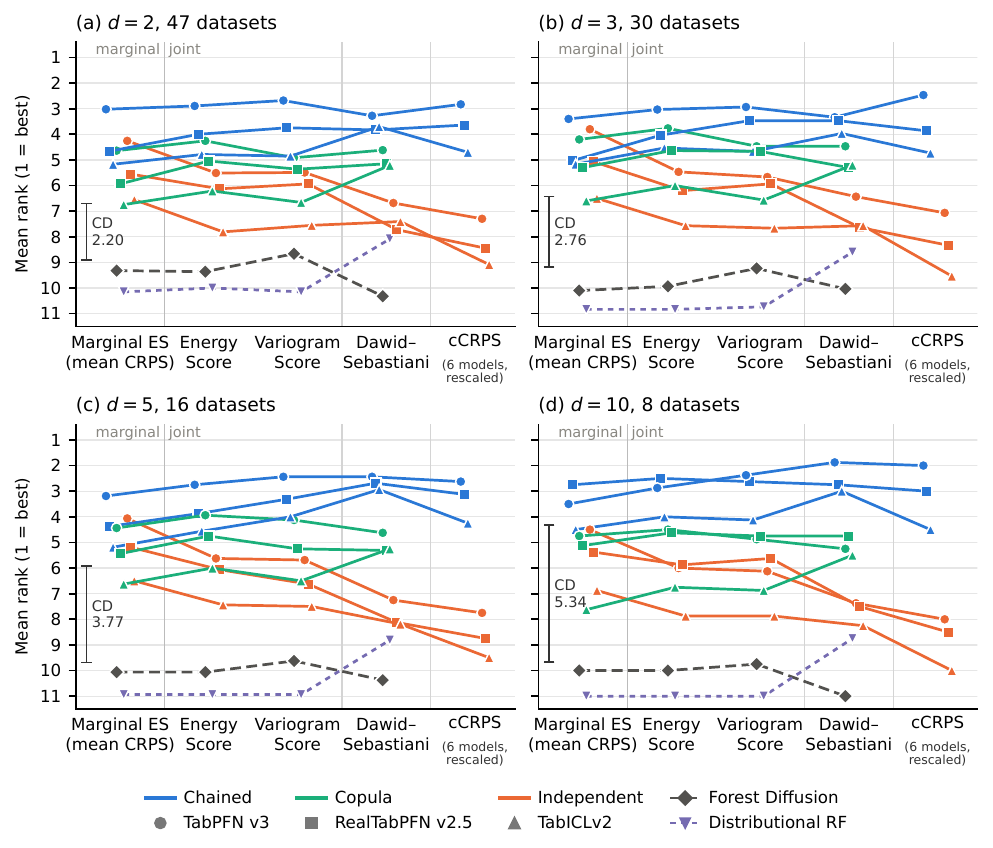}
\caption{\textbf{Marginal scores hide what joint scores reveal.} Mean rank (lower rank is better)
	of every model under four scoring rules.
The first three are ordered by sensitivity to dependence: the marginal Energy Score (mean CRPS) ignores it, the joint Energy Score is weakly sensitive~\cite{pinson2013discrimination}, and the Variogram Score ($p=0.5$) targets it~\cite{scheuerer2015variogram}. The Dawid--Sebastiani Score, behind the second divider, reads only means and covariances. Color: modeling strategy; marker: base model. Copula and independent strategies share their marginals by construction and tie under the marginal score up to Monte Carlo noise, but separate in mean rank under every joint score. The more sensitive a score is to dependence, the more the models group by modeling strategy. Vertical bar: Nemenyi critical difference (CD; $\alpha=0.05$). In plot labels, RF abbreviates random forest.
The rightmost column of each panel shows the conditional CRPS (cCRPS), evaluated for the chained and independent strategies: it ranks these six models among themselves, and their ranks $1$--$6$ are rescaled linearly to the range $1$--$11$ of the other columns, so only the ordering within this column is meaningful.
Forest Diffusion and Distributional Random Forest also rank low under the marginal score, which suggests that weak univariate marginals, rather than native joint modeling as such, explain much of their low joint ranks.
}
\label{fig:rank-shift}
\end{figure}

\subsection{Results}
\label{subsec:results}

\paragraph{Marginal scores do not judge dependence.}
Copula and independent strategies share their marginals by construction and differ only in dependence. The marginal score cannot separate them:
for a given base model the two approaches attain near-identical mean ranks, so a model that ignores dependence entirely can sit among the best (\Cref{fig:rank-shift}).
Under the dependence-sensitive joint scores, the independent strategy drops in rank. A benchmark that reports only marginal scores would miss this.
The conditional CRPS makes the same point directly: for every base model and every target dimension $d$,
chaining outranks its independent counterpart, significantly so in every case (Nemenyi, $\alpha=0.05$), and all three chained models rank ahead of all three independent ones (\Cref{fig:rank-shift}, rightmost column).
Since the conditionals of the independent strategy are just its marginals, the chained--independent gap mainly reflects the value of conditioning on the earlier targets.
Forest Diffusion and DRF model the joint distribution directly, yet rank near the bottom under the summed marginal CRPS (\Cref{fig:rank-shift}). This points to weak marginals. The composed TFMs rank ahead of them without any multivariate pretraining, at the training-set sizes we consider (up to 2400 rows).

\paragraph{Dependence-sensitive scores are most influenced by modeling strategy.}
Under the marginal score, ranks track the univariate base model, consistent with the CRPS ranking of ScoringBench~\cite{landsgesell2026scoringbench}. As a score becomes more sensitive to dependence, the models increasingly group by modeling strategy rather than by base model: under the Variogram Score, for each base model and each $d$, the chained strategy has the best mean rank, followed by copula and then independent (\Cref{fig:rank-shift}). Not all of these gaps are significant: the copula--independent gaps are all within the Nemenyi critical difference (\Cref{app:cd}). The Energy Score sits in between, where a strong base model can still offset a weak dependence model. The Dawid--Sebastiani Score, which reads only means and covariances, keeps the same strategy order while reshuffling base models within each block.

\paragraph{Chaining ranks ahead of the fixed copula.}
For every base model and every $d$, chaining has a better mean rank than the copula strategy under the Variogram Score (\Cref{fig:rank-shift}). A plausible explanation for the gap is that our unconditional copula assumes a dependence structure that is constant across $\mathbf{X}$, whereas chaining can represent covariate-dependent target relationships, which the Variogram Score rewards~\cite{nagler2025simplified}. Our experiments do not isolate this mechanism (\Cref{sec:limitations}).

\paragraph{Chaining also slightly improves point predictions.}
Although its population marginals equal those of independent prediction, chaining also lowers the root mean squared error (RMSE) of the per-target sample mean and the mean absolute error (MAE) of the per-target sample median on most datasets: pooled over the three TFMs, it improves both errors on $64$--$83\%$ of datasets for every $d$ (sign test $p<0.01$ for every $d$), although the median relative gains are small, from about $0.4\%$ at $d=2$ to $1.3$--$1.6\%$ at $d=10$. The copula, which shares the marginals but couples them differently, changes these errors by less than $0.1\%$, which suggests an estimation effect rather than a dependence effect: a sampled earlier target enters the next conditional model as an additional, learned feature, the stacking effect known from regressor chains~\cite{spyromitros2016multi}.

\paragraph{The copula strategy improves coverage at $d=2$.}
We evaluate the empirical coverage of each model's predictive highest-density regions across six nominal levels from $20\%$ to $95\%$ (\Cref{app:hdr-coverage}). At $d=2$ (47 datasets), for every base model, the copula strategy achieves the best mean rank in mean absolute coverage error, outranking its independent counterpart (TabICL: 3.0 vs.\ 5.1; TabPFN~v3: 4.1 vs.\ 6.3; RealTabPFN~v2.5: 5.5 vs.\ 7.7). Copula TabICL attains the lowest overall median coverage error ($3.2\%$, compared to $5.2\text{--}6.9\%$ for independent baselines; see \Cref{tab:hdr-coverage} in \Cref{app:hdr-coverage} for full rankings).

\begin{figure}[h!]
\centering
\includegraphics[width=\textwidth]{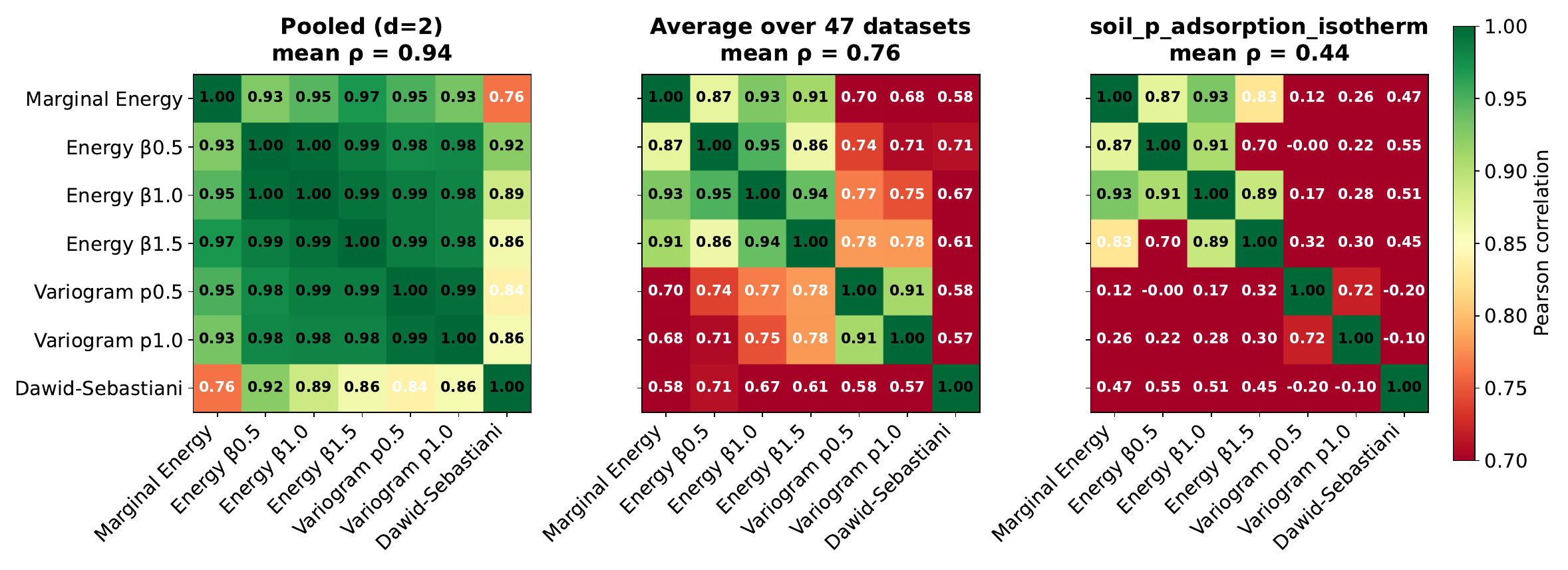}
\caption{Rank agreement across multivariate scoring rules for target dimension $d=2$.
\textbf{Left:} rank correlation $\rho$ (Pearson correlation of model ranks, i.e.\ Spearman correlation) of the mean ranks pooled across all datasets. \textbf{Center:} Benchmark average of dataset-level rank correlation matrices across all 47 core datasets. \textbf{Right:} Minimum-agreement dataset (\texttt{soil\_p\_adsorption\_isotherm}, mean $\rho = 0.44$). Rules within families (Energy Scores, Variogram Scores) exhibit high rank concordance ($\rho \ge 0.86$, and $\rho = 0.91$ for Variogram Scores), whereas cross-family correlations are lower, consistent with different scoring rules capturing different aspects of the joint forecast.}
\label{fig:multivariate-rule-agreement}
\end{figure}

\paragraph{Scoring rule agreement.}
To assess whether multivariate metrics rank models consistently, \Cref{fig:multivariate-rule-agreement} examines rank agreement across scoring rules at $d=2$ (higher dimensions in \Cref{app:dataset-matrices}, \Crefrange{fig:multivariate-rule-agreement-d3}{fig:multivariate-rule-agreement-d10}).
The mean off-diagonal rank correlation $\rho$ is $0.94$ for pooled ranks and $0.76$ averaged across datasets, ranging from $0.44$ on \texttt{soil\_p\_adsorption\_isotherm} to $0.96$ on \texttt{asds\_kaesbach\_catchment\_flow} (\Cref{app:dataset-matrices}, \Crefrange{fig:rule-agreement-part1}{fig:rule-agreement-part2}).
While agreement is high within scoring rule families ($\rho \ge 0.86$ within Energy Scores and $\rho = 0.91$ between the two Variogram Scores), it drops across families ($\rho \approx 0.57$--$0.78$, and $0.68$--$0.78$ between Energy and Variogram Scores).
This is consistent with the two families evaluating different aspects of the joint forecast (overall distance vs.\ pairwise structure), so multivariate benchmarks should report several scoring rules rather than one.

\section{Limitations}
\label{sec:limitations}

A central design choice of Multivariate ScoringBench is the explicit filtering of candidate datasets for conditional target dependence ($p < 0.05$ under KCI and residual distance correlation $\bar{\mathcal{R}}_{\text{dcorr}} \ge 0.18$). This screens out datasets whose targets are near conditionally independent given the covariates.
The observed gains from joint modeling therefore apply to tasks with detected target dependence and should not be expected across all multi-target datasets.

Kernel-based conditional independence tests lose statistical power as the dimension grows~\cite{reddi2014decreasing,shah2020hardness}, so the screen may miss weak dependence in datasets with many targets.

We evaluate only training sets of up to 2400 rows ($n=3000$). This is the regime in which tabular foundation models are strong,
and the ranking may differ for larger datasets. In addition, fewer datasets have many targets:
the results at $d=5$ and $d=10$ rest on 16 and 8 datasets, so the Nemenyi test has little power there.

Finally, our results also concern specific implementations. The implemented copula assumes dependence that does not vary with the covariates, whereas chaining can represent covariate-dependent dependence but inherits errors from its univariate conditionals and some sensitivity to target order despite permutation ensembling. Its stronger joint scores are consistent with this flexibility but do not establish it as the cause.
\section{Conclusion}

We introduced Multivariate ScoringBench, extending ScoringBench from univariate prediction to the evaluation of joint conditional distributions on tabular data. It combines multi-target tasks, sample-based multivariate proper scoring rules, and wrappers that turn univariate predictors into joint samplers—while also admitting native multivariate models without tractable densities.

Independent and copula strategies share their marginals and are indistinguishable under marginal scoring, yet separate under joint scoring. Dependence-sensitive scores largely order models by modeling strategy rather than base model, with chaining ranking best under the Variogram Score on our dependence-screened suite. Strong marginal forecasts therefore do not imply strong joint forecasts. Multivariate scoring rules are not interchangeable: rank agreement is high within a family ($\rho \ge 0.86$) but drops between Energy and Variogram Scores ($\rho \approx 0.68$--$0.78$), so benchmarks should report more than one.

Applications that act on joint events, such as compound climate extremes, joint flood risk or portfolio losses, need such joint predictions. These results therefore motivate tabular foundation models that predict joint distributions natively, as well as more flexible conditional copulas and improved chained compositions. A natural next step is extending the benchmark to panel data with explicit temporal structure.

\section*{Acknowledgements}
We acknowledge discussions with Thibault Vatter and Thomas Nagler about copula-based approaches.

\newpage

\bibliographystyle{plainnat}
\bibliography{references}

\newpage

\appendix

\section{Toy Experiment: Sensitivity to Dependence}
\label{app:toy_experiment}

\paragraph{Aim.} This experiment provides a numerical counterpart to \Cref{fig:transitions_comparison}: can a scoring rule distinguish a forecast with the correct dependence structure from one with the same marginal distributions but an incorrect joint structure? By keeping the theoretical marginals fixed, we isolate dependence as the source of misspecification. We expect the sum of marginal CRPS values to be insensitive to this change, whereas the Energy and Variogram Scores should favor the correct joint distribution in this example.

\paragraph{Setup.} We use a discrete three-dimensional example with no covariates or fitted models. The ground truth generates triplets $\mathbf{Y} = (Y_1, Y_2, Y_3)$ with $Y_1 \sim \text{Uniform}\{1, \ldots, K\}$, $Y_2 = Y_1$, and $Y_3 = K + 1 - Y_1$, where $K=10$. Every coordinate is marginally uniform on the same ten levels, but only ten triplets are possible: the first two coordinates always agree, and the third moves in the opposite direction. We compare two forecast models:
\begin{itemize}
    \item \textbf{Model 1 (Correct):} Draw forecast samples from the true joint distribution, preserving both deterministic relationships.
    \item \textbf{Model 2 (Shuffled):} Draw a separate ensemble from the same joint distribution, then independently permute each coordinate along the forecast-sample axis. This preserves each coordinate's empirical distribution within that ensemble but breaks the original pairing of coordinates, producing triplets that need not satisfy the true relationships.
\end{itemize}
We generate $N=200$ test observations from the ground truth and $M=1000$ forecast samples per observation for each model, using random seed 42. Both models are evaluated against the same observations. Because their ensembles are drawn separately, their empirical marginals need not be exactly equal, even though their theoretical marginals are identical. The construction captures the contrast between structured and disordered samples in the figure, rather than reproducing its schematic marginal shapes.

\paragraph{Scoring Rules.} All scores are computed per observation and then averaged over the test set; lower values are better. We evaluate:
\begin{itemize}
    \item \textbf{Sum of Marginal CRPS:} $\sum_{i=1}^{3} \mathrm{CRPS}(\hat{F}_i,y_i)$, which evaluates each coordinate separately and therefore cannot assess how coordinates are paired.
    \item \textbf{Energy Score:} $\mathrm{ES}_\beta = \mathbb{E}\|\hat{\mathbf{Y}}-\mathbf{y}\|^\beta - \frac{1}{2}\mathbb{E}\|\hat{\mathbf{Y}}-\hat{\mathbf{Y}}'\|^\beta$, with independent forecast draws $\hat{\mathbf{Y}},\hat{\mathbf{Y}}'$ and $\beta=1$ for the main comparison. It evaluates distances between full forecast vectors and observations.
    \item \textbf{Variogram Score:}
    \[
    \mathrm{VS}_p(\hat{P},\mathbf{y}) = \sum_{i=1}^{3}\sum_{j=1}^{3} w_{ij}
    {\left( |y_i-y_j|^p - \mathbb{E}_{\hat{\mathbf{Y}}\sim\hat{P}}|\hat{Y}_i-\hat{Y}_j|^p \right)}^2.
    \]
    We use $p=0.5$ and $w_{ij}=1$ for all ordered pairs, including both $(i,j)$ and $(j,i)$; diagonal terms are zero. The forecast expectation is estimated by averaging over the $M$ samples before squaring the discrepancy. This score directly assesses pairwise differences between coordinates.
\end{itemize}
For the Energy Score and CRPS, expectations involving the observation use all $M$ forecast samples, while expectations involving two forecast draws are approximated using two independent random permutations of the ensemble to form $M$ pairs. Thus, these estimates also contain random-pairing variability.

\paragraph{Results.} \Cref{tab:es_vs_crps} shows that both joint scoring rules favor the correct model in this run: both the Energy Score and the Variogram Score increase after shuffling, the latter far more sharply. The Variogram Score responds directly to the broken relationships: for example, $|y_1-y_2|^{0.5}$ is always zero under the truth and the correct model, but is generally positive in the shuffled forecasts.

The marginal CRPS sums remain close (\Cref{tab:es_vs_crps}). Their small difference reflects the separately sampled ensembles and the random-pair approximation, not sensitivity to dependence. For forecasts with exactly identical marginals, the exact marginal CRPS sums would agree for every observation, regardless of the joint structure. This single-seed experiment illustrates why marginal accuracy alone is insufficient to assess joint forecasts; it is not a statistical significance test or a claim that the Variogram Score identifies every possible dependence error. The absolute magnitudes of different scoring rules are not directly comparable.

\begin{table}[htbp]
\centering
\caption{Mean scores for correct and shuffled joint forecasts with identical theoretical marginals ($K=10$, $N=200$, $M=1000$, seed 42). Lower is better within each row. The Variogram Score uses $w_{ij}=1$ over all ordered pairs. Both joint scores favor the correct dependence structure in this example.}
\label{tab:es_vs_crps}
\begin{tabular}{lcc}
\hline
\textbf{Metric} & \textbf{Model 1 (Correct)} & \textbf{Model 2 (Shuffled)} \\
\hline
Energy Score ($\beta=1$) & 3.0467 & 3.4219 \\
Sum Marginal CRPS & 5.2679 & 5.2647 \\
Variogram Score ($p=0.5$) & 1.9445 & 8.6300 \\
\hline
\end{tabular}
\end{table}

\Cref{tab:es_beta} shows the sensitivity of the Energy Score across different values of $\beta$. Among the tested values, the relative score increase is largest for $\beta=0.5$. At $\beta=2$, the exact score reduces to the squared distance between the forecast mean and the observation, so it cannot distinguish dependence structures with the same mean; the small empirical difference reflects finite forecast samples and the random-pair approximation. The sweep recomputes scores with new random pairings, so its $\beta=1$ estimates differ slightly from \Cref{tab:es_vs_crps}.

\begin{table}[htbp]
\centering
\caption{Energy Scores and shuffled/correct ratios for varying $\beta$ with $M=1000$. Lower scores are better within each row; ratios above one favor the correct model.}
\label{tab:es_beta}
\begin{tabular}{cccc}
\hline
$\beta$ & \textbf{Model 1 (Correct)} & \textbf{Model 2 (Shuffled)} & \textbf{Ratio} \\
\hline
0.5 & 1.1137 & 1.2776 & 1.147 \\
1.0 & 3.0430 & 3.4217 & 1.124 \\
1.5 & 8.9316 & 9.5892 & 1.074 \\
2.0 & 27.9063 & 27.7178 & 0.993 \\
\hline
\end{tabular}
\end{table}

\newpage
\section{Monte Carlo Convergence Check}
\label{app:mpsrf}
To assess whether enough joint draws have been taken, we compute the multivariate potential scale reduction factor (MPSRF) of Brooks and Gelman~\cite[Sec.~4]{brooks1998general} separately for each test sample $(\mathbf{x}_i,\mathbf{y}_i)$. The draws from $\hat P(\cdot\mid\mathbf{x}_i)$ are independent vectors whose components are dependent.
For each test sample, we randomly partition its $M$ joint draws into $m=4$ chains (the sequences of Brooks and Gelman; \citet{vehtari2021rank} recommend running at least four chains by default) of $n=\lfloor M/m\rfloor$ draws each, and write $\boldsymbol{\psi}_{jt}\in\mathbb{R}^d$ for draw $t$ of chain $j$, $\bar{\boldsymbol{\psi}}_{j\cdot}=\frac{1}{n}\sum_{t=1}^{n}\boldsymbol{\psi}_{jt}$ for the mean of chain $j$, and $\bar{\boldsymbol{\psi}}_{\cdot\cdot}=\frac{1}{m}\sum_{j=1}^{m}\bar{\boldsymbol{\psi}}_{j\cdot}$ for the overall mean. Following Brooks and Gelman, the within- and between-chain covariance matrices are
\begin{equation*}
W = \frac{1}{m(n-1)}\sum_{j=1}^{m}\sum_{t=1}^{n}(\boldsymbol{\psi}_{jt}-\bar{\boldsymbol{\psi}}_{j\cdot})(\boldsymbol{\psi}_{jt}-\bar{\boldsymbol{\psi}}_{j\cdot})^\top,
\qquad
B/n = \frac{1}{m-1}\sum_{j=1}^{m}(\bar{\boldsymbol{\psi}}_{j\cdot}-\bar{\boldsymbol{\psi}}_{\cdot\cdot})(\bar{\boldsymbol{\psi}}_{j\cdot}-\bar{\boldsymbol{\psi}}_{\cdot\cdot})^\top,
\end{equation*}
which they pool into the estimate
\begin{equation*}
\hat{V} = \frac{n-1}{n}W + \left(1+\frac{1}{m}\right)B/n
\end{equation*}
of the covariance matrix. They define the MPSRF as the largest scale reduction over all linear projections $\mathbf{a}$ of the target vector,
\begin{equation*}
\hat{R}^{d} = \max_{\mathbf{a}\neq\mathbf{0}} \frac{\mathbf{a}^\top\hat{V}\mathbf{a}}{\mathbf{a}^\top W\mathbf{a}} = \frac{n-1}{n} + \frac{m+1}{m}\lambda_1,
\end{equation*}
where $\lambda_1$ is the largest eigenvalue of $W^{-1}(B/n)$ (their $\hat{R}^{p}$ with $p=d$, Lemma~2). Our chains are random partitions of independent and identically distributed (i.i.d.) draws, not Markov chain Monte Carlo (MCMC) chains started from overdispersed points. There is no burn-in, and $\hat{R}^{d}$ measures the Monte Carlo stability of the estimated spread, not the mixing of a sampler. Brooks and Gelman leave $\hat{R}^{p}$ undefined when $W$ is singular; when $W$ is ill-conditioned, for example for a target coordinate with tied draws, we add a ridge of $10^{-8}$ to its diagonal.
$\hat{R}^{d}$ is a ratio of variances, whereas thresholds for the potential scale reduction factor are stated for its square root. \citet{gelman2004bayesian} consider values below 1.1 acceptable for most examples, ``but for a final analysis in a critical problem, a higher level of precision may be required''. To ensure convergence, we use the stricter threshold $\sqrt{\hat{R}^{d}} < 1.01$, that is, $\hat{R}^{d} < 1.0201$.
We start with $M=600$ draws per test sample, that is, 150 per chain. All test samples share the same number of draws. With the convergence check enabled, we therefore compute $\hat{R}^{d}$ for up to 512 random test samples, drawing a new random subset of test samples and a new random partition into chains at every check, and add 500 draws to every test sample until the largest $\sqrt{\hat{R}^{d}}$ over these test samples is below 1.01, or until another 500 draws would exceed the limit of 40{,}000 draws per test sample. In our experiments, the limit was never reached. The threshold, the maximum over test samples, the subset of 512 test samples, and the numbers of initial, added, and maximal draws are our choices.

\newpage
\section{Dataset Curation and Benchmark Inventory}\label{app:dataset-curation}\label{app:data-curation}\label{app:dataset-profile}
\subsection{Candidate Assembly and Quality Audit}
We assemble candidate multi-target regression datasets from diverse open scientific repositories, including OpenML, Zenodo, Mendeley, and the UCI Machine Learning Repository.

Every candidate dataset passes the following checks:
\begin{itemize}
    \item \textbf{Declared targets, no duplicates:} The targets must be declared as outputs by the data creators or by a paper; we never turn a feature into a target. Each source table enters only once, so train/test splits, subsets and normalized copies of the same data count as one dataset. Duplicates are detected automatically and every reported pair is decided by hand.
    \item \textbf{No leakage, no redundant targets:} No feature may be a copy or exact aggregate of the targets, and no target may be nearly identical to another target ($|\text{corr}| > 0.999$) or a deterministic function of other targets.
    \item \textbf{Continuous targets:} Our models produce continuous predictive distributions, which do not suit discrete targets. We therefore do not use targets with at most $20$ distinct values or with values on a regular grid, such as integer grades (\texttt{uci\_student\_performance}) or counts (\texttt{mulan\_scpf}, \texttt{feldman\_meps\_panel19}).
    \item \textbf{Point masses are kept:} A continuous target with a point mass, such as zero rainfall or zero demand, is kept. The Energy and Variogram Scores are computed from samples and need no density, so such point masses cause no numerical problems.
\end{itemize}

\subsection{Non-Parametric Conditional Independence Screening Protocol}\label{app:kci}
Screening uses a fixed curation subset of $20\%$ of the observations (at most $1000$ rows, NumPy seed 0). The screen only decides which datasets and target orders enter the benchmark; nothing fitted during screening is passed to the models.

For any dataset admitting $d \ge 2$ continuous targets, we evaluate conditional dependence via the following criteria:
\begin{enumerate}
    \item \textbf{Chain-rule factorization test (KCI).} Write $\mathbf{Y}_{<j} = (Y_1,\dots,Y_{j-1})$. By the chain rule, the targets are mutually independent given $\mathbf{X}$, i.e.\ $p(\mathbf{y}\mid\mathbf{x}) = \prod_{j=1}^{d} p(y_j \mid \mathbf{x})$, if and only if
    \begin{equation}
        H_{0,j}:\; Y_j \perp\!\!\!\perp \mathbf{Y}_{<j} \mid \mathbf{X}
        \quad \text{for all } j \in \{2,\dots,d\}.
    \end{equation}
    Marginal dependence between targets is not enough: two targets can be correlated only because both depend on $\mathbf{X}$, and then modeling each target separately given $\mathbf{X}$ is sufficient. We therefore test each block with the kernel conditional independence test (KCI)~\cite{zhang2011kernel}, a nonparametric generalization of partial correlation.

    Let $\tilde{K}$ denote centered Gaussian kernel matrices on the $n$ curation rows. The matrix $R = \varepsilon(\tilde{K}_{\mathbf{X}} + \varepsilon I)^{-1}$ maps a vector to its residual after kernel ridge regression on $\mathbf{X}$. KCI replaces the kernel features of both sides by these residuals, which yields the residual
    kernel matrices $R\tilde{K}R$, and computes
    \begin{equation}
        T_{\mathrm{CI}} = \tfrac{1}{n}\operatorname{Tr}\!\big(R\tilde{K}_{(Y_j,\mathbf{X})}R
        \; R\tilde{K}_{\mathbf{Y}_{<j}}R\big).
    \end{equation}
    $T_{\mathrm{CI}}$ sums the squared sample covariances between the residual features of the two sides, so it is large only if the two sides remain dependent after everything $\mathbf{X}$ explains has been removed. With linear kernels and $\varepsilon \to 0$, $R$ becomes the least-squares residual projection and $T_{\mathrm{CI}}$ reduces to $n$ times the sum of squared partial covariances. Augmenting $Y_j$ with $\mathbf{X}$ follows \citet{zhang2011kernel} and prevents conditional dependencies of opposite sign from cancelling when averaged over
    $\mathbf{X}$. The $p$-value uses their Gamma approximation of the null distribution; a permutation test is not valid here, because permuting $Y_j$ would also break its link to $\mathbf{X}$. We use causal-learn~\cite{zheng2024causal} with its default settings ($\varepsilon = 10^{-3}$). This implementation z-scores every column of $Y_j$, $\mathbf{Y}_{<j}$ and $\mathbf{X}$ before computing the Gaussian kernels, so its default bandwidths, which depend only on the sample size and the dimension, apply to targets on different scales without further normalization. The standardization leaves the tested hypothesis unchanged: it is an affine bijection of each coordinate, and conditional independence is preserved under bijective transformations, i.e.\ $Y_j \perp\!\!\!\perp \mathbf{Y}_{<j} \mid \mathbf{X}$ if and only if $g(Y_j) \perp\!\!\!\perp h(\mathbf{Y}_{<j}) \mid \phi(\mathbf{X})$ for bijective $g$, $h$ and $\phi$, so it can affect the power of the test but not its null $H_{0,j}$. The block $p$-values are combined with a
    Bonferroni correction,
    \begin{equation}
        p_{\text{task}} = \min\!\Big(1,\,(d-1)\min_{j=2,\dots,d} p_j\Big),
    \end{equation}
    which is a valid $p$-value for the global null that $Y_1,\dots,Y_d$ are mutually independent given $\mathbf{X}$. A dataset passes the significance gate if $p_{\text{task}} < \alpha = 0.05$. Only numeric features enter the screen
    (string-coded categorical features are dropped, missing values are median-imputed), so dependence that runs only through a dropped feature can pass the screen.

    \item \textbf{Residual effect-size gate (distance correlation).}
    At large $n$, KCI can reject for practically negligible dependence. We therefore also require a minimum effect size, measured by the distance correlation $\mathcal{R}$~\cite{szekely2007measuring} between target residuals. We compute cross-fitted residuals on the curation split: its $n$ rows are divided into $K=5$ folds (fewer for very small $n$), and for row $i$ in fold $f(i)$
    \begin{equation}
        r_{ij} = y_{ij} - \hat m_j^{(-f(i))}(\mathbf{x}_i),
    \end{equation}
    where $\hat m_j^{(-f)}$ is the regression of target $j$ on $\mathbf{X}$ fitted on the other folds, using histogram-based gradient boosting, or cross-validated ridge regression when there are more than $50$ features. This gives one residual vector $r_j=(r_{1j},\dots,r_{nj})$ per target, and we require
    \begin{equation}
        \bar{\mathcal{R}} = \frac{2}{d(d-1)} \sum_{1 \le j < k \le d}
        \hat{\mathcal{R}}(r_j, r_k) \ge \tau = 0.18.
    \end{equation}
    The distance correlation compares the pairwise distances between rows. With $a^{(j)}_{il} = |r_{ij}-r_{lj}|$ and its U-centered version~\cite{szekely2014partial}
    \begin{equation}
        \tilde A^{(j)}_{il} = a^{(j)}_{il} - \frac{1}{n-2}\sum_{m} a^{(j)}_{im} - \frac{1}{n-2}\sum_{m} a^{(j)}_{ml} + \frac{1}{(n-1)(n-2)}\sum_{m,m'} a^{(j)}_{mm'} \quad (i\neq l),
    \end{equation}
    and $\tilde A^{(j)}_{ii}=0$, we compute
    \begin{equation}
        \hat{\mathcal V}^2(r_j,r_k) = \frac{1}{n(n-3)}\sum_{i\neq l}\tilde A^{(j)}_{il}\tilde A^{(k)}_{il},
        \qquad
        \hat{\mathcal{R}}(r_j,r_k) = \sqrt{\max\!\Big(0,\; \frac{\hat{\mathcal V}^2(r_j,r_k)}{\sqrt{\hat{\mathcal V}^2(r_j,r_j)\,\hat{\mathcal V}^2(r_k,r_k)}}\Big)},
    \end{equation}
    on at most $1500$ randomly chosen rows. $\hat{\mathcal V}^2(r_j,r_k)$ is an unbiased estimate of the squared distance covariance, which is zero if and only if the two residuals are independent. Intuitively, $\hat{\mathcal{R}}$ is large when rows whose residuals are far apart for target $j$ also tend to be far apart for target $k$, so $\bar{\mathcal{R}}$ is the mean dependence between the targets that remains once their conditional means are removed.
    The threshold is a convention: under bivariate normality it corresponds to $|\rho| \approx 0.20$ (Theorem~7 of \citet{szekely2007measuring}), the smallest practically relevant correlation recommended by \citet{ferguson2009effect}, and our results are stable for $\tau \in [0.15, 0.25]$ (\Cref{app:sensitivity_analysis}). Since the residuals only remove the conditional mean, the gate can also respond to
targets whose noise level varies jointly with $\mathbf{X}$. Datasets with $p_{\text{task}} < 0.05$ but $\bar{\mathcal{R}} < \tau$ are labeled \textit{small effect} and excluded from the core suite.
\end{enumerate}

\paragraph{Multiple testing across datasets.} We select datasets by the unadjusted $p_{\text{task}}$ and report Holm-adjusted $p$-values in the released screening metadata. We do not adjust the selection for multiple testing: a dataset that passes by chance has conditionally independent targets, so joint models cannot improve on independent ones there in expectation (\Cref{sec:dataset-curation}). Such false positives therefore dilute the measured benefit of joint modeling rather than inflate it.

\subsection{Target Ordering and Dimensional Flexibility}
For each dataset, we fix one order of its continuous targets and always evaluate the first $d$. The order is computed once on the curation rows. It starts with the pair of targets whose residuals have the highest distance correlation, and then repeatedly adds the target with the highest mean residual distance correlation to the targets already chosen. The tasks at $d=3$, $5$ and $10$ are therefore the datasets with at least $3$, $5$ or $10$ targets, and each extends the $d=2$ pair of the same dataset by further targets.

\subsection{Sensitivity Analysis of the Dependence Threshold}\label{app:sensitivity_analysis}

To verify that benchmark conclusions and model rankings do not sensitively depend on the specific cutoff $\tau = 0.18$, we evaluate the screening protocol across four residual distance correlation thresholds: $\tau \in \{0.15, 0.18, 0.20, 0.25\}$.

\begin{figure}[htbp]
    \centering
    \includegraphics[width=\linewidth]{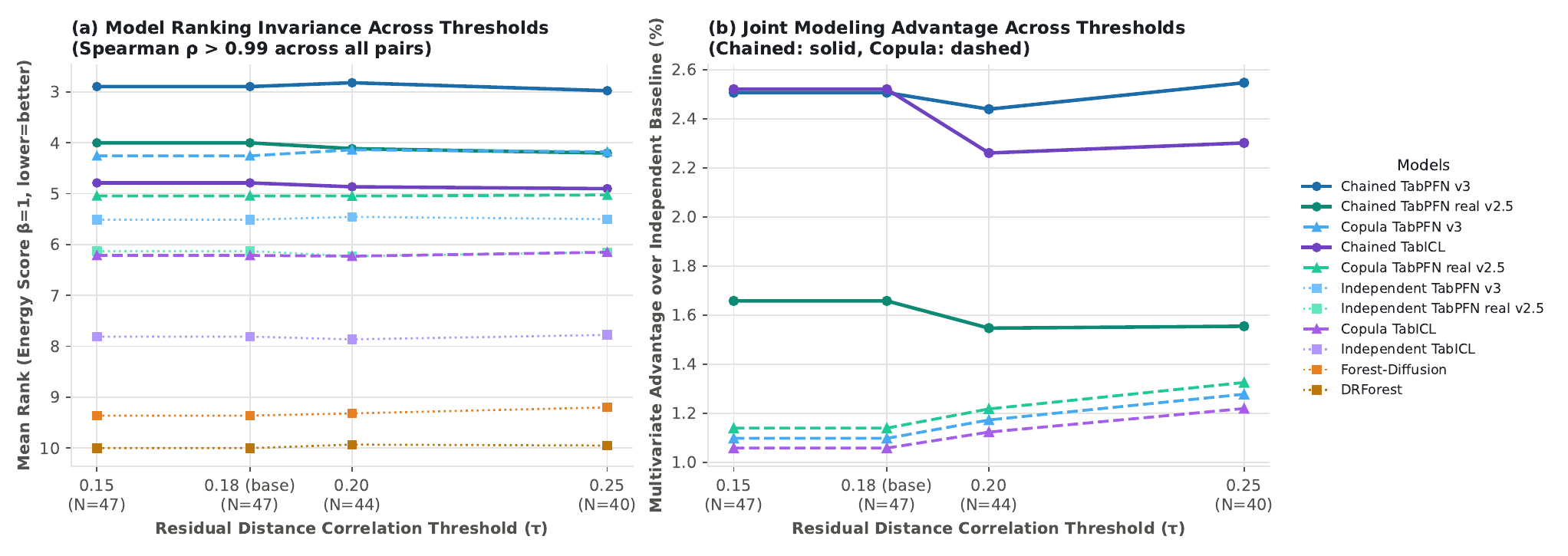}
    \caption{\textbf{Sensitivity to the residual distance correlation threshold $\tau$ ($d=2$).}
    \textbf{(a)} Mean model ranks under the Energy Score remain stable across all thresholds (Spearman rank correlation $\rho \ge 0.99$ across all pairs, and $\rho = 1.000$ between $\tau=0.15$ and $\tau=0.18$). Loosening $\tau$ from $0.18$ to $0.15$ yields the identical suite ($N=47$), while tightening to $0.20$ ($N=44$) and $0.25$ ($N=40$) retains the exact strategy hierarchy.
    \textbf{(b)} The relative performance advantage of joint modeling (chained and copula) over the respective independent baselines stays positive at all evaluated thresholds. DRForest denotes Distributional Random Forest (DRF).}
    \label{fig:dcorr_sensitivity}
\end{figure}

The suite and the model ranking change little with the threshold:
\begin{enumerate}
    \item \textbf{Suite Size and Inclusion Stability:} Loosening the cutoff from $\tau = 0.18$ to $\tau = 0.15$ does not admit any additional dataset in the evaluation suite ($N = 47$ for both). Increasing the threshold to $\tau = 0.20$ and $\tau = 0.25$ excludes only 3 and 7 datasets, respectively ($N = 44$ and $N = 40$).
    \item \textbf{Model Ranking Stability:} Across $\tau \in [0.15, 0.25]$, the mean ranks of the 11 models under the Energy Score barely change (pairwise Spearman rank correlation $\rho \ge 0.98$; see \Cref{fig:dcorr_sensitivity}a). The same performance order holds: autoregressive chaining performs best, followed by copulas and independent baselines.
    \item \textbf{Joint Modeling Advantage:} As shown in \Cref{fig:dcorr_sensitivity}b, the relative score improvement of joint modeling strategies over their independent counterparts is maintained across all thresholds.
\end{enumerate}
The main findings therefore do not depend on the choice $\tau = 0.18$ within this range.

\newpage
\subsection{Core Benchmark Inventory}
\Cref{tab:datasets} summarizes the \textbf{47 unique real-world datasets} of the core Multivariate ScoringBench suite, including dataset identifiers, names, application domains, dimensionalities, sample sizes, and primary bibliographic and repository sources.

\footnotesize
{\small
\setlength{\tabcolsep}{4pt}
\begin{longtable}{@{}p{0.32\textwidth}rrl>{\raggedright\arraybackslash}p{0.36\textwidth}@{}}
\caption{The 47 native multi-target regression datasets of Multivariate ScoringBench. CRAN denotes the Comprehensive R Archive Network.}\label{tab:datasets}\\
\toprule
\textbf{Dataset ID} & \textbf{$d_y$} & \textbf{$N$} & \textbf{Source} & \textbf{Reference} \\
\midrule
\endfirsthead
\caption[]{\textit{The 47 native multi-target regression datasets (continued)}}\\
\toprule
\textbf{Dataset ID} & \textbf{$d_y$} & \textbf{$N$} & \textbf{Source} & \textbf{Reference} \\
\midrule
\endhead
\midrule
\multicolumn{5}{r}{\textit{Continued on next page\dots}} \\
\endfoot
\bottomrule
\endlastfoot
\multicolumn{5}{@{}l}{\textit{Astronomy}} \\
\texttt{\scriptsize rrr\_\allowbreak combo17\_\allowbreak galaxy\_\allowbreak izenman} & 6 & 3,438 & CRAN & \citet{izenman2008modern, pintado2023uncertainty} \\
\addlinespace
\multicolumn{5}{@{}l}{\textit{Biology \& medicine}} \\
\texttt{\scriptsize asds\_\allowbreak courtemanche\_\allowbreak atrial\_\allowbreak biomarkers} & 11 & 295 & GitHub & \citet{coveney2020sensitivity} \\
\texttt{\scriptsize asds\_\allowbreak fourchamber\_\allowbreak heart\_\allowbreak pv} & 20 & 407 & GitHub & \citet{strocchi2023cell} \\
\texttt{\scriptsize asds\_\allowbreak maleckar\_\allowbreak atrial\_\allowbreak biomarkers} & 11 & 286 & GitHub & \citet{coveney2020sensitivity} \\
\texttt{\scriptsize biogen\_\allowbreak adme\_\allowbreak clearance\_\allowbreak efflux} & 3 & 2,428 & GitHub & \citet{fang2023prospective, xue2026probabilistic} \\
\texttt{\scriptsize nhanes\_\allowbreak 2007\_\allowbreak 2012\_\allowbreak spirometry} & 2 & 16,596 & Mendeley & \citet{zavorsky2024refined} \\
\texttt{\scriptsize openml\_\allowbreak iris\_\allowbreak sepalwidth\_\allowbreak petallength} & 2 & 150 & OpenML 42699 & \citet{fisher1936use} \\
\texttt{\scriptsize qtl2\_\allowbreak iron\_\allowbreak f2\_\allowbreak liver\_\allowbreak spleen} & 2 & 284 & GitHub & \citet{grant2006multiple} \\
\texttt{\scriptsize strocchi\_\allowbreak circadapt\_\allowbreak pv} & 26 & 630 & Zenodo 7405335 & \citet{strocchi2023cell} \\
\addlinespace
\multicolumn{5}{@{}l}{\textit{Chemistry \& materials}} \\
\texttt{\scriptsize brgoch\_\allowbreak superhard\_\allowbreak moduli} & 2 & 2,574 & Figshare & \citet{tehrani2018machine} \\
\texttt{\scriptsize edboplus\_\allowbreak suzuki\_\allowbreak conv\_\allowbreak sel} & 2 & 352 & GitHub & \citet{torres2022multi} \\
\texttt{\scriptsize moleculenet\_\allowbreak qm8\_\allowbreak rdkit} & 4 & 21,786 & GitHub & \citet{wu2018moleculenet} \\
\texttt{\scriptsize perovskite\_\allowbreak modules\_\allowbreak pce\_\allowbreak jsc\_\allowbreak ff} & 3 & 332 & Zenodo 19021279 & \citet{luo2026dataset, bu2026machine} \\
\addlinespace
\multicolumn{5}{@{}l}{\textit{Computing \& informatics}} \\
\texttt{\scriptsize inputsens\_\allowbreak poppler} & 2 & 23,680 & Zenodo 6363953 & \citet{lesoil2023input} \\
\texttt{\scriptsize inputsens\_\allowbreak x264} & 4 & 100,000 & Zenodo 6363953 & \citet{lesoil2023input} \\
\texttt{\scriptsize openml\_\allowbreak mlr\_\allowbreak glmnet\_\allowbreak rng} & 2 & 100,000 & OpenML 42455 & \citet{binder2020collecting} \\
\texttt{\scriptsize openml\_\allowbreak mlr\_\allowbreak knn\_\allowbreak rng} & 2 & 100,000 & OpenML 42454 & \citet{binder2020collecting} \\
\texttt{\scriptsize zeus\_\allowbreak gpu\_\allowbreak power\_\allowbreak trace} & 2 & 1,609 & GitHub & \citet{you2023zeus} \\
\addlinespace
\multicolumn{5}{@{}l}{\textit{Economics \& finance}} \\
\texttt{\scriptsize dheur\_\allowbreak feldman\_\allowbreak kc\_\allowbreak house} & 2 & 21,613 & GitHub & \citet{feldman2023calibrated} \\
\texttt{\scriptsize mulan\_\allowbreak atp1d} & 6 & 337 & OpenML 41550 & \citet{spyromitros2016multi} \\
\texttt{\scriptsize mulan\_\allowbreak scm1d} & 16 & 9,803 & OpenML 41485 & \citet{spyromitros2016multi} \\
\texttt{\scriptsize mulan\_\allowbreak scm20d} & 16 & 8,966 & OpenML 41486 & \citet{spyromitros2016multi} \\
\texttt{\scriptsize uci\_\allowbreak residential\_\allowbreak building} & 2 & 372 & UCI & \citet{rafiei2016novel, rafiei2018novel} \\
\texttt{\scriptsize uci\_\allowbreak stock\_\allowbreak portfolio} & 6 & 315 & UCI & \citet{liu2017using} \\
\addlinespace
\multicolumn{5}{@{}l}{\textit{Engineering \& energy}} \\
\texttt{\scriptsize airgap\_\allowbreak windage\_\allowbreak heat\_\allowbreak transfer\_\allowbreak cfd} & 3 & 1,200 & Mendeley & \citet{ikhlaq2025estimation, ikhlaq2025dataset} \\
\texttt{\scriptsize cts\_\allowbreak cylinder\_\allowbreak buckling\_\allowbreak doe} & 3 & 2,000 & Zenodo 6468687 & --- \\
\texttt{\scriptsize fbpic\_\allowbreak lpa\_\allowbreak multiobjective} & 3 & 2,443 & Zenodo 7565882 & \citet{irshad2023multi} \\
\texttt{\scriptsize htgr\_\allowbreak microreactor\_\allowbreak quadrant\_\allowbreak flux} & 4 & 751 & GitHub & \citet{price2022multiobjective} \\
\texttt{\scriptsize icub\_\allowbreak dyn\_\allowbreak 2} & 6 & 20,000 & Zenodo 344894 & \citet{camoriano2016incremental} \\
\texttt{\scriptsize mulan\_\allowbreak enb} & 2 & 768 & OpenML 41553 & \citet{spyromitros2016multi} \\
\texttt{\scriptsize mulan\_\allowbreak slump} & 3 & 103 & OpenML 41558 & \citet{spyromitros2016multi} \\
\texttt{\scriptsize nrel\_\allowbreak fowt\_\allowbreak fatigue\_\allowbreak del} & 7 & 50,000 & Zenodo 24174068 & \citet{graf2016high} \\
\texttt{\scriptsize piezo\_\allowbreak quadfinger\_\allowbreak harvester} & 4 & 5,460 & Figshare & \citet{pesaresi2026single} \\
\texttt{\scriptsize plate\_\allowbreak bolted\_\allowbreak natural\_\allowbreak frequencies} & 3 & 128 & Mendeley & \citet{tufisi2026artificial} \\
\texttt{\scriptsize pvd\_\allowbreak alcu\_\allowbreak apc\_\allowbreak spc\_\allowbreak metrology} & 34 & 5,208 & Zenodo 23442538 & \citet{mevic2025application, mevic2025human, mevic2026apcspc} \\
\texttt{\scriptsize shanghai\_\allowbreak residential\_\allowbreak cooling\_\allowbreak heating} & 2 & 2,560 & Mendeley & \citet{chen2026shanghai} \\
\texttt{\scriptsize u3a\_\allowbreak cold\_\allowbreak region\_\allowbreak design\_\allowbreak 12obj} & 12 & 1,897 & Mendeley & \citet{liu2026u3a} \\
\texttt{\scriptsize uci\_\allowbreak tetouan\_\allowbreak power} & 3 & 52,416 & UCI & \citet{salam2018comparison} \\
\addlinespace
\multicolumn{5}{@{}l}{\textit{Environment \& earth science}} \\
\texttt{\scriptsize asds\_\allowbreak kaesbach\_\allowbreak catchment\_\allowbreak flow} & 9 & 10,050 & GitHub & \citet{erdal2019global} \\
\texttt{\scriptsize camels\_\allowbreak us\_\allowbreak signatures} & 13 & 671 & Zenodo 15529996 & \citet{addor2017camels, addor2018ranking} \\
\texttt{\scriptsize dheur\_\allowbreak calcofi\_\allowbreak salinity\_\allowbreak temperature} & 2 & 100,000 & GitHub & \citet{del2025nonparametric} \\
\texttt{\scriptsize meuse\_\allowbreak heavy\_\allowbreak metals} & 4 & 155 & GitHub & \citet{pebesma2004multivariable} \\
\texttt{\scriptsize mulan\_\allowbreak rf1} & 8 & 9,125 & OpenML 41483 & \citet{spyromitros2016multi} \\
\texttt{\scriptsize soil\_\allowbreak p\_\allowbreak adsorption\_\allowbreak isotherm} & 5 & 147 & Zenodo 15854383 & \citet{iatrou2025machine} \\
\addlinespace
\multicolumn{5}{@{}l}{\textit{Social sciences}} \\
\texttt{\scriptsize heplots\_\allowbreak nlsy\_\allowbreak achievement} & 2 & 243 & CRAN & \citet{friendly2007he} \\
\addlinespace
\multicolumn{5}{@{}l}{\textit{Transport \& human activity}} \\
\texttt{\scriptsize nyc\_\allowbreak taxi\_\allowbreak dropoff} & 2 & 61,286 & GitHub & \citet{wang2022probabilistic} \\
\texttt{\scriptsize uci\_\allowbreak porto\_\allowbreak taxi\_\allowbreak destination} & 2 & 100,000 & UCI & \citet{brebisson2015artificial, moreira2013predicting} \\
\end{longtable}
}

\clearpage
\section{Effect of Dependency Screening}
\label{app:suite_a_ablation}
In multivariate probabilistic regression, joint models can only outperform independent baselines if target coordinates exhibit genuine conditional dependence given features $\mathbf{X}$. On conditionally independent targets, a product of independent marginals is already optimal; modeling cross-target correlations expends capacity on spurious patterns without predictive benefit.

To test this principle, we evaluate all models across our complete pool of $100$ clean multi-target regression datasets, comparing the KCI-screened Core Suite ($N=47$, significant conditional dependence) against the excluded tasks ($N=53$, absent or negligible dependence). The Energy Score is only weakly sensitive to dependence, as the toy experiment (\Cref{app:toy_experiment}, \Cref{tab:es_vs_crps}) and the literature~\cite{pinson2013discrimination,marcotte2023regions} show, so we also report the Variogram Score, which targets dependence directly~\cite{scheuerer2015variogram}.

\begin{table}[htbp]
\centering
\small
\caption{\textbf{Copula versus independent strategy on Screened Core ($N=47$) and Excluded tasks ($N=53$)} under the Energy Score ($\beta=1$) and the Variogram Score ($p=1$). Win rate: share of datasets on which the copula strategy scores better than the independent strategy with the same base model. Gain: mean relative improvement of the score. On the excluded tasks, both the win rate and the gain are much smaller.}
\label{tab:suite_a_ablation}
\begin{tabular}{lcccc}
\toprule
 & \multicolumn{2}{c}{\textbf{Win rate}} & \multicolumn{2}{c}{\textbf{Gain}} \\
\cmidrule(lr){2-3}\cmidrule(lr){4-5}
\textbf{Base model} & \textbf{Core} & \textbf{Excluded} & \textbf{Core} & \textbf{Excluded} \\
\midrule
\multicolumn{5}{l}{\textit{Energy Score ($\beta=1$)}} \\
TabPFN v3        & \textbf{79\%} & 60\% & \textbf{+1.1\%} & +0.2\% \\
TabPFN real v2.5 & \textbf{77\%} & 64\% & \textbf{+1.1\%} & +0.2\% \\
TabICL           & \textbf{85\%} & 51\% & \textbf{+1.1\%} & +0.1\% \\
\midrule
\multicolumn{5}{l}{\textit{Variogram Score ($p=1$)}} \\
TabPFN v3        & \textbf{60\%} & 47\% & \textbf{+5.2\%} & +2.0\% \\
TabPFN real v2.5 & \textbf{51\%} & 45\% & \textbf{+5.2\%} & +1.6\% \\
TabICL           & \textbf{66\%} & 49\% & \textbf{+5.4\%} & +1.7\% \\
\bottomrule
\end{tabular}
\end{table}

\paragraph{Key Takeaways.}
\begin{itemize}
    \item \textbf{Joint modeling pays off only where dependence is detected:} under both scores, the copula strategy wins less often and gains less on the excluded tasks than on the Core Suite (\Cref{tab:suite_a_ablation}).
    \item \textbf{Why copula:} to show the effect of evaluating forecasts on datasets with and without reported conditional dependence between the targets, we compare the copula strategy, because it keeps the marginals of the independent strategy, so any difference can be attributed to the joint modeling. The chained strategy gains even more: on the Core Suite, it beats the independent strategy more often and by more than the copula strategy, under both scores.
\end{itemize}

\noindent \textbf{Conclusion.} On tasks without detected conditional dependence, joint modeling gives only a small benefit. Benchmarks on unscreened suites therefore dilute the differences between joint and independent models. KCI screening selects the tasks on which these differences are measurable.

\section{Excluded Methods}
\label{app:excluded}
Multi-target prediction of a mean estimate is not the same as joint probabilistic forecasting: a mean estimate for each target says nothing about the spread or shape of the joint distribution, nor about the dependence between targets. We exclude the following methods because they do not give a joint predictive distribution over regression targets that we can score:
\begin{itemize}
    \item \textbf{TabPFN and TabICL} return univariate predictive distributions only. Such univariate models can serve as base models, but they do not model the coupling between the marginals: by Sklar's theorem~\cite{sklar1959fonctions} (\Cref{eq:sklar}), the joint distribution needs a copula (or an equivalent approach) in addition to the marginals.
    \item \textbf{TabPFN-MT}~\cite{cureton2026tabpfnmt}, a multi-target variant of TabPFN, is for classification only: it predicts one categorical distribution per task and factorizes the joint as conditionally independent over tasks. Our benchmark has continuous regression targets.
    \item \textbf{XGBoost vector-leaf trees}~\cite{chen2016xgboost}, the multi-target variant of XGBoost, fit one tree for all targets, but each leaf holds a vector of mean estimates. This gives no predictive distribution.
    \item \textbf{LimiX-2}~\cite{zhang2026limix} returns a point estimate per target for regression and per masked cell for imputation. In our tests, it could not draw samples of several targets that depend on each other given $\mathbf{x}$, so we did not include it.
    \item \textbf{Lattice-MT}~\cite{liu2026lattice} handles continuous targets. In its released code, \texttt{predict} returns one point estimate per target, the mean of that target's predicted quantiles, and \texttt{predict\_multi\_target} adds a separate vector of quantiles for each target. Target tokens attend to each other inside the network, but nothing in the output couples the target distributions, and there is no method to draw joint samples.
    \item \textbf{MultiTab}~\cite{sinodinos2026multitab} predicts a point estimate of the mean per task (one output per head, trained with a mean squared error loss), so it gives no predictive distribution.
    \item \textbf{PathFM}~\cite{yao2026pathfm} samples joint trajectories over time and channels, so it gives a joint predictive distribution. However, it is a time series model: it needs temporally ordered inputs and does not apply to tabular rows.
    \item \textbf{TabMosaic}~\cite{kim2026tabmosaic} models the joint conditional distribution of an arbitrary set of cells with in-context diffusion, so it can sample several targets jointly. However, it was not evaluated on multi-target regression, and neither its code nor its weights were public at the time of writing.
\end{itemize}
\citet{klotergens2026tabular} chain TFMs as our chained strategy does, but test whether a TFM agrees with itself: \emph{marginalization consistency} (the law of total probability) and \emph{factorization consistency} (the chain rule gives the same joint for every target order). They measure both as total variation distances between the model's own predictive distributions, not by scoring the joint forecast against observed outcomes. We refer to some of their finding in \Cref{sec:chaining}: all target orders are Markov equivalent at the population level, but the estimated joints differ between orders in practice. 

\clearpage
\section{Sensitivity to Target Scale}
\label{app:scale_ablation}
The Energy and Variogram Scores are not invariant to rescaling individual targets: the scale of each target sets its weight in the score (\Cref{sec:setup}). To check that our conclusions do not depend on the units of the targets, we standardize every target to zero mean and unit variance, refit all models on the standardized targets, and score them on this scale for the $d=2$ suite. In every fold, the mean and standard deviation of each target are computed on the training fold only. The same map transforms the training and the test targets of that fold, and all models share it, so no information from the test fold enters the transformation. The comparison therefore includes both the change in target weights and the effect of refitting the models. \Cref{tab:scale_ablation} compares the rankings on the two scales, both pooled over datasets and within each dataset.
\begin{table}[htbp]
\centering
\small
\caption{\textbf{Target standardization keeps the strategy order but changes within-dataset rankings under the Variogram Score} ($d=2$, 47 datasets). \textbf{Spearman $\rho$, pooled:} Spearman correlation between the mean ranks of all 11 models on the original and the standardized scale. \textbf{Per-dataset:} the same correlation computed within each dataset, median (minimum) over datasets. \textbf{Same order:} number of base models (TabPFN v3, TabPFN real v2.5, TabICL) for which the order of the mean ranks of the three strategies is the same on both scales; on every joint scoring rule this order is chained $\succ$ copula $\succ$ independent, and on the coverage error it is copula $\succ$ chained $\succ$ independent. \textbf{Best changes:} number of (dataset, base model) pairs, out of $47 \times 3 = 141$, in which a different strategy scores best on the standardized scale. \textbf{Copula wins:} share of datasets on which the copula strategy beats the independent strategy with the same base model. Each entry gives the lowest and the highest of the three shares (one per base model), on the original and on the standardized scale; for example, 51--66 means that the share is between $51\%$ and $66\%$ for every base model.}
\label{tab:scale_ablation}
\begin{tabular}{@{}llcccccc@{}}
\toprule
 & & \multicolumn{2}{c}{\textbf{Spearman} $\boldsymbol{\rho}$} & \textbf{Same} & \textbf{Best} & \multicolumn{2}{c}{\textbf{Copula wins (\%)}} \\
\cmidrule(lr){3-4}\cmidrule(lr){7-8}
\multicolumn{2}{@{}l}{\textbf{Scoring rule}} & \textbf{Pooled} & \textbf{Per-dataset} & \textbf{order} & \textbf{changes} & \textbf{Original} & \textbf{Standardized} \\
\midrule
Energy Score    & $\beta=0.5$ & 1.00 & 0.99 (0.44)    & 3/3 & 13/141 & 81--89 & 89--91 \\
                & $\beta=1$   & 0.99 & 0.98 (0.26)    & 3/3 & 19/141 & 77--85 & 85--87 \\
                & $\beta=1.5$ & 0.97 & 0.99 (0.23)    & 3/3 & 23/141 & 68--72 & 79--81 \\
\addlinespace
Variogram Score & $p=0.5$     & 0.96 & 0.82 ($-0.09$) & 3/3 & 38/141 & 53--60 & 83--87 \\
                & $p=1$       & 0.96 & 0.80 ($-0.41$) & 3/3 & 36/141 & 51--66 & 81--85 \\
\addlinespace
\multicolumn{2}{@{}l}{Dawid--Sebastiani Score}      & 1.00 & 1.00 (0.88) & 3/3 & 3/141 & 94--96 & 91--96 \\
\midrule
\multicolumn{2}{@{}l}{Mean marginal coverage error} & 1.00 & 1.00 (0.86) & 3/3 & 6/141 & 81--89 & 83--89 \\
\bottomrule
\end{tabular}
\end{table}

\paragraph{Benchmark-level conclusions hold on both scales.} On every joint scoring rule, the order chained $\succ$ copula $\succ$ independent holds for each base model, Chained TabPFN v3 ranks best under the Energy and Variogram Scores, and all composed TFMs rank ahead of the two native baselines. The pooled rank correlation is at least $0.96$.

\paragraph{Within single datasets, the Variogram Score depends on the scale.} Its per-dataset rank correlation has a median of $0.80$--$0.82$ and is negative on some datasets, and the best strategy changes in $36$--$38$ of $141$ pairs (about $26\%$). The Energy Score changes less ($13$--$23$ pairs). Under an affine map of the targets, the Dawid--Sebastiani Score of every forecast shifts by the same constant, so its few changes ($3$ pairs) can come only from refitting the models. Refitting therefore has a small effect, and most of the change under the Variogram Score comes from the new weights of the targets.

\paragraph{Standardization favors joint modeling under the Variogram Score.} On the standardized scale, the independent strategy loses $0.5$--$1.6$ mean ranks under the Variogram Score, and the copula strategy beats it on $81$--$87\%$ of the datasets instead of $51$--$66\%$. For components with different units, \citet[Sec.~2]{scheuerer2015variogram} note the option of standardizing them, but also that in some applications a problem-specific transformation may be better.

\clearpage
\section{Sample-Based Highest-Density-Region Coverage}
\label{app:hdr-coverage}
In addition to the proper scoring rules, we report the empirical coverage of each model's predictive central regions at the nominal levels $\tau \in \{0.2, 0.4, 0.6, 0.8, 0.9, 0.95\}$, the multivariate analogue of univariate central-interval coverage. Coverage is a diagnostic, not a proper scoring rule, so we read it alongside the scoring rules.

\paragraph{Choice of central region.} In $\mathbb{R}^d$ there is no canonical ``central'' region, so many constructions exist against which coverage can then be tested. Examples are ellipsoids based on the Mahalanobis distance, regions derived from depth or distance functions, center-outward quantile contours based on optimal transport~\citep{del2025nonparametric,hallin2026quantiles}, and the regions built by multi-output conformal methods~\citep{feldman2023calibrated,dheur2025unified}. We use highest-density regions (HDRs) because they can handle multimodal predictive distributions. For a density $f$, the level-$\tau$ HDR is $\{\mathbf{y} : f(\mathbf{y}) \geq t_\tau\}$, with $t_\tau$ the largest constant for which the region has probability at least $\tau$. Of all regions with this probability, it has the smallest possible volume~\citep{hyndman1996computing}. For a multimodal distribution, an HDR often consists of several disjoint parts, which shows structure that other probability regions mask~\citep{hyndman1996computing}. An observation that falls in an empty gap between two predicted modes is therefore counted as \emph{outside} the region.

\paragraph{Computation.} We estimate the HDRs with the density-quantile approach of \citet{hyndman1996computing}. It uses the fact that $t_\tau$ is the $(1-\tau)$-quantile of $f(\mathbf{Y})$ for $\mathbf{Y} \sim f$, and estimates it as a sample quantile of density values. Hyndman applies it to a known density or to observed data. We apply it separately to each test instance's predictive draws, so the region describes the model's conditional predictive distribution. Each model emits $m$ draws $\hat{\mathbf{y}}_{i,1}, \ldots, \hat{\mathbf{y}}_{i,m}$ for test instance $i$: initially $600$, topped up in batches until a convergence check on the draws passes (\Cref{app:mpsrf}), so $m$ can differ between models and folds. For each test instance:
\begin{enumerate}
    \item Standardize every coordinate by the mean and the population standard deviation of the $m$ draws, so that a single isotropic bandwidth suits targets on different scales. A coordinate with zero spread keeps unit scale. The observation $\mathbf{y}_i$ is transformed with the same statistics but is not used to compute them.
    \item Split the draws into two disjoint halves, $\mathcal{F}$ and $\mathcal{C}$, of sizes $\lfloor m/2 \rfloor$ and $\lceil m/2 \rceil$. The split uses a seeded random permutation of the draw indices that depends only on $m$, so it is the same for all test instances and does not follow any order in which a model emits its draws.
    \item Fit a Gaussian kernel density estimate $\hat f_i$ on $\mathcal{F}$, with Scott's bandwidth $h = |\mathcal{F}|^{-1/(d+4)}$ on the standardized coordinates.
    \item Evaluate $\hat f_i$ on the held-out draws in $\mathcal{C}$ and on $\mathbf{y}_i$. The threshold $\hat t_{i,\tau}$ is the empirical $(1-\tau)$-quantile, with linear interpolation, of $\{\hat f_i(\hat{\mathbf{y}}) : \hat{\mathbf{y}} \in \mathcal{C}\}$. The observation is covered at level $\tau$ if $\hat f_i(\mathbf{y}_i) \geq \hat t_{i,\tau}$.
\end{enumerate}
Step~4 departs from \citet{hyndman1996computing}, who evaluates the density estimate at the observations it was fitted on, or at points simulated from the estimate. We use the held-out half instead, so the density is never evaluated at the points it was fitted on. The reported $\mathrm{coverage}_\tau$ is the fraction of test instances covered in a fold. With fewer than four draws per instance, coverage is reported as missing. As for univariate central-interval coverage, the leaderboard ranks the absolute coverage error $|\mathrm{coverage}_\tau - \tau|$ and its mean over the six levels.

\begin{table}[htbp]
\centering
\small
\caption{\textbf{Predictive HDR coverage calibration ($d=2$, 47 datasets).} Models are ranked by mean absolute coverage error $|\mathrm{coverage}_\tau - \tau|$ averaged over nominal levels $\tau \in \{0.2, 0.4, 0.6, 0.8, 0.9, 0.95\}$. We report mean ranks (out of 11) and median errors across datasets; the Nemenyi critical difference (CD) is $2.20$ at $\alpha=0.05$. The copula strategy has the best mean rank for every base model.}
\label{tab:hdr-coverage}
\begin{tabular}{lcccccc}
\toprule
& \multicolumn{3}{c}{\textbf{Mean Rank (lower is better)}} & \multicolumn{3}{c}{\textbf{Median Absolute Error (\%)}} \\
\cmidrule(lr){2-4} \cmidrule(lr){5-7}
\textbf{Model Backbone} & \textbf{Copula} & \textbf{Chained} & \textbf{Independent} & \textbf{Copula} & \textbf{Chained} & \textbf{Independent} \\
\midrule
TabICL           & \textbf{3.02} & 4.41 & 5.13 & \textbf{3.24\%} & 4.78\% & 5.20\% \\
TabPFN v3        & 4.12          & 5.89 & 6.27 & 4.69\%          & 5.01\% & 6.35\% \\
RealTabPFN v2.5  & 5.47          & 7.21 & 7.71 & 5.19\%          & 6.57\% & 6.92\% \\
\midrule
DRF (\textit{native})          & \multicolumn{3}{c}{6.28} & \multicolumn{3}{c}{7.57\%} \\
Forest Diff.\ (\textit{native}) & \multicolumn{3}{c}{10.49} & \multicolumn{3}{c}{45.33\%} \\
\bottomrule
\end{tabular}
\end{table}

\clearpage
\section{Critical-Difference Diagrams}
\label{app:cd}
For each scoring rule, models are ranked per dataset, and mean ranks are compared with a Friedman test followed by a Nemenyi post-hoc test at $\alpha=0.05$. Lower mean ranks, plotted to the right, are better. Thick bars connect models that the Nemenyi test does not separate; this does not establish equivalence. The datasets differ across $d \in \{2,3,5,10\}$, so the panels of each figure are not a controlled comparison of dimensionality. Labels give the strategy (Chained, Copula, Indep.\ for independent) and the base model (v3: TabPFN v3, v2.5: TabPFN real v2.5, ICL: TabICLv2); DRF denotes Distributional Random Forest, and FD denotes Forest Diffusion.

\begin{figure}[htbp]
\centering
\begin{subfigure}{0.49\textwidth}
\centering
\includegraphics[width=\linewidth]{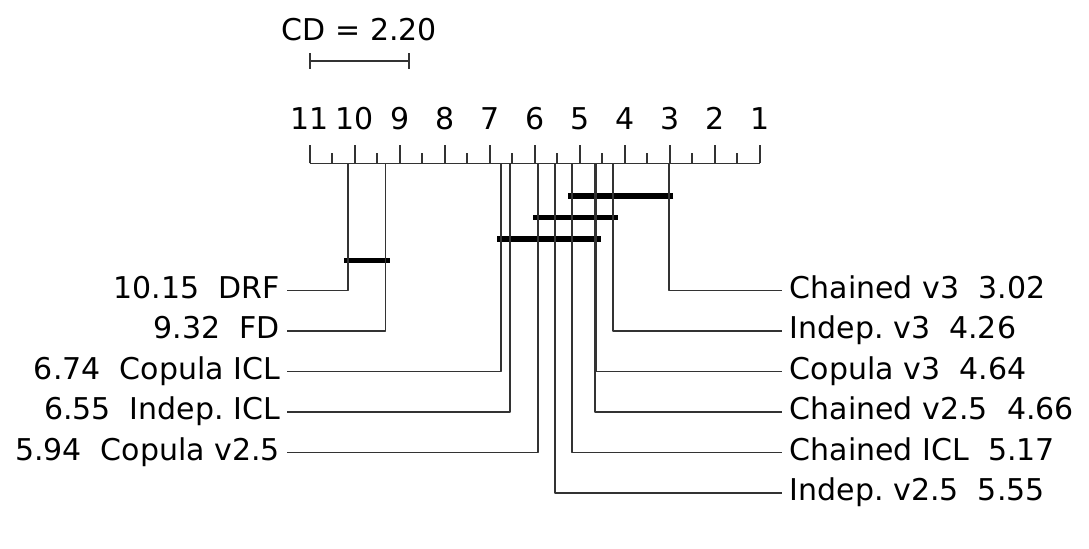}
\caption{$d=2$, 47 datasets (CD $=2.20$).}
\end{subfigure}\hfill
\begin{subfigure}{0.49\textwidth}
\centering
\includegraphics[width=\linewidth]{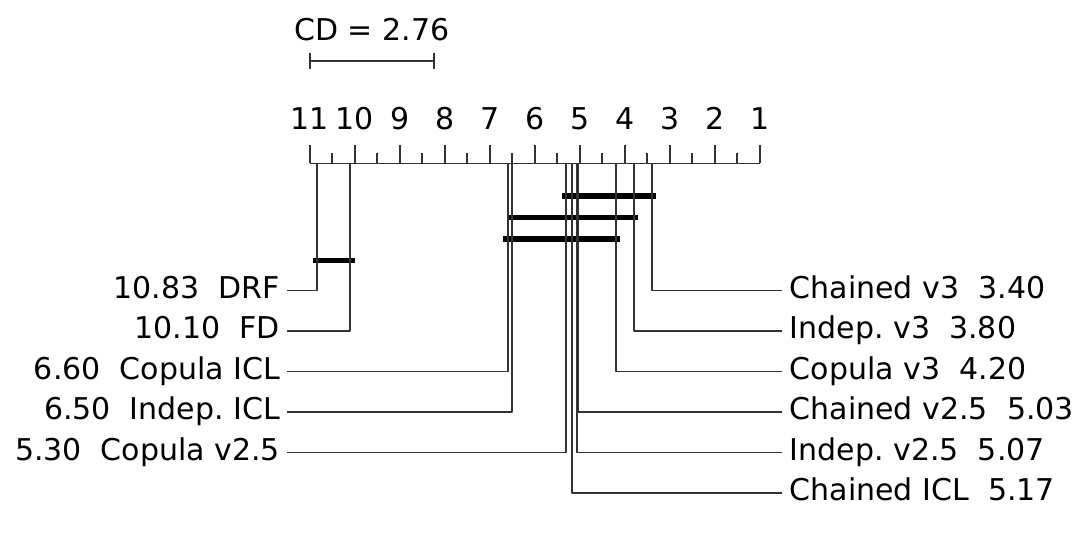}
\caption{$d=3$, 30 datasets (CD $=2.76$).}
\end{subfigure}
\par\smallskip
\begin{subfigure}{0.49\textwidth}
\centering
\includegraphics[width=\linewidth]{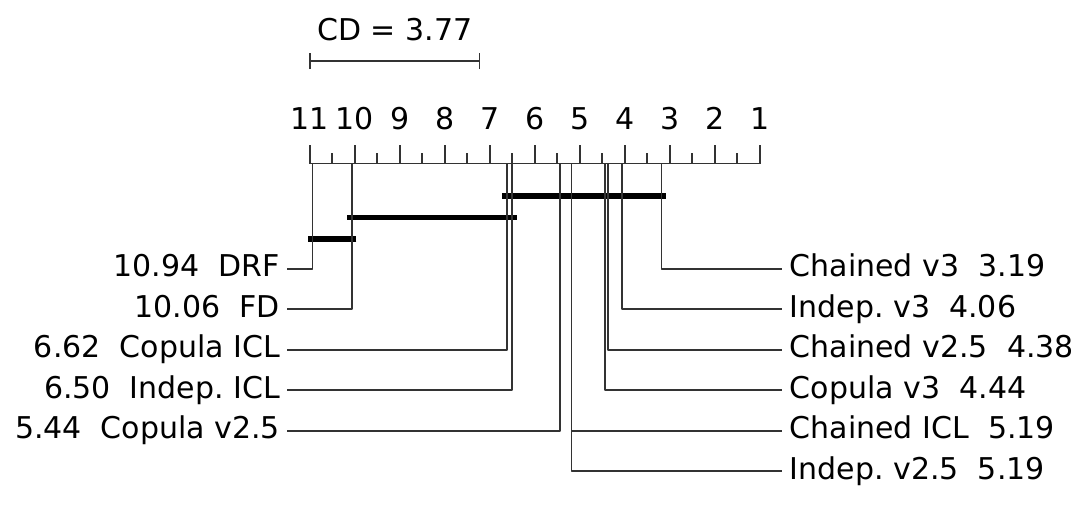}
\caption{$d=5$, 16 datasets (CD $=3.77$).}
\end{subfigure}\hfill
\begin{subfigure}{0.49\textwidth}
\centering
\includegraphics[width=\linewidth]{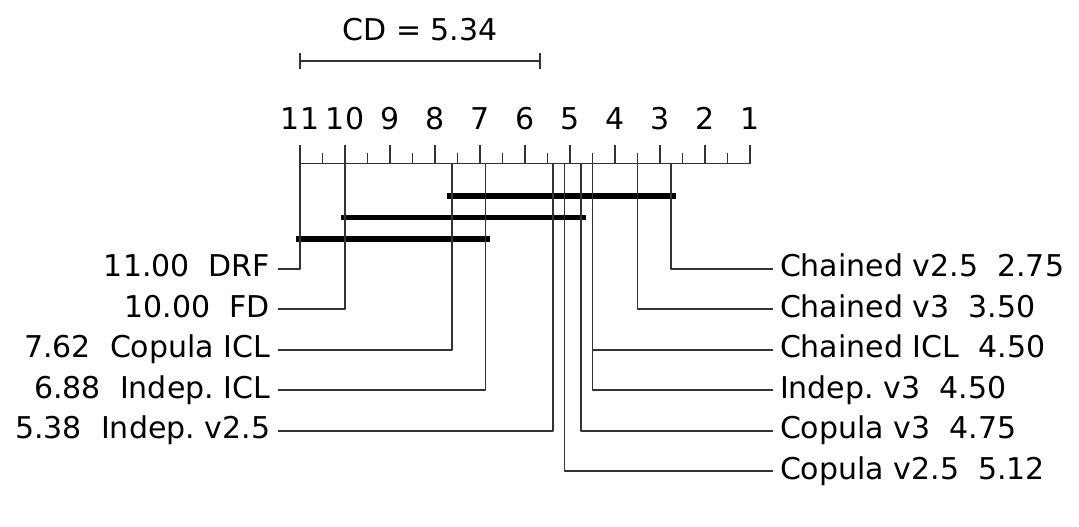}
\caption{$d=10$, 8 datasets (CD $=5.34$).}
\end{subfigure}
\caption{Critical-difference diagrams for the marginal Energy Score ($\beta=1$, mean CRPS).}
\label{fig:cd-marginal}
\end{figure}

\begin{figure}[htbp]
\centering
\begin{subfigure}{0.49\textwidth}
\centering
\includegraphics[width=\linewidth]{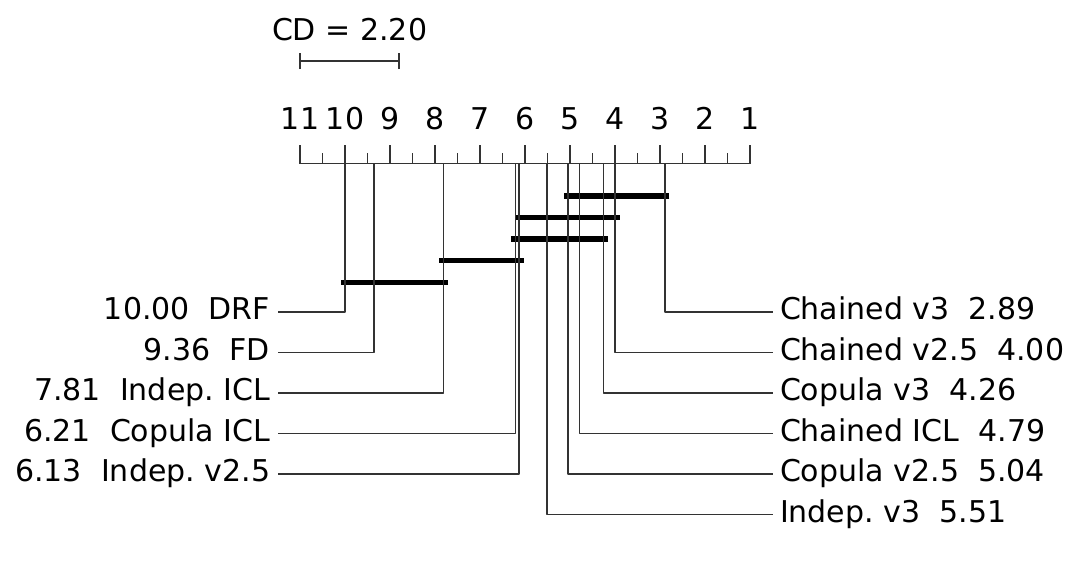}
\caption{$d=2$, 47 datasets (CD $=2.20$).}
\end{subfigure}\hfill
\begin{subfigure}{0.49\textwidth}
\centering
\includegraphics[width=\linewidth]{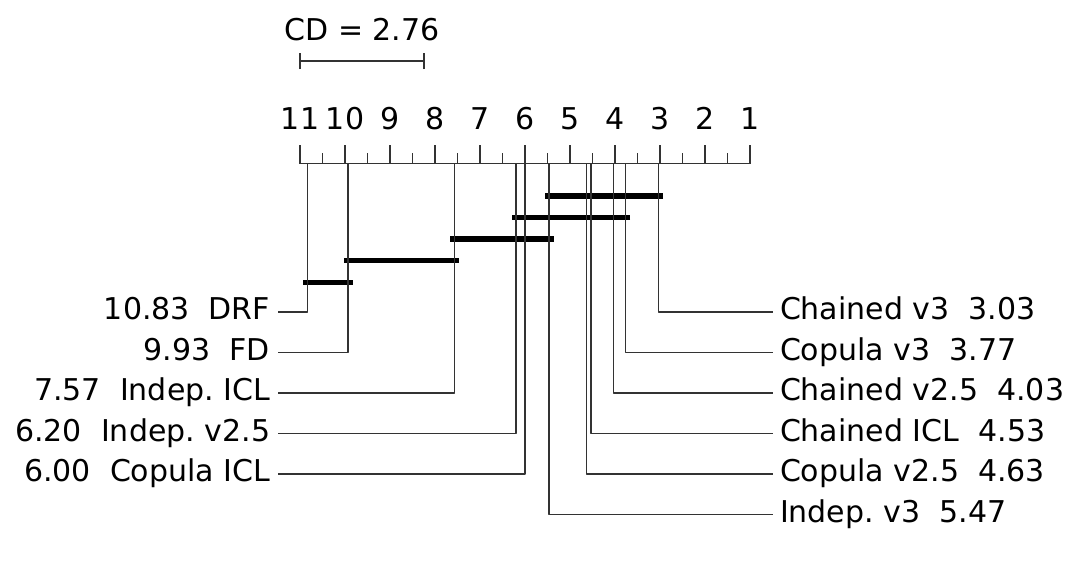}
\caption{$d=3$, 30 datasets (CD $=2.76$).}
\end{subfigure}
\par\smallskip
\begin{subfigure}{0.49\textwidth}
\centering
\includegraphics[width=\linewidth]{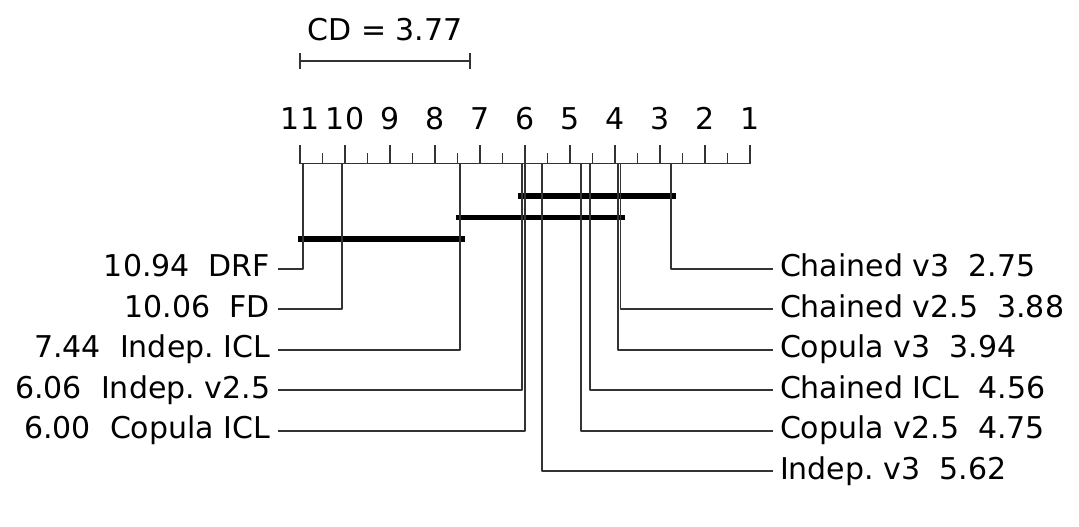}
\caption{$d=5$, 16 datasets (CD $=3.77$).}
\end{subfigure}\hfill
\begin{subfigure}{0.49\textwidth}
\centering
\includegraphics[width=\linewidth]{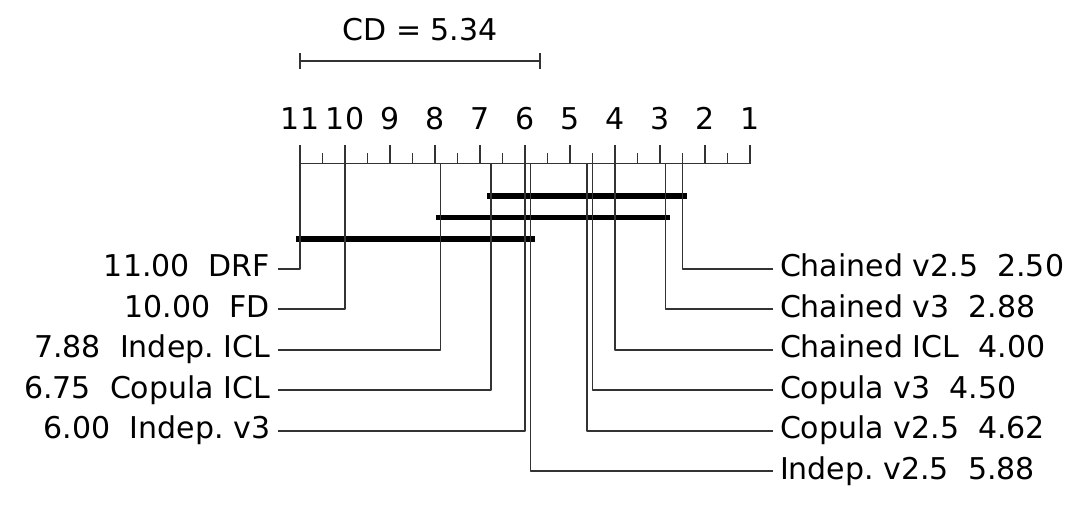}
\caption{$d=10$, 8 datasets (CD $=5.34$).}
\end{subfigure}
\caption{Critical-difference diagrams for the joint Energy Score ($\beta=1$).}
\label{fig:cd-energy}
\end{figure}

\begin{figure}[htbp]
\centering
\begin{subfigure}{0.49\textwidth}
\centering
\includegraphics[width=\linewidth]{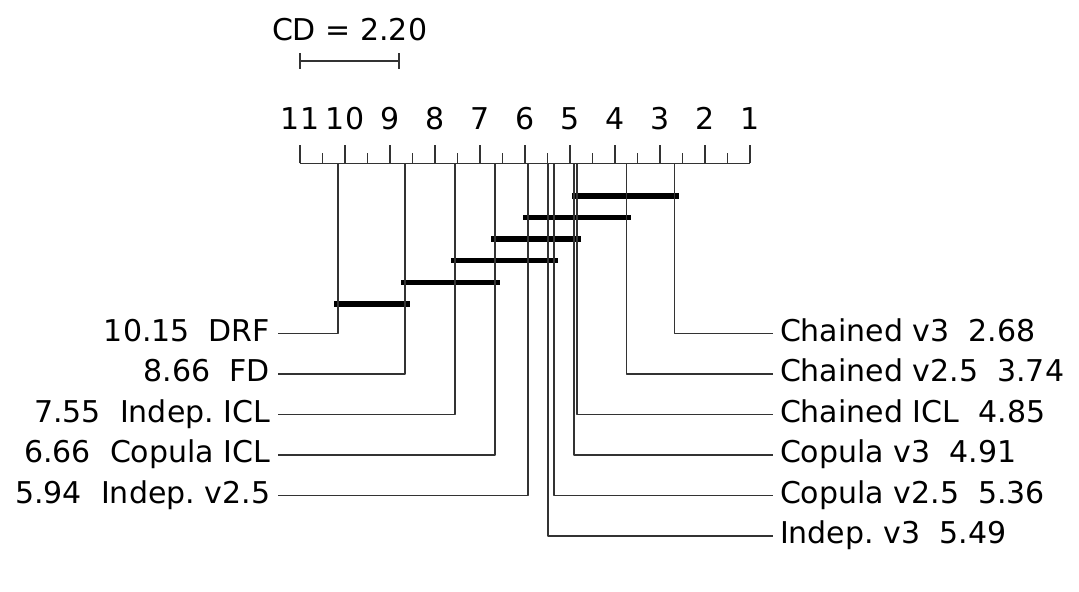}
\caption{$d=2$, 47 datasets (CD $=2.20$).}
\end{subfigure}\hfill
\begin{subfigure}{0.49\textwidth}
\centering
\includegraphics[width=\linewidth]{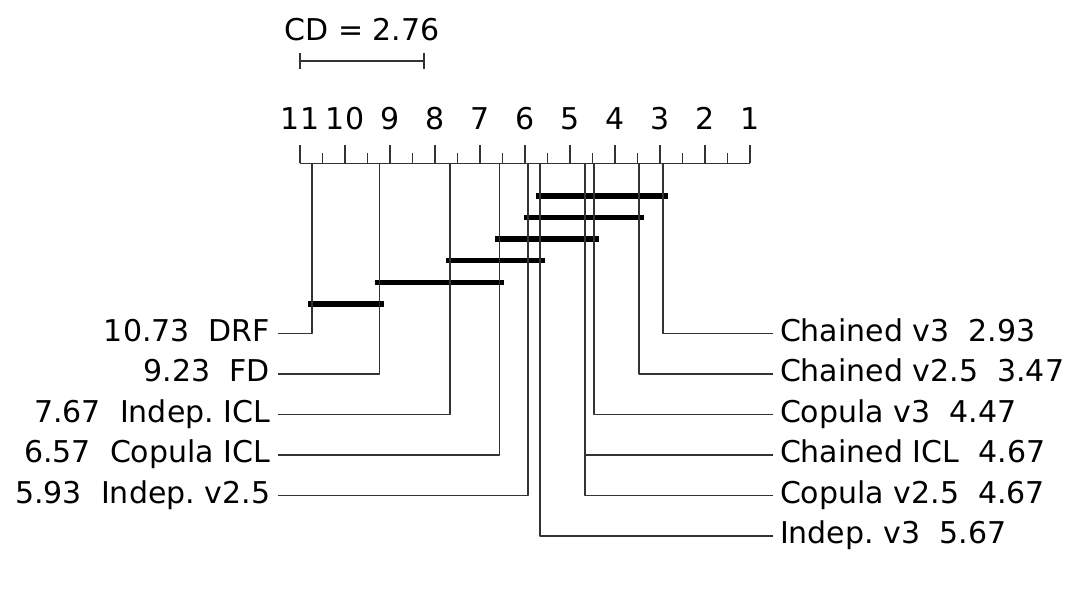}
\caption{$d=3$, 30 datasets (CD $=2.76$).}
\end{subfigure}
\par\smallskip
\begin{subfigure}{0.49\textwidth}
\centering
\includegraphics[width=\linewidth]{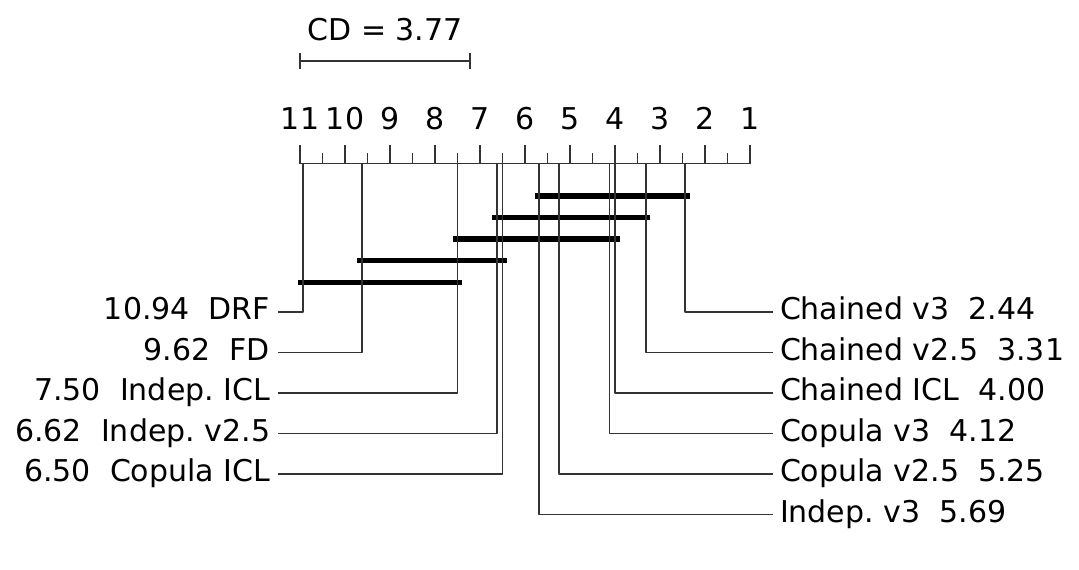}
\caption{$d=5$, 16 datasets (CD $=3.77$).}
\end{subfigure}\hfill
\begin{subfigure}{0.49\textwidth}
\centering
\includegraphics[width=\linewidth]{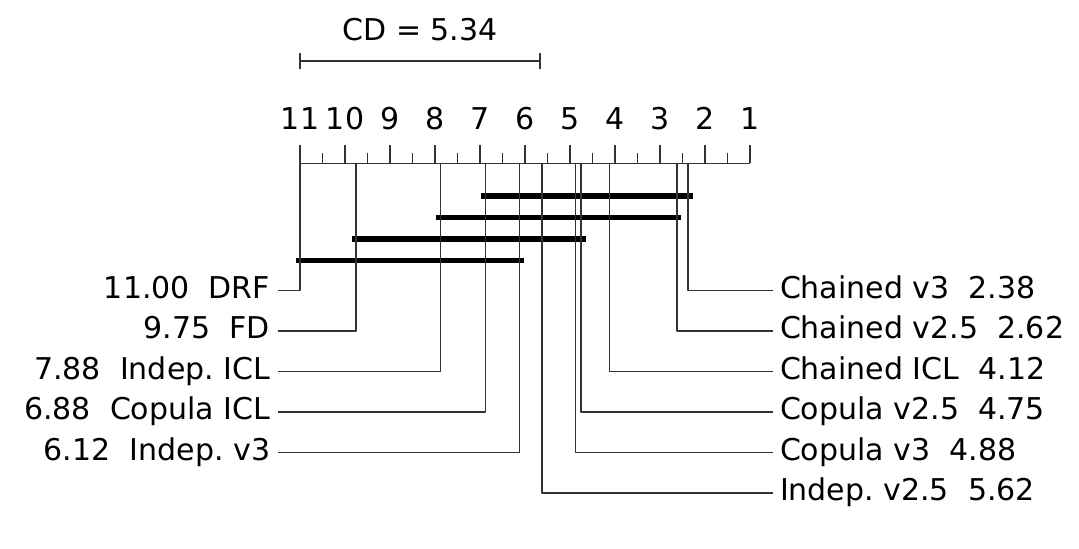}
\caption{$d=10$, 8 datasets (CD $=5.34$).}
\end{subfigure}
\caption{Critical-difference diagrams for the Variogram Score ($p=0.5$).}
\label{fig:cd-variogram}
\end{figure}

\begin{figure}[htbp]
\centering
\begin{subfigure}{0.49\textwidth}
\centering
\includegraphics[width=\linewidth]{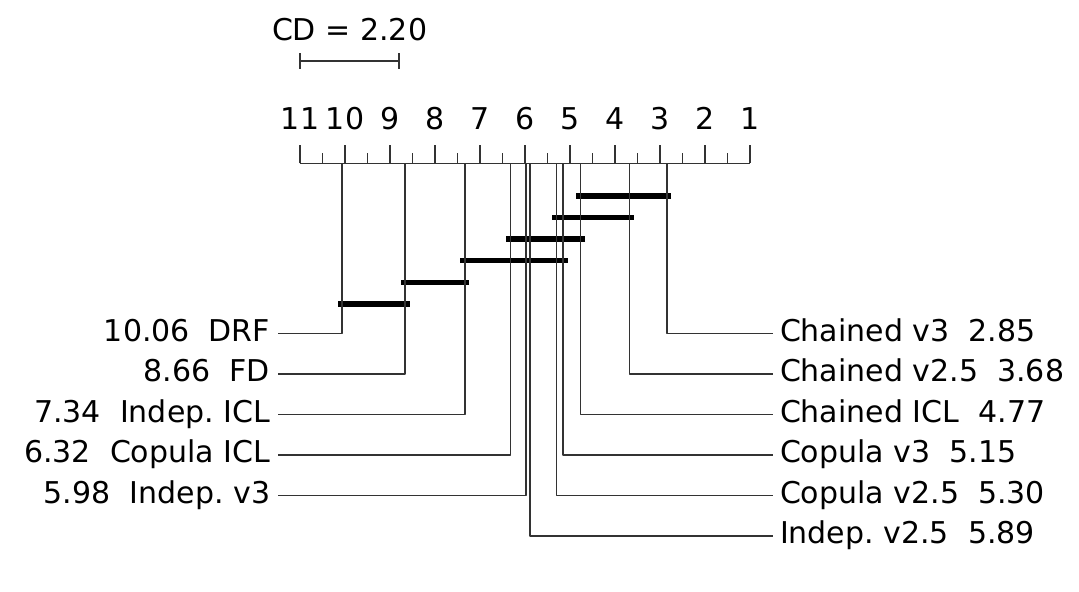}
\caption{$d=2$, 47 datasets (CD $=2.20$).}
\end{subfigure}\hfill
\begin{subfigure}{0.49\textwidth}
\centering
\includegraphics[width=\linewidth]{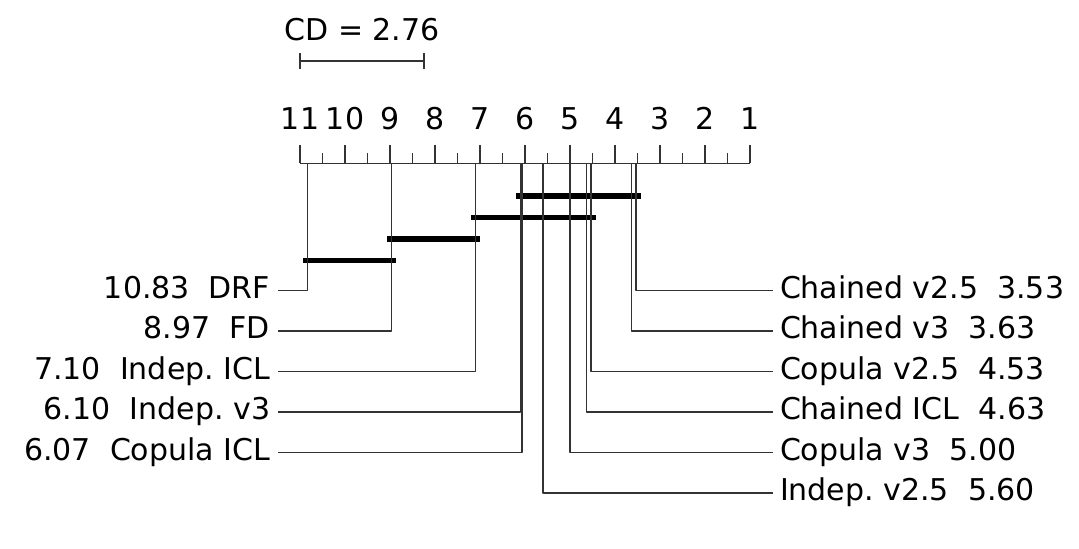}
\caption{$d=3$, 30 datasets (CD $=2.76$).}
\end{subfigure}
\par\smallskip
\begin{subfigure}{0.49\textwidth}
\centering
\includegraphics[width=\linewidth]{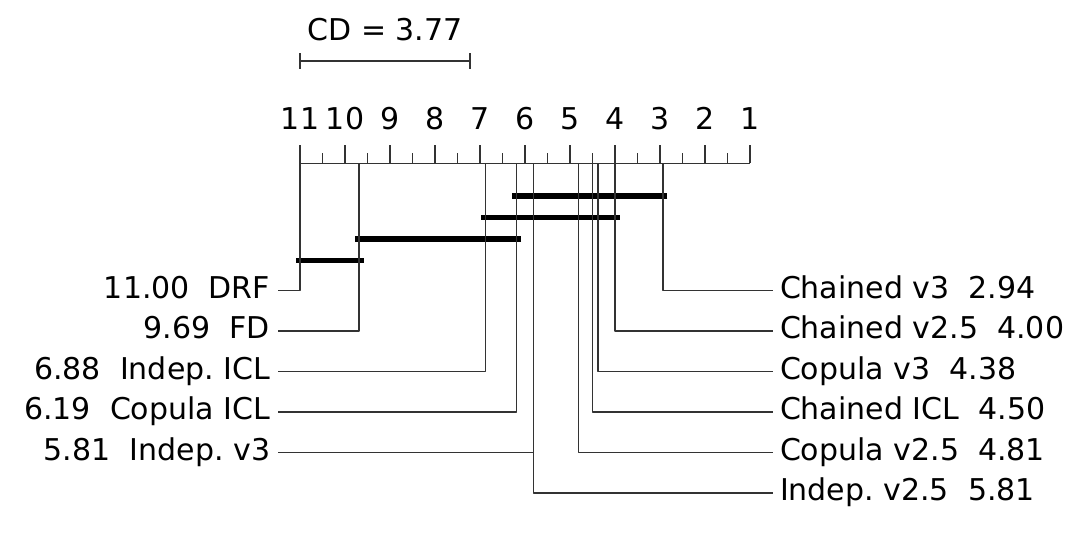}
\caption{$d=5$, 16 datasets (CD $=3.77$).}
\end{subfigure}\hfill
\begin{subfigure}{0.49\textwidth}
\centering
\includegraphics[width=\linewidth]{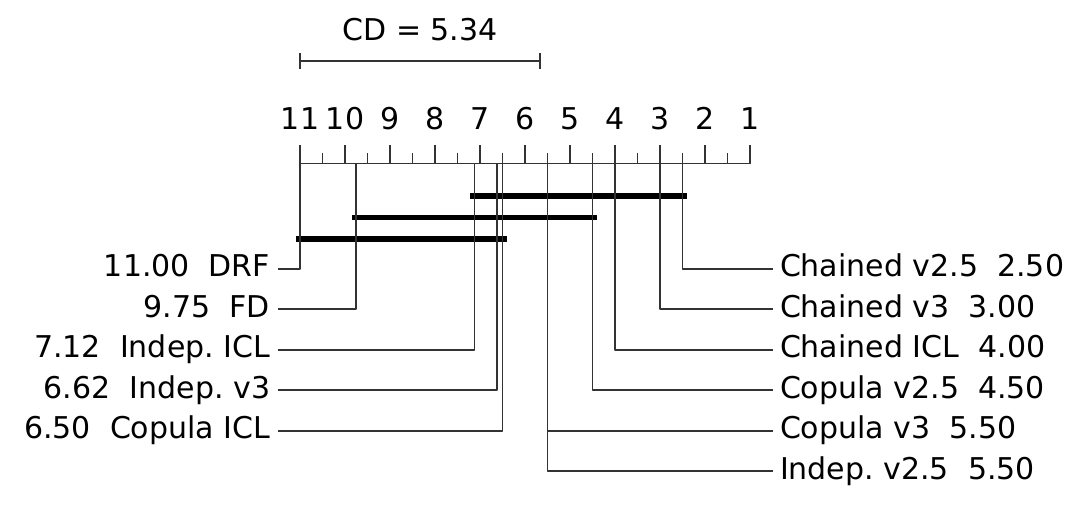}
\caption{$d=10$, 8 datasets (CD $=5.34$).}
\end{subfigure}
\caption{Critical-difference diagrams for the Variogram Score ($p=1.0$).}
\label{fig:cd-variogram-1}
\end{figure}

\begin{figure}[htbp]
\centering
\begin{subfigure}{0.49\textwidth}
\centering
\includegraphics[width=\linewidth]{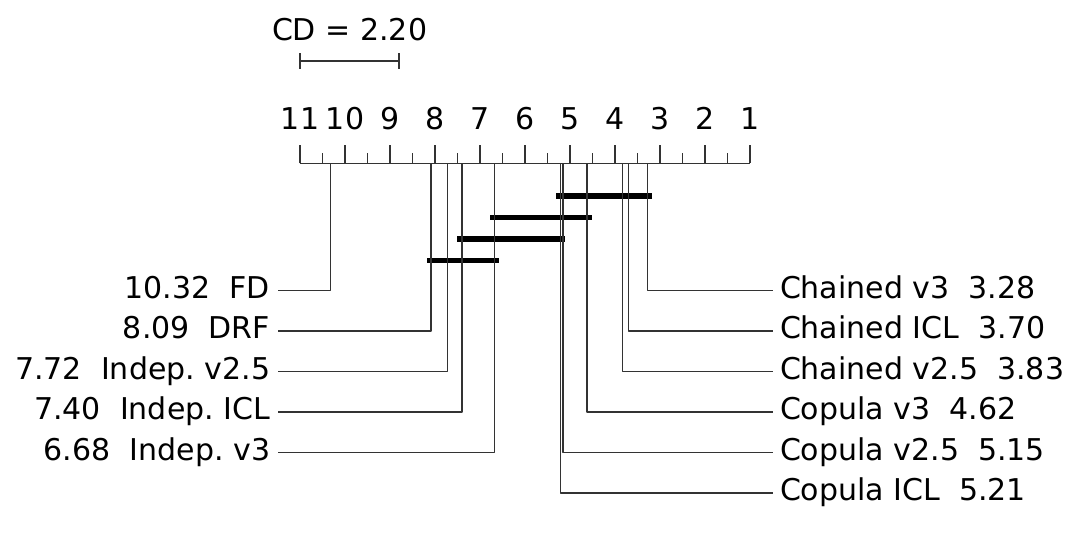}
\caption{$d=2$, 47 datasets (CD $=2.20$).}
\end{subfigure}\hfill
\begin{subfigure}{0.49\textwidth}
\centering
\includegraphics[width=\linewidth]{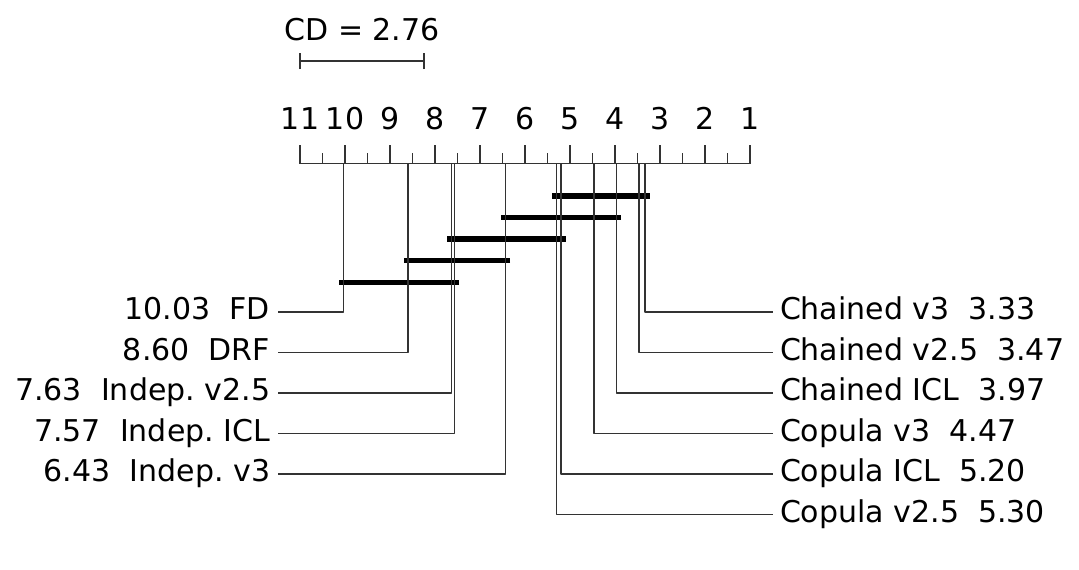}
\caption{$d=3$, 30 datasets (CD $=2.76$).}
\end{subfigure}
\par\smallskip
\begin{subfigure}{0.49\textwidth}
\centering
\includegraphics[width=\linewidth]{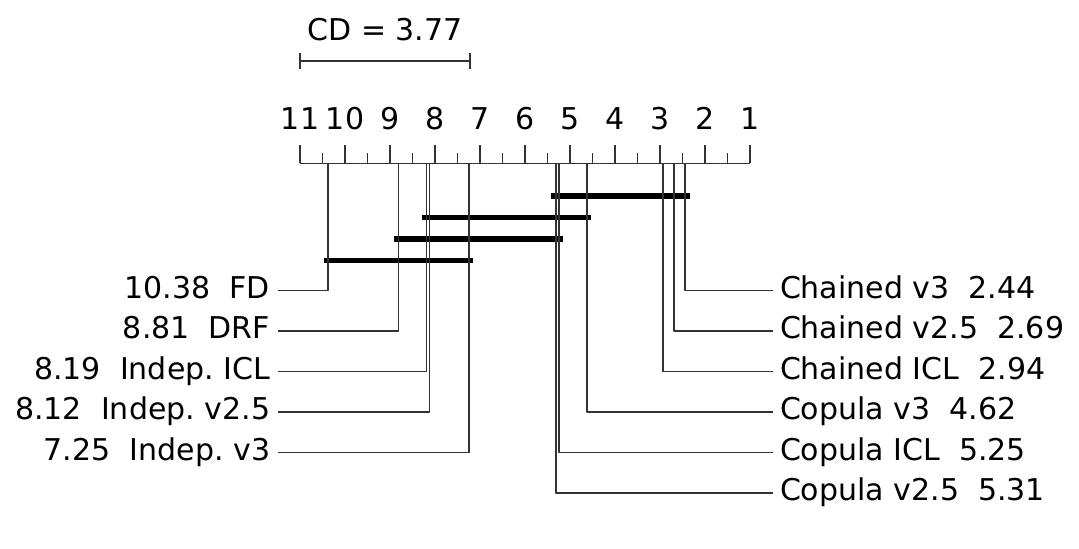}
\caption{$d=5$, 16 datasets (CD $=3.77$).}
\end{subfigure}\hfill
\begin{subfigure}{0.49\textwidth}
\centering
\includegraphics[width=\linewidth]{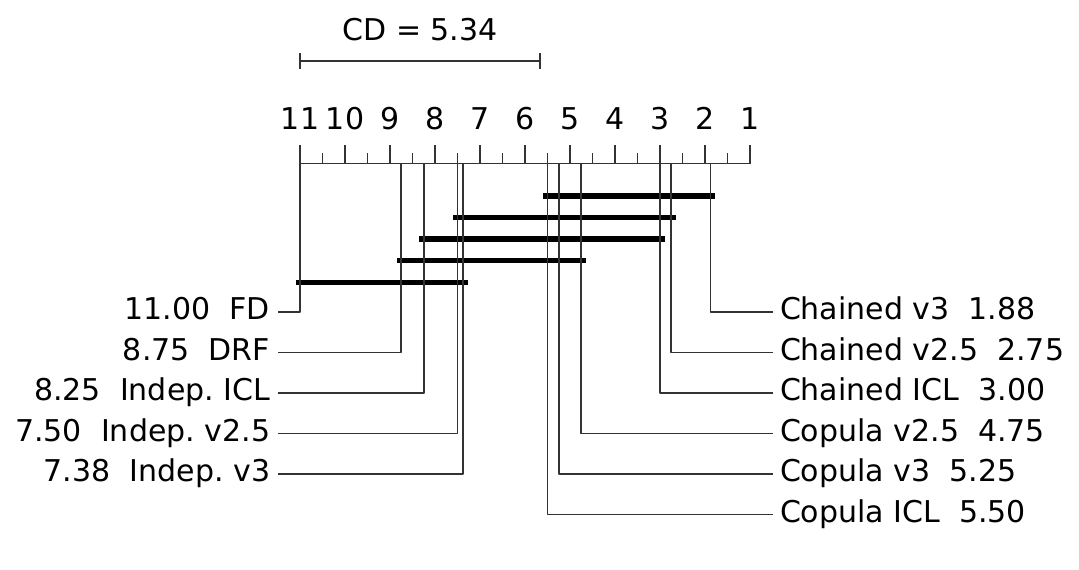}
\caption{$d=10$, 8 datasets (CD $=5.34$).}
\end{subfigure}
\caption{Critical-difference diagrams for the Dawid--Sebastiani Score.}
\label{fig:cd-dss}
\end{figure}

\clearpage
\section{Scoring Rule Agreement Across Target Dimensions and Datasets}\label{app:dataset-matrices}
\begin{figure}[htbp]
\centering
\includegraphics[width=\textwidth]{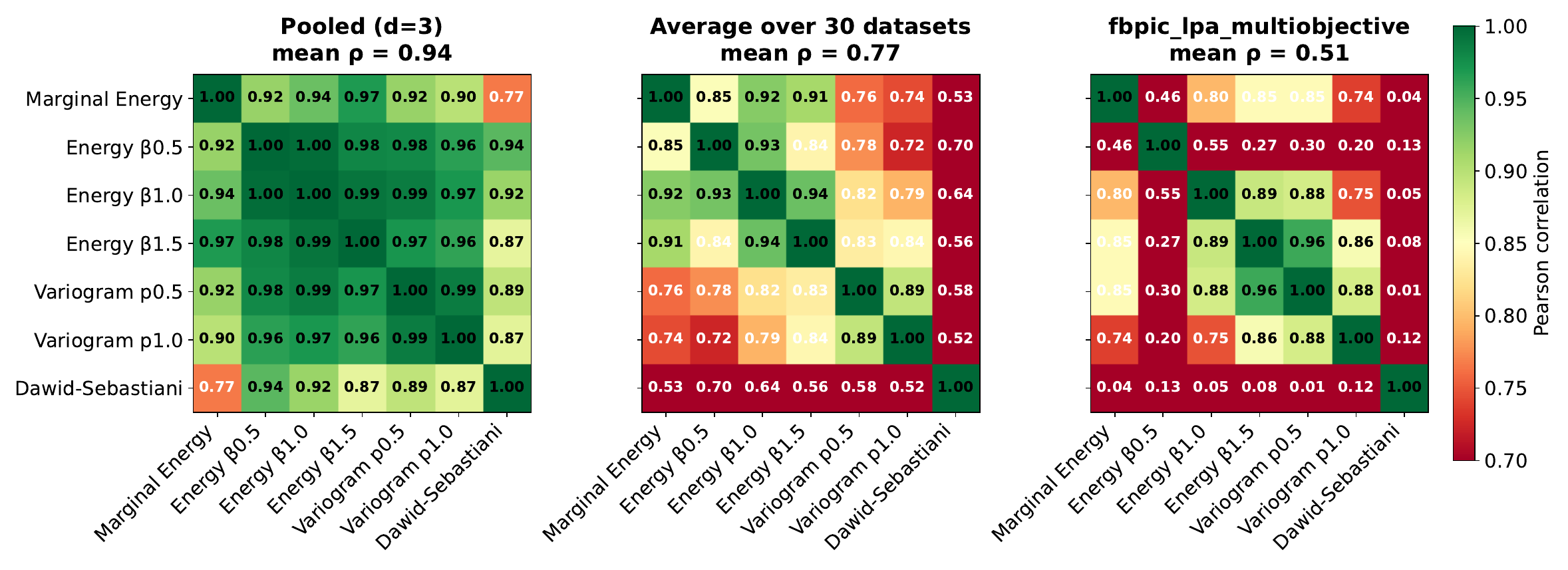}
\caption{Rank agreement across multivariate scoring rules for $d=3$ (30 core datasets). \textbf{Left:} rank correlation $\rho$ (Pearson correlation of model ranks) pooled across datasets. \textbf{Center:} Benchmark average of dataset-level rank correlation matrices. \textbf{Right:} Minimum-agreement dataset.}
\label{fig:multivariate-rule-agreement-d3}
\end{figure}

\begin{figure}[htbp]
\centering
\includegraphics[width=\textwidth]{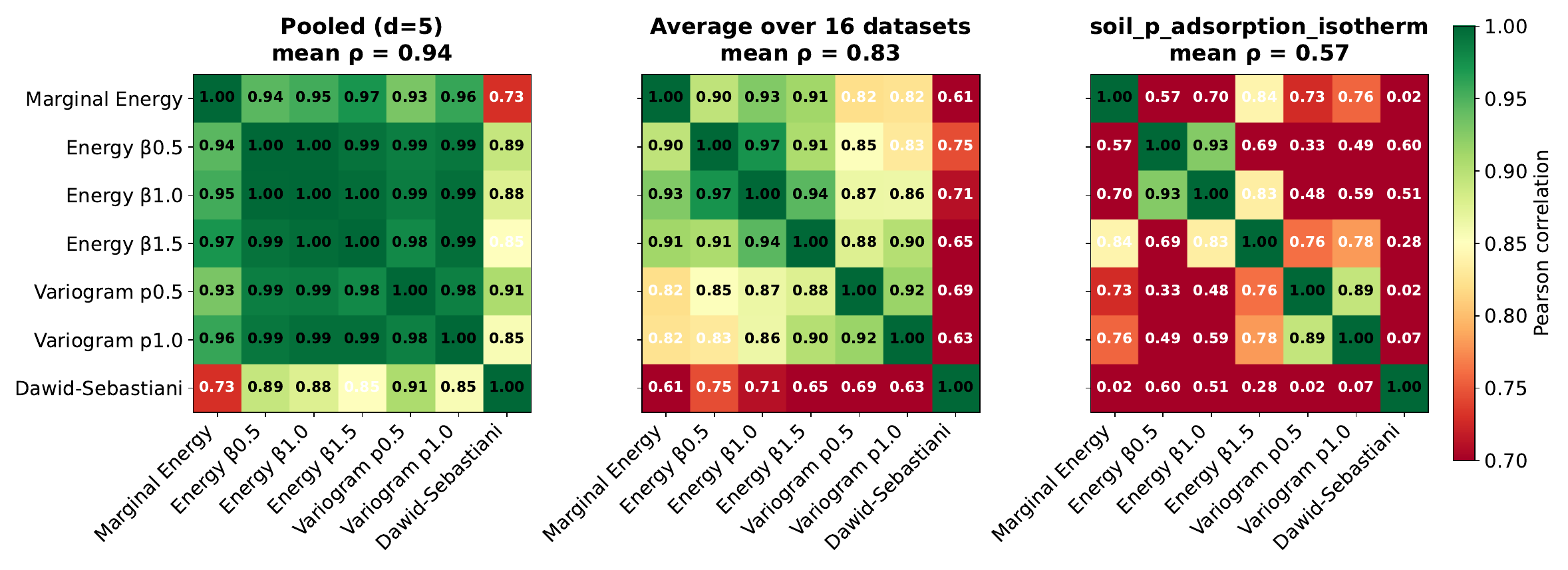}
\caption{Rank agreement across multivariate scoring rules for $d=5$ (16 core datasets). \textbf{Left:} rank correlation $\rho$ (Pearson correlation of model ranks) pooled across datasets. \textbf{Center:} Benchmark average of dataset-level rank correlation matrices. \textbf{Right:} Minimum-agreement dataset.}
\label{fig:multivariate-rule-agreement-d5}
\end{figure}

\begin{figure}[htbp]
\centering
\includegraphics[width=\textwidth]{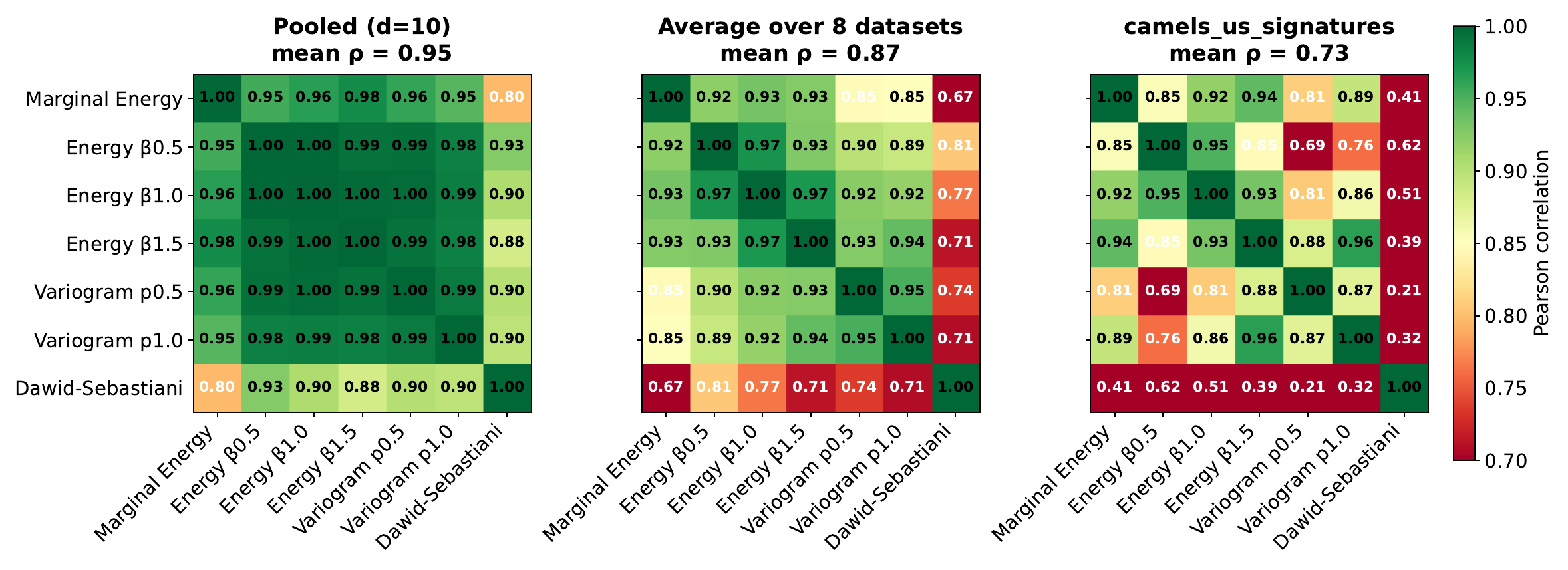}
\caption{Rank agreement across multivariate scoring rules for $d=10$ (8 core datasets). \textbf{Left:} rank correlation $\rho$ (Pearson correlation of model ranks) pooled across datasets. \textbf{Center:} Benchmark average of dataset-level rank correlation matrices. \textbf{Right:} Minimum-agreement dataset.}
\label{fig:multivariate-rule-agreement-d10}
\end{figure}

\begin{figure}[p]
\centering
\includegraphics[width=\linewidth, height=0.86\textheight, keepaspectratio]{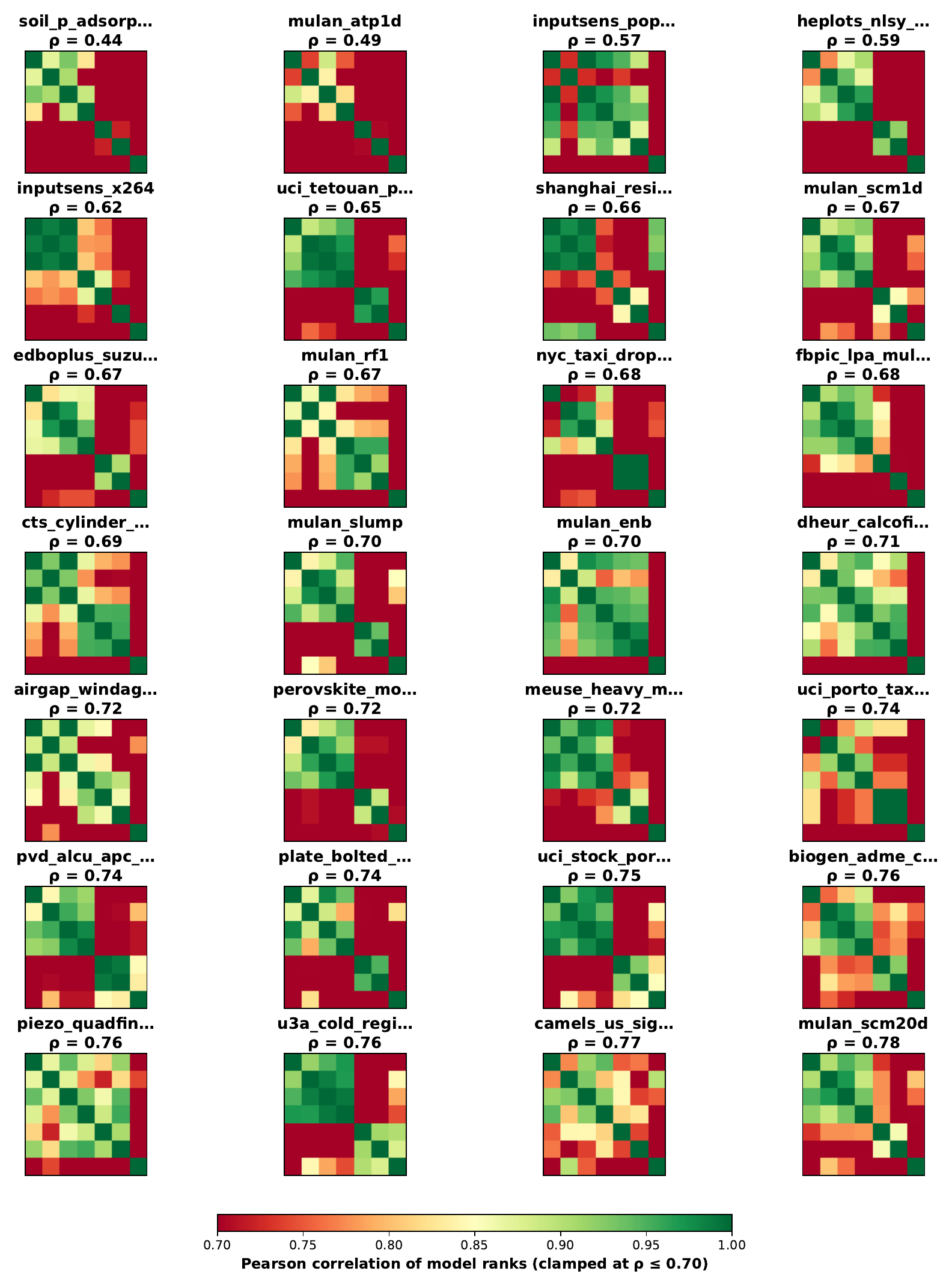}
\caption{\textbf{Dataset-level scoring rule rank-correlation matrices ($d=2$) --- Part 1 (Tasks 1--28).}
Evaluated over 5-fold cross-validation ($n=3000$). Each panel shows the rank correlation $\rho$ (Pearson correlation of within-fold model ranks) between proper scoring rules. Panels are sorted in ascending order of mean off-diagonal rank correlation $\rho$ (lowest agreement first). Rows and columns are the scoring rules of \Cref{fig:multivariate-rule-agreement-d10}, in the same order; the labels are dropped for readability.}
\label{fig:rule-agreement-part1}
\end{figure}

\begin{figure}[p]
\centering
\includegraphics[width=\linewidth, height=0.86\textheight, keepaspectratio]{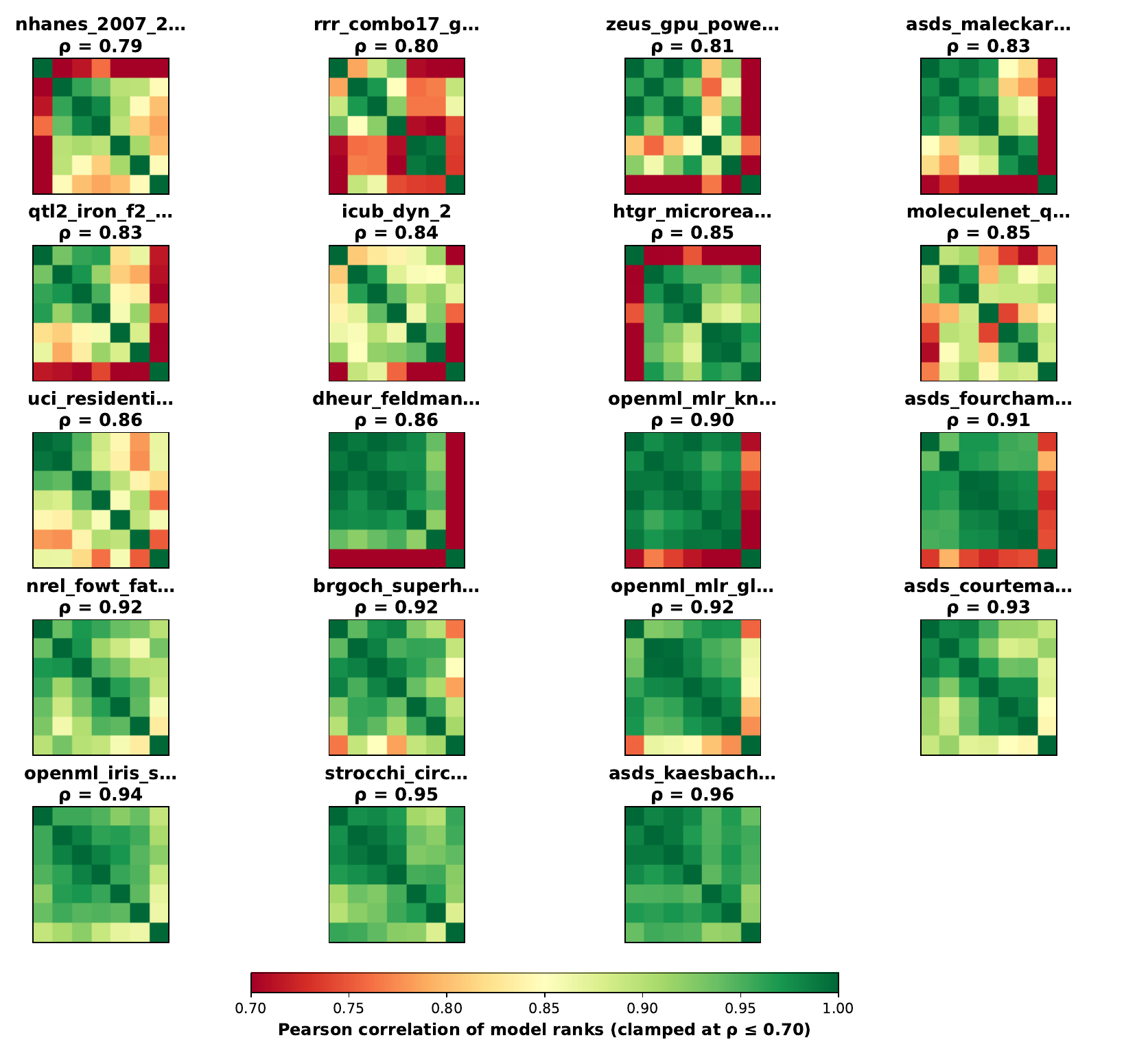}
\caption{\textbf{Dataset-level scoring rule rank-correlation matrices ($d=2$) --- Part 2 (Tasks 29--47).}
Evaluated over 5-fold cross-validation ($n=3000$), continuing \Cref{fig:rule-agreement-part1} for the remaining tasks with highest inter-rule agreement. Rows and columns are the scoring rules of \Cref{fig:multivariate-rule-agreement-d10}, in the same order; the labels are dropped for readability.}
\label{fig:rule-agreement-part2}
\end{figure}

In all figures of this section, Marginal Energy is the marginal Energy Score ($\beta=1$, mean CRPS), Energy $\beta$ the Energy Score with exponent $\beta$, Variogram $p$ the Variogram Score of order $p$, and Dawid-Sebastiani the Dawid--Sebastiani Score.
\Cref{fig:multivariate-rule-agreement-d3,fig:multivariate-rule-agreement-d5,fig:multivariate-rule-agreement-d10} report the scoring rule agreement heatmaps for dimensions $d=3$ (30 datasets), $d=5$ (16 datasets), and $d=10$ (8 datasets), extending the $d=2$ analysis from the main text (\Cref{fig:multivariate-rule-agreement}). Across all dimensions, high agreement holds within scoring rule families ($\rho \ge 0.84$), whereas cross-family correlations are lower, consistent with different multivariate proper scoring rules probing distinct aspects of joint predictive distributions.
Finally, \Cref{fig:rule-agreement-part1,fig:rule-agreement-part2} display the full grid of pairwise rank-correlation matrices for all 47 individual core datasets at $d=2$.

\end{document}